\documentclass[10pt,twocolumn,letterpaper]{article}

\usepackage[pagenumbers]{cvpr}      

\usepackage{cuted} 

\usepackage{currfile} 

\usepackage{caption} 

\usepackage{booktabs}
\usepackage{colortbl}
\usepackage{enumitem}
\definecolor{memwinrow}{HTML}{EFE9FA} 
\usepackage{adjustbox}
\usepackage{tikz}
\usetikzlibrary{positioning,arrows.meta,decorations.pathreplacing}

\definecolor{cvprblue}{rgb}{0.21,0.49,0.74}
\usepackage[pagebackref,breaklinks,colorlinks,allcolors=cvprblue]{hyperref}

\title{MemWin: Training-Free Online Inference for Feed-Forward 4D Models on Long Videos, and What Benchmarks Miss}

\author{Runguo Li$^{1,*}$\quad Xuhan Sheng$^{2}$\quad Ruoyu Wang$^{3}$\quad Dezhen Lu$^{4}$\\
Ziyu Liu$^{5}$\quad Lixu Wang$^{6}$\quad Hang He$^{7}$\\
$^{1}$University of Illinois at Urbana-Champaign (uiuc.edu) - US\\
$^{2}$Institute of Science Tokyo (isct.ac.jp) - JP\\
$^{3}$SUN YAT-SEN UNIVERSITY (mail.sysu.edu.cn) - CN\\
$^{4}$Eberhard-Karls-Universit\"at T\"ubingen (uni-tuebingen.de) - DE\\
$^{5}$University of Pennsylvania (upenn.edu) - US\\
$^{6}$The Chinese University of Hong Kong Shenzhen (cuhk.edu.cn) - CN\\
$^{7}$East China Normal University (ecnu.edu.cn) - CN\\
$^{*}$Corresponding author: \texttt{runguol2@illinois.edu}}

\begin{document}
\twocolumn[{%
\renewcommand\twocolumn[1][]{#1}%
\maketitle
\vspace{-1.5em}
\begin{center}
\includegraphics[width=\textwidth]{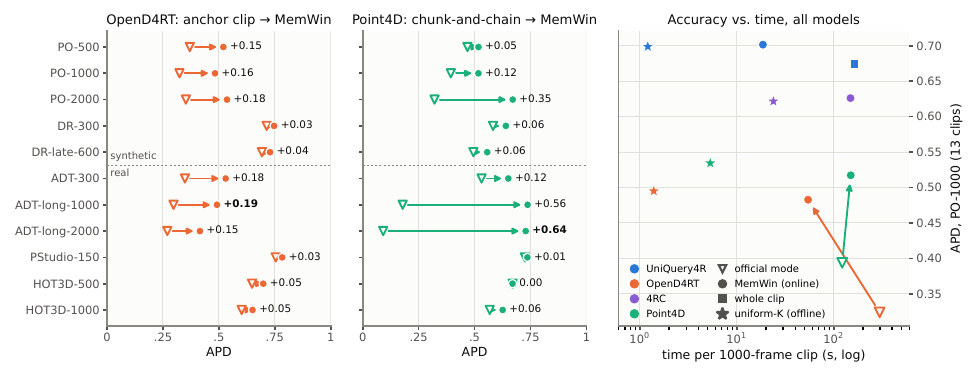}
\captionof{figure}{\textbf{MemWin lifts the official long-video modes of clip-trained 4D models.} Left, middle: APD of
each official mode (triangles) and of MemWin with the same model (dots) on every test set (synthetic above the dashed
line); MemWin is higher on 21 of 22 pairs (the other: $-$0.0002), by up to 0.64. Right: APD vs.\ time per 1000-frame
PointOdyssey clip (times as in \cref{tab:main}); arrows: official $\to$ MemWin. Offline, uniform-$K$ (stars) is about
as accurate at a fraction of the time.}
\label{fig:teaser}
\end{center}%
\vspace{0.5em}
}]
\begin{abstract}
Feed-forward 4D models reconstruct dynamic scenes by answering point queries, but they are trained on clips of tens of
frames, while real videos run to thousands. Encoding a long video whole exhausts GPU memory, and the official
long-video modes split it into chunks that each predict at their own scale or hand tracks from chunk to chunk, so their
accuracy drops sharply as videos grow. Each mode breaks one of two requirements of point tracking: every track keeps its
identity from the query frame, and all predictions share one scale. We propose MemWin, a training-free online inference
scheme that restores both: every window keeps the query frame and a memory of keyframes spread over the entire past,
and is registered to one scale through the query frame. MemWin runs at constant GPU memory, plugs into four 4D models
without retraining, and improves both official modes on nearly every test set, raising 3D tracking accuracy (APD) by up
to 0.64 at 2000 frames. A controlled study, confirmed by predictions fixed in advance on unseen data, also exposes a
blind spot of current benchmarks: offline, one encoding of a few evenly spread frames with interpolated tracks matches
dense inference up to 1000 frames at a fraction of its cost, because even ground truth interpolated from 32 frames
scores 0.92 APD or higher. We therefore build HOT3D-Long, real hand--object videos whose short bursts of motion defeat
interpolation; there, as on 2000-frame synthetic videos, dense inference such as MemWin pays off. We recommend MemWin
for online use, sparse uniform encoding as the offline baseline, and benchmarks that test the motion interpolation
misses.
\end{abstract}

\section{Introduction}
\label{sec:intro}

Feed-forward models now reconstruct dynamic scenes by answering point queries: after encoding a clip once, they return
where the surface point under any pixel is at any time, in a shared 3D frame. D4RT~\cite{zhang2025efficiently}
popularised this interface and 4RC~\cite{luo20264rc}, UniQuery4R~\cite{chen2026uniquery4r}, Point4D~\cite{jeon2026point4d}
and ARROW~\cite{fradlin2026arrow} build on it. One model yields depth, cameras, scene flow and 3D point tracks. Yet these
models are trained on clips of tens of frames and evaluated on similarly short ones, \eg the 64-frame WorldTrack
benchmark~\cite{feng2025st4rtrack}, while real videos run to thousands of frames.

Running a clip-trained model on such a video is an open problem. Encoding the whole video at once costs memory that
grows with its length (UniQuery4R: 95\,GiB at 1000 frames). Models with a fixed horizon therefore ship chunked
long-video modes, and these degrade quickly: the APD of OpenD4RT's anchor-clip mode and of Point4D's chunk-and-chain
mode roughly halves from 64-frame WorldTrack clips to 1000-frame PointOdyssey videos.
We trace these losses to two requirements of point tracking that chunking breaks: every track must keep its identity
from the query frame, and all predictions must share one scale. OpenD4RT's anchor clips keep the query frame but predict
each clip at its own scale; Point4D's chunks align their scales but hand the tracks from chunk to chunk. Correcting
OpenD4RT's scales or Point4D's hand-overs with ground truth recovers much of this loss (\cref{sec:findings:scale}).

We propose MemWin (memory windows), a training-free online inference scheme that meets both requirements by
construction (\cref{fig:strategies}). MemWin processes the video block by block. Every window keeps the query frame, so
no track is ever handed over; a memory of keyframes spread over the entire past gives each block long-range context; and
all windows are registered to one scale through the query frame. MemWin needs no retraining, runs at constant GPU memory
and plugs into all four models we test. It raises the APD of OpenD4RT's official mode on all eleven test sets and that
of Point4D's on ten, by up to 0.64 (\cref{fig:teaser}), and a pre-registered ablation shows that its memory helps because it spans the whole
past (\cref{tab:mw_ablation}).

How much of a long video must such a model actually see? To answer this, we compare MemWin with whole-clip encoding,
the official chunked modes and a much simpler strategy, uniform-$K$, which encodes $K$ evenly spread frames once and
interpolates the tracks linearly in time. The controlled study covers four models and six test sets of 150 to 2000 frames. Every choice is made on validation data,
and the findings are confirmed with predictions fixed in advance on unseen frames, on unseen real videos of up to
2000 frames and on 4RC, which we added last. The central finding is surprising: offline, scored in a world frame and up to 1000 frames, uniform-$K$ with $K{=}32$--$128$ matches the dense strategies we tested
(\cref{fig:teaser,sec:findings:coverage}). It comes within 0.012 APD of whole-clip encoding and MemWin
and often above them, with model inference 6--39$\times$ faster than MemWin. MemWin stays ahead on moving points
at 2000 frames on PointOdyssey and often in each frame's own camera, where a sparse strategy must also interpolate the camera.

The reason is a blind spot of current benchmarks: they contain little motion that interpolation misses
(\cref{sec:findings:interp,fig:interp}). Ground-truth tracks kept at only 32 frames and linearly interpolated (an
oracle diagnostic) already score 0.92--1.00 APD at the standard thresholds, and the real videos contain almost no track
that this interpolation misses. On such data, a method that recovers the motion between frames cannot be told apart
from one that interpolates it. We make the difference measurable with hard tracks, a beyond-interpolation score (BI) and
burst point-frames, and build HOT3D-Long, real videos of 500 and 1000 frames in which hands
manipulate objects. Its tracks are easy to interpolate on average, but the misses concentrate in short bursts. Where
interpolation fails, dense inference pays off: on PointOdyssey and DR-late-600, MemWin has the higher BI and, at 2000
frames, the higher hard-track APD on all seven sequences; on HOT3D-Long's burst point-frames at 1000 frames, it beats
uniform-$K$ for UniQuery4R and OpenD4RT (\cref{sec:confirm}).

In summary, our contributions are:
\begin{itemize}[leftmargin=*, itemsep=1pt, topsep=2pt, parsep=0pt]
\item \textbf{MemWin}, a training-free online inference scheme that lets clip-trained 4D models track points through long
videos at constant memory by restoring the track identity and the shared scale that chunked modes break. It improves
both official modes on nearly every test set, by up to 0.64 APD, and plugs into four models without retraining.
\item \textbf{A controlled comparison of long-video inference} across four models and videos of up to 2000 frames,
confirmed on unseen data with predictions fixed in advance. It establishes uniform-$K$ as a strong offline baseline that
matches dense inference up to 1000 frames at a fraction of its cost.
\item \textbf{An oracle diagnostic} of what long-video benchmarks test, whose hard tracks, BI and burst point-frames
separate the motion that interpolation follows from the motion it misses.
\item \textbf{HOT3D-Long}, real hand--object videos of 500 and 1000 frames whose burst point-frames show where dense
inference pays off.
\end{itemize}

\section{Related Work}
\label{sec:related}

\paragraph{Long sequences in feed-forward 3D reconstruction.}
DUSt3R~\cite{wang2023dust3r} and MASt3R~\cite{leroy2024grounding} regress pointmaps from image pairs; multi-view
transformers such as VGGT~\cite{wang2025vggt}, $\pi^3$~\cite{wang20253}, MapAnything~\cite{keetha2025mapanything} and
Depth Anything 3~\cite{lin2025depth} predict cameras and geometry for many views in one pass, and
Fast3R~\cite{yang2025fast3r} scales a single pass to 1000+ images. As global attention is quadratic in the frame count,
long sequences are handled either by a persistent state updated online (CUT3R~\cite{wang2025continuous},
StreamVGGT~\cite{zhuo2025streaming}, Point3R~\cite{wu2025point3r}, and the test-time training views of
TTT3R~\cite{chen2025ttt3r}, ZipMap~\cite{jin2026zipmap}, Scal3R~\cite{xie2026scal3r}, VGG-T$^3$~\cite{elflein2026vgg}
and LoGeR~\cite{zhang2026loger}) or by reconstructing chunks and aligning them, as in VGGT-Long~\cite{deng2025vggt},
dense SLAM built on such models (MASt3R-SLAM~\cite{murai2024mast3r}, VGGT-SLAM~\cite{maggio2025vggt}) and video depth
estimation~\cite{chen2025video}. These methods carry static geometry from chunk to chunk, but not the identity of a
tracked point. MemWin carries both, without training: every window queries each point from its own frame and shares that frame's scale.

\paragraph{4D query models and their long-video modes.}
MonST3R~\cite{zhang2024monst3r} and dynamic point maps~\cite{sucar2025dynamic,sucar2026v} extend pointmaps to moving
scenes, and St4RTrack~\cite{feng2025st4rtrack} reconstructs and tracks in a world frame and introduced the WorldTrack
benchmark. Others predict trajectory fields~\cite{liu2025trace,jiang2026omnix}, scene
flow~\cite{karhade2025any4d,qian2026flow4r}, rigid motion bases~\cite{lin2026sm4rt} or world-frame tracks of all
pixels~\cite{lu2026track4world}. The models we build on answer point queries against a jointly encoded clip:
D4RT~\cite{zhang2025efficiently} (and its open implementation OpenD4RT~\cite{opend4rt}), 4RC~\cite{luo20264rc},
UniQuery4R~\cite{chen2026uniquery4r}, Point4D~\cite{jeon2026point4d} and the contemporaneous
ARROW~\cite{fradlin2026arrow}. Their clips are short, and their long-video modes lose accuracy: D4RT aligns
chunks of geometry without chaining tracks, OpenD4RT predicts each anchor clip at its own scale, and Point4D chains
48-frame chunks through overlap alignment and re-queries points by their 3D endpoints, noting that a point unseen for a
whole chunk loses its evidence. GAUGE~\cite{feng2026gauge} corrects frozen 4D trackers with a few metric anchors;
TrackEverything~\cite{jain2026trackeverything} tracks over more than 1000 frames by de-duplicating scene tracks across
sliding windows using external geometry. MemWin needs neither: it runs the frozen query model itself, online and
at constant memory.

\paragraph{Memory and sampling for long videos.}
Temporal segment networks~\cite{wang2016temporal} model long-range structure from a few frames sampled sparsely over the
whole video; uniform-$K$ applies this sampling to 4D query models at inference time.
Video object segmentation queries an external memory of past frames~\cite{oh2019video} and consolidates it for long
videos~\cite{cheng2022xmem}, online 2D point trackers carry a learned memory of past
features~\cite{aydemir2025trackon2}, and keyframe-based SLAM keeps a compact, selected set
of keyframes refined by bundle adjustment~\cite{mur-artal2015orb}. MemWin's memory is simpler: the query frame plus
keyframes spread evenly over the whole past, without selection, optimisation or training.

\paragraph{3D point tracking and what benchmarks test.}
TAPVid-3D~\cite{koppula2024tapvid} evaluates 3D tracking on Aria Digital Twin~\cite{pan2023aria}, DriveTrack and
Panoptic Studio~\cite{joo2016panoptic} (with trajectories from Dynamic 3D Gaussians~\cite{luiten2023dynamic}), and
PointOdyssey~\cite{zheng2023pointodyssey} and Dynamic Replica~\cite{karaev2023dynamicstereo} provide long synthetic
videos. Dedicated 3D trackers combine point tracking with depth and camera
estimation~\cite{ngo2024delta,zhang2025tapip3d,xiao2025spatialtrackerv2}; 2D trackers benefit from pseudo-labelled real
video~\cite{karaev2024cotracker3} and target re-detection~\cite{jung2026tapnext}. Following
Point4D~\cite{jeon2026point4d}, we evaluate EPE, APD and survival after one global scale. We add a stratification by
visibility state and an oracle diagnostic of how much of a benchmark interpolated ground truth already solves, with hard
tracks, BI and burst point-frames for the motion it misses. Our uncertainty head (\cref{sec:negative}) followed evidential heads on frozen
backbones~\cite{zhu2026trust}; as in a calibration audit~\cite{deng2026calibration}, its calibration did not transfer
across datasets.

\section{MemWin and Study Design}
\label{sec:study}

\subsection{Query models on long videos}
\label{sec:study:models}
A feed-forward 4D query model $f$ jointly encodes a window of frames $W=(w_0,\dots,w_{V-1})$ and answers point queries
against it. We use the query
\begin{equation}
  \mathbf{X}_i^{v} = f\big(W;\; \mathbf{p}_i,\; s{=}0,\; t{=}v\big) \in \mathbb{R}^3,
  \label{eq:query}
\end{equation}
the 3D position, at the time of frame $w_v$, of the surface point under pixel $\mathbf{p}_i$ of frame $w_0$, in the
camera of $w_0$ and at a window-specific scale. Across windows, a track keeps its identity (it stays attached to its
query pixel, without re-association) only if it is queried from its own frame, here frame 0, and stays continuous only if the window-specific scales agree. We study UniQuery4R~\cite{chen2026uniquery4r},
which accepts windows of any length at a memory that grows with them (95\,GiB at 1000 frames), and
OpenD4RT~\cite{opend4rt}, an open implementation of D4RT~\cite{zhang2025efficiently} whose temporal embedding fixes
the clip to 32 frames. 4RC~\cite{luo20264rc}, added last (\cref{sec:confirm}), also encodes windows of any length, and
Point4D~\cite{jeon2026point4d} queries by 3D coordinates and ships its own long-video
inference. Each model runs at its own input resolution (\cref{sec:supp:repro}); we compare strategies within a model.

\subsection{MemWin}
\label{sec:study:memwin}
\definecolor{mwq}{HTML}{EDA100}\definecolor{mwm}{HTML}{8A5CD1}\definecolor{mwb}{HTML}{D3C5F2}
\definecolor{mwbad}{HTML}{D03B3B}\definecolor{mwink}{HTML}{52514E}\definecolor{mwblue}{HTML}{2A78D6}
\definecolor{mwteal}{HTML}{1BAF7A}\definecolor{mwgood}{HTML}{0E8A5F}
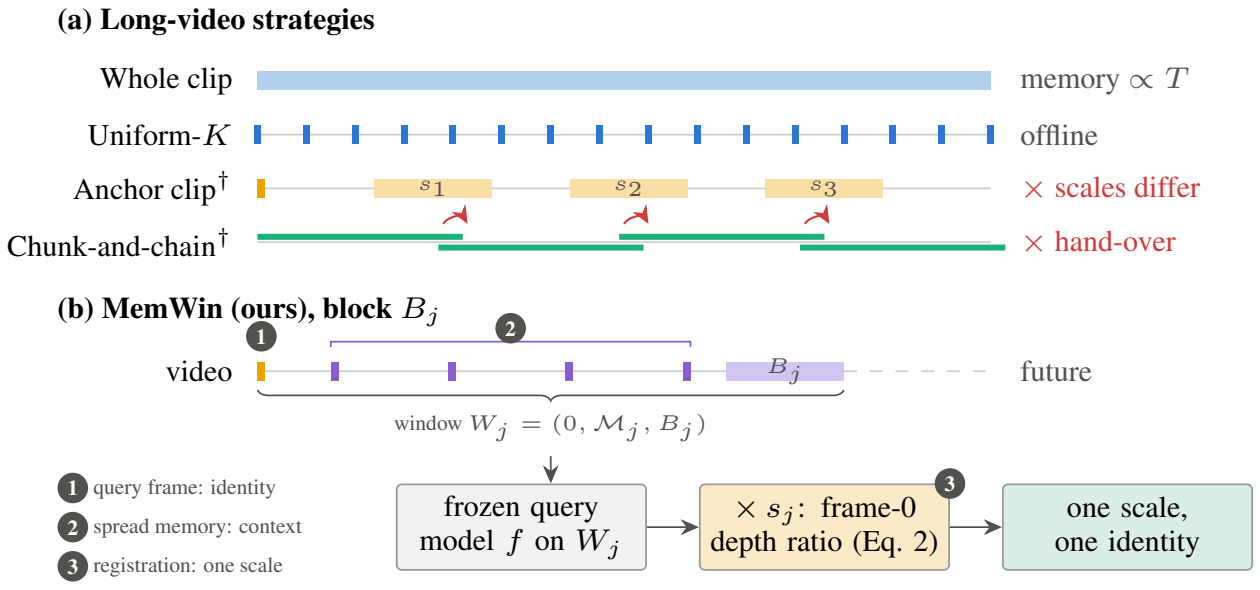
\begin{figure}[t]
\centering
\resizebox{\linewidth}{!}{%
\begin{tikzpicture}[x=0.4mm, y=4.4mm, font=\scriptsize, >={Stealth[length=1.5mm,width=1.3mm]},
  num/.style={circle, fill=mwink, text=white, font=\tiny\bfseries, inner sep=0.5pt, minimum size=2.5mm},
  box/.style={draw=mwink!60, rounded corners=1.2pt, fill=#1, align=center, inner sep=2pt, minimum height=7mm,
              text width=19mm, font=\scriptsize}]
  \def\T{150}
  \node[anchor=west, font=\scriptsize\bfseries] at (-44,1.1) {(a) Long-video strategies};
  \foreach \y/\name in {0/{Whole clip}, 1/{Uniform-$K$}, 2/{Anchor clip$^\dagger$}, 3/{Chunk-and-chain$^\dagger$}} {
    \node[anchor=east] at (-2,-\y) {\name};
    \draw[gray!40] (0,-\y) -- (\T,-\y);
  }
  \fill[mwblue!35] (0,-0.17) rectangle (\T,0.17);
  \node[anchor=west, text=mwink] at (\T+3,0) {memory $\propto T$};
  \foreach \k in {0,10,...,150} { \fill[mwblue] (\k-0.7,-1.17) rectangle (\k+0.7,-0.83); }
  \node[anchor=west, text=mwink] at (\T+3,-1) {offline};
  \fill[mwq] (0,-2.17) rectangle (1.6,-1.83);
  \foreach \s/\l in {24/1, 64/2, 104/3} {
    \fill[mwq!35] (\s,-2.17) rectangle (\s+24,-1.83);
    \node[font=\tiny, text=mwink] at (\s+12,-2) {$s_\l$};
  }
  \node[anchor=west, text=mwbad] at (\T+3,-2) {$\times$ scales differ};
  \foreach \s/\dy in {0/0.1, 37/-0.1, 74/0.1, 111/-0.1} { \draw[mwteal, line width=1.4pt] (\s,-3+\dy) -- (\s+42,-3+\dy); }
  \foreach \s in {37,74,111} { \draw[->, mwbad, line width=0.5pt] (\s+1,-2.66) to[bend left=60] (\s+6,-2.66); }
  \node[anchor=west, text=mwbad] at (\T+3,-3) {$\times$ hand-over};
  \node[anchor=west, font=\scriptsize\bfseries] at (-44,-4.3) {(b) MemWin (ours), block $B_j$};
  \node[anchor=east] at (-2,-5.4) {video};
  \draw[gray!40] (0,-5.4) -- (120,-5.4);
  \draw[gray!40, dashed] (120,-5.4) -- (\T,-5.4);
  \node[anchor=west, text=mwink] at (\T+3,-5.4) {future};
  \fill[mwq] (0,-5.57) rectangle (1.6,-5.23);
  \foreach \k in {15,39,63,87} { \fill[mwm] (\k,-5.57) rectangle (\k+1.6,-5.23); }
  \fill[mwb] (96,-5.57) rectangle (120,-5.23);
  \node[font=\tiny, text=mwink] at (108,-5.4) {$B_j$};
  \node[num] at (0.8,-4.75) {1};
  \draw[mwm, line width=0.4pt] (15,-4.95) -- (15,-4.85) -- (88.6,-4.85) -- (88.6,-4.95);
  \node[num] at (51.8,-4.6) {2};
  \draw[decorate, decoration={brace, mirror, amplitude=2.5pt}, mwink] (0,-5.75) -- (120,-5.75)
    node[midway, below=2pt, font=\tiny, text=mwink] (w) {window $W_j=(0,\mathcal{M}_j,B_j)$};
  \node[box=gray!10]   (f) at (54,-8.3)  {frozen query\\model $f$ on $W_j$};
  \node[box=mwq!22]    (s) at (116,-8.3) {$\times\, s_j$: frame-0\\depth ratio (Eq.~2)};
  \node[box=mwgood!15] (o) at (178,-8.3) {one scale,\\one identity};
  \node[num] at (s.north east) {3};
  \draw[->, mwink] (w.south) -- (w.south |- f.north);
  \draw[->, mwink] (f) -- (s);
  \draw[->, mwink] (s) -- (o);
  \node[anchor=west, font=\tiny, text=mwink, align=left] at (-44,-8.3)
    {\tikz[baseline=-0.6ex]\node[num]{1}; query frame: identity\\[1pt]
     \tikz[baseline=-0.6ex]\node[num]{2}; spread memory: context\\[1pt]
     \tikz[baseline=-0.6ex]\node[num]{3}; registration: one scale};
\end{tikzpicture}}
\caption{\textbf{Overview of MemWin.} (a) Strategies on one frame axis (frame 0 holds the queries;
$^\dagger$official modes); each official mode breaks one requirement (red). (b) MemWin encodes each block with the
query frame and memory frames spread over the past, runs the frozen model once per window and registers every window to
one scale (\cref{sec:study:memwin,sec:study:strategies}).}
\label{fig:strategies}
\end{figure}

MemWin (memory windows) meets both requirements without training. It runs a clip-trained model block by block,
encoding block $B_j=\{jL,\dots,(j{+}1)L{-}1\}$ with the window $W_j=(0,\mathcal{M}_j,B_j)$ (\cref{fig:strategies}).
\emph{Query frame:} frame 0 is in every window, so no track is ever handed over. \emph{Spread memory:}
$\mathcal{M}_j$ holds up to $M$ earlier block-end frames spread evenly over the history, so each block sees context from
the whole past. \emph{Registration:} all windows are put on one scale through the query
frame,
\begin{equation}
  s_j = \operatorname*{median}_{i}\; \frac{z\big(\mathbf{X}_i^{0}\,|\,W_0\big)}{z\big(\mathbf{X}_i^{0}\,|\,W_j\big)},
  \qquad
  \hat{\mathbf{X}}_i(t) = s_j\, \mathbf{X}_i^{v_j(t)}, \quad t\in B_j,
  \label{eq:scale}
\end{equation}
with $z(\cdot|W)$ the depth of the query point in frame 0 predicted in window $W$. MemWin outputs each block once its
$L$ frames have arrived (0.6\,s per 32-frame block for UniQuery4R), keeps only the earlier block-end frames from which
the memory is drawn ($T/L$ images) and uses a GPU memory that is constant in $T$. We use $L{=}32$, $M{=}8$ for UniQuery4R, $L{=}16$, $M{=}8$ for 4RC and $L{=}23$, $M{=}8$ for OpenD4RT (32-frame
windows); $M$, and $L$ for 4RC, were chosen on validation data (\cref{sec:supp:dev,sec:supp:full}). For Point4D, which
takes 3D queries, each window lifts the query pixels with its own depth at frame 0 and reuses the query embedding of the
first window ($L{=}39$, $M{=}8$, its 48-frame clip; \cref{sec:supp:t32}).

\subsection{Compared strategies}
\label{sec:study:strategies}
We compare MemWin with three alternatives that encode other subsets of the same frames (\cref{fig:strategies}).
\emph{Whole clip:} one encoding of all $T$ frames (UniQuery4R and 4RC), where it fits in GPU memory (\cref{tab:main}).
\emph{Official chunked modes:} OpenD4RT's \emph{anchor-clip} mode encodes, for every target frame, frame 0 plus the
31 frames up to the target and writes each clip's prediction at its own scale: it keeps the query frame but not the
scale. Point4D's \emph{chunk-and-chain} mode encodes 48-frame chunks with 8 frames of overlap, aligns chunks by
$\mathrm{Sim}(3)$ on the overlap and hands tracks over by their 3D endpoints: after the first chunk, no track is queried
from its own frame.

\emph{Uniform-$K$ + interpolation:} one encoding of the $K$ frames
$\operatorname{round}(\operatorname{linspace}(0,T{-}1,K))$ and per-coordinate linear interpolation of each track to the
other frames. $K$ is chosen on the validation split: $K{=}64$ for UniQuery4R (from $\{32,64,128\}$), $K{=}128$ for 4RC
(from $\{16,\dots,128\}$) and $K{=}32$, its clip length, for OpenD4RT; for Point4D and OpenD4RT's 48-frame weights we
add $K{=}48$, their clip length. It is offline and can only interpolate between its
frames.

\subsection{Data and protocol}
\label{sec:study:data}
We evaluate 3D point tracking from frame-0 queries (middle-frame queries in the supplement). PO-500/1000 are the first 500 or 1000 frames of the 13
PointOdyssey~\cite{zheng2023pointodyssey} test sequences, and PO-2000 the first 2000 frames of the seven that are
that long. DR-300 holds the first 300 frames of the 20 Dynamic Replica~\cite{karaev2023dynamicstereo} test
sequences (left camera), ADT-300 the 49 Aria Digital Twin~\cite{pan2023aria} clips of
WorldTrack~\cite{feng2025st4rtrack}, and PStudio-150 the 156 Panoptic Studio~\cite{joo2016panoptic} clips of
TAPVid-3D~\cite{koppula2024tapvid}. DR-late-600 takes frames 300--899 of the same 20 Dynamic Replica sequences with
queries at frame 300; no part of this study had seen these frames, and they were used once, for the confirmatory test
(\cref{sec:confirm}). ADT-long-1000/2000 are frames 0--999 and 0--1999 of 20 further Aria Digital Twin sequences
(Aria Digital Twin Dataset, Meta Reality Labs Research), not among those of ADT-300 and selected by a fixed rule; tracks
are built with TAPVid-3D's procedure (reproduced to float precision on five ADT-300 clips), and the sets were used once. HOT3D-500/1000 are the first 500 or 1000 frames of the 120 and 32 runs of
contiguous clips (gaps below 50\,ms) of the Aria recordings in the training split of HOT3D-Clips~\cite{banerjee2024hot3d};
the sets share frames, and the 120 clips come from 78 recordings of 9 people. Frames are re-projected to a linear camera; up to 1024 tracks per clip follow modelled objects
through their motion-capture poses, so they contain no background. For PointOdyssey and Dynamic Replica we sample up to 1024 tracks (seed 0) among those visible in
the first frame and annotated in every frame; for ADT and PStudio we use all first-frame-visible tracks. PointOdyssey
is in the training data of all four models, Dynamic Replica in that of OpenD4RT and Point4D; ADT, PStudio and HOT3D are in
none of the reported training sets.

Following WorldTrack and Point4D, trajectories are evaluated in the first frame's camera after one global median-norm
scale per sequence, with the end-point error (EPE, m), the average fraction of points within
$\{0.1,0.3,0.5,1.0\}$\,m (APD) and survival (the fraction of the video before a track first exceeds the threshold),
averaged over sequences. APD is our primary metric because it is bounded (\cref{sec:findings:oof}). We also stratify
errors by the ground-truth state of each point-frame (visible, occluded in the image, out of frame). Strategies are
compared with a paired bootstrap over sequences (10k resamples, 95\% CI); a difference is called non-inferior at a
margin only if its one-sided 95\% bound lies within it. Time is wall-clock model inference per clip, excluding decoding and resizing;
memory is PyTorch's peak allocation on one GPU (\cref{sec:supp:repro}).

\paragraph{Subsets.} Let $e_i(t)$ be the error of linearly interpolating ground-truth track $i$ at frame $t$ from 32
evenly spaced frames (an oracle diagnostic, no model). \emph{Dynamic} tracks
have a ground-truth path above 1\,cm, \emph{strong} tracks a maximum displacement of at least 10\,cm from their frame-0
position, and \emph{hard} tracks a mean $e_i(t)$ of at least 5\,cm; \emph{burst} point-frames have $e_i(t)\geq5$\,cm.
The beyond-interpolation score (BI) is, for each APD threshold, the fraction of point-frames with $e_i(t)$ at or
above it that a strategy gets within it, averaged over thresholds (with $\geq$100 such point-frames).

\begin{table*}[t]
\centering
\footnotesize
\setlength{\tabcolsep}{4pt}
\resizebox{\textwidth}{!}{%
\begin{tabular}{ll c cccccc ccc c}
\toprule
Model & Inference strategy & Online & PO-500 & PO-1000 & PO-2000 & DR-300 & ADT-300 & PStudio-150 & DR-late-600$^\star$ & ADT-long-1000$^\star$ & ADT-long-2000$^\star$ & s / GiB (PO-1000) \\
\midrule
UQ & Whole clip & -- & 0.710 & 0.674 & OOM & 0.837 & 0.744 & 0.851 & 0.828 & n/r & n/r & 163.7 / 95.0 \\
\rowcolor{memwinrow} UQ & MemWin (ours) & \checkmark & 0.707 & 0.702 & 0.799 & 0.827 & 0.715 & 0.847 & 0.820 & 0.757 & 0.740 & 18.6 / 12.7 \\
UQ & Uniform-64 + interp. & -- & 0.714 & 0.699 & 0.792 & 0.838 & 0.746 & 0.856 & 0.832 & 0.787 & 0.776 & 1.2 / 14.8 \\
\midrule
OD & Anchor clip (official) & \checkmark & 0.370 & 0.324 & 0.352 & 0.714 & 0.348 & 0.754 & 0.693 & 0.297 & 0.269 & 297.3 / 8.3 \\
\rowcolor{memwinrow} OD & MemWin (ours) & \checkmark & \textbf{0.520} & \textbf{0.483} & \textbf{0.536} & \textbf{0.747} & \textbf{0.530} & \textbf{0.783} & \textbf{0.729} & \textbf{0.491} & \textbf{0.415} & 54.3 / 7.6 \\
OD & Uniform-32 + interp. & -- & 0.535 & 0.495 & 0.488 & 0.759 & 0.580 & 0.803 & 0.729 & 0.621 & 0.495 & 1.4 / 7.6 \\
OD & Uniform-48 + interp.$^\dagger$ & -- & 0.538 & 0.514 & 0.538 & 0.757 & 0.586 & 0.794 & 0.727 & -- & -- & 2.4 / 7.6 \\
\midrule
4RC & Whole clip & -- & 0.614 & OOM & OOM & 0.762 & 0.651 & 0.709 & 0.771 & OOM & OOM & -- \\
\rowcolor{memwinrow} 4RC & MemWin (ours) & \checkmark & 0.616 & 0.626 & 0.733 & 0.759 & 0.645 & 0.681 & 0.766 & 0.804 & 0.782 & 148.9 / 9.3 \\
4RC & Uniform-128 + interp. & -- & 0.622 & 0.622 & 0.733 & 0.760 & 0.651 & 0.708 & 0.773 & 0.811 & 0.789 & 23.8 / 23.5 \\
\midrule
P4D & Chunk-and-chain (official) & \checkmark & 0.468 & 0.394 & 0.321 & 0.582 & 0.531 & 0.725 & 0.495 & 0.179 & 0.091 & 122.2 / 25.9 \\
\rowcolor{memwinrow} P4D & MemWin (ours) & \checkmark & \textbf{0.517} & \textbf{0.517} & \textbf{0.671} & \textbf{0.640} & \textbf{0.651} & \textbf{0.736} & \textbf{0.557} & \textbf{0.737} & \textbf{0.729} & 149.7 / 17.9 \\
P4D & Uniform-48 + interp. & -- & 0.548 & 0.534 & 0.702 & 0.602 & 0.692 & 0.755 & 0.555 & -- & -- & 5.3 / 17.8 \\
\bottomrule
\end{tabular}}
\caption{\textbf{APD of every inference strategy}. UQ = UniQuery4R, OD = OpenD4RT, P4D = Point4D; 4RC was added, with its configuration and predictions fixed in advance, after the other results (\cref{sec:confirm}); so was MemWin for Point4D (\cref{sec:supp:t32}). Online: uses only past frames and the current block or clip; the other strategies need the whole video. $^\star$Pre-registered sets, never used before, all configurations fixed in advance: DR-late-600, Dynamic Replica test frames 300--899; ADT-long, 20 unseen real Aria Digital Twin sequences (\cref{sec:confirm}). Shaded: MemWin (ours); bold: the more accurate of MemWin and the official mode of the same model. OOM: out of memory on one 141\,GB GPU (4RC: above the 95.6\,GiB of the GPU it was pre-registered on, from a memory probe at 1000 frames; not run); n/r: not run, about 156\,GiB needed at 1000 frames. $^\dagger$OpenD4RT's 48-frame weights. Uniform-$K$: one encoding of $K$ frames spread evenly over the video, tracks linearly interpolated in time; $K$ chosen on the validation split (48: the clip length of the model). Time and memory on one data-centre GPU (uniform-48 rows and P4D MemWin: a second GPU of the same generation; 4RC: a newer GPU with memory capped at 95.6\,GiB).}
\label{tab:main}
\end{table*}

\subsection{Development and test discipline}
\label{sec:study:discipline}
Every design and hyper-parameter decision used the PointOdyssey validation split (15 sequences) or Dynamic Replica
validation clips, and was written down with criteria for success and abandonment before it was run. The MemWin
configuration was frozen before any of our methods saw a test set, and each test set was then evaluated once per
configuration. Baseline results on the PO, ADT and PStudio test sets date from reproducing the
baselines. The uniform-$K$ baselines, the 2000-frame clips and several ablations followed the first test
results, so \cref{sec:confirm} re-tests every finding on data no part of the study had used. Analyses defined
after the test results are marked post hoc; \cref{tab:supp_prereg} records, for every pre-registration, when it was
written and which results were known then. Inference is deterministic, so intervals are over sequences (other query
samples: \cref{tab:supp_seeds,tab:supp_m03}). Designs that missed their pre-registered criteria are reported in \cref{sec:negative}.

\section{Results}
\label{sec:findings}

\subsection{MemWin restores what chunked inference loses}
\label{sec:findings:scale}
Both official chunked modes lose accuracy between their clips, each by breaking one requirement of
\cref{sec:study:models}. OpenD4RT's anchor-clip mode, its weakest strategy on every set, writes each clip's prediction
at that clip's own scale, and these clips drift against the protocol's single global scale (\cref{fig:scale_drift});
giving each 23-frame segment a scale fitted to the ground truth (an oracle) closes 37--73\% of the gap to uniform-32
(post hoc, \cref{tab:supp_f2}). Point4D's chunk-and-chain mode loses accuracy at its hand-overs: re-initialising the
queries from the ground truth at each hand-over closes all of the gap on PO-1000, whereas a per-chunk scale closes only
10--17\% of it on PointOdyssey (\cref{tab:supp_t15}).

\begin{figure}[t]
\centering
\includegraphics[width=\linewidth]{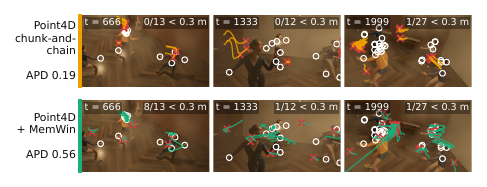}
\caption{\textbf{Point4D on a 2000-frame video: chunk-and-chain vs.\ MemWin} (PointOdyssey test clip chosen by rule:
median per-clip APD gain; frames brightened). White rings: ground truth; dots: within 0.3\,m in 3D, crosses: farther
(true cameras, global scale); lines: last 20 frames of 40 strongly moving tracks. Over the clip, 6\% (chunk-and-chain)
and 43\% (MemWin) of the visible point-frames of strongly moving tracks lie within 0.3\,m. Chunk-and-chain was re-run
for this clip (APD 0.192; logged 0.193).}
\label{fig:qual}
\end{figure}

\paragraph{MemWin avoids both losses.} Every window keeps the query frame, so no track is handed over, and
registration through it shares one scale (\cref{sec:study:memwin}). MemWin raises OpenD4RT's APD over its anchor-clip
mode on all eleven sets, by 0.03--0.19, in under a fifth of its time (\cref{tab:main,tab:hot3d}). Ported to Point4D with
configuration and predictions fixed in advance, it raises Point4D's APD over chunk-and-chain on nine of eleven sets with
intervals above zero, by 0.12--0.64 on PO-1000, PO-2000 and ADT-long, and is significantly worse on none
(\cref{tab:supp_t32}; one clip in \cref{fig:qual}). Its GPU memory does not grow with the video: at 2000 frames
MemWin keeps UniQuery4R at 12.7\,GiB and OpenD4RT at 7.6\,GiB, whereas whole-clip encoding needs 95\,GiB for
UniQuery4R at 1000 frames and runs out of memory at 2000 (\cref{tab:main}; supplementary \cref{fig:supp_efficiency}).

\paragraph{What each component adds.} In the validation ablation (\cref{tab:mw_ablation}), UniQuery4R and OpenD4RT
lose 0.104 and 0.124 APD on PO-val-1000 without memory, and a memory of the 8 most recent block-end frames recovers
only 34\% and 43\% of that loss, so the memory helps because it spans the whole past. Registration matters for
UniQuery4R and 4RC ($-$0.131 and $-$0.094 without it) but little for OpenD4RT ($-$0.014), whose windows already agree in
scale: relative to the first window, their scales vary about half as much as those of the other two models (post hoc,
\cref{sec:supp:mw}). On the test sets, a minimal deployable fix of the anchor clip, windows of frame 0 and the
current block registered through frame 0 but without memory, closes 8--49\% of the gap to uniform-32; the spread memory
of MemWin closes another 23--64\% (post hoc, \cref{tab:supp_f2}).

\begin{table}[t]
\centering
\footnotesize
\setlength{\tabcolsep}{3pt}
\resizebox{\columnwidth}{!}{%
\begin{tabular}{ll c c c}
\toprule
Model & Variant & PO-val-1000 & $\Delta$ [95\% CI] & PO-val-500 \\
\midrule
UQ & MemWin (ours) & 0.625 & -- & 0.637 \\
UQ & \quad without registration & 0.494 & $-$.131 [$-$.218, $-$.069] & 0.501 \\
UQ & \quad recent instead of spread memory & 0.557 & $-$.068 [$-$.157, $-$.006] & 0.621 \\
UQ & \quad without memory & 0.521 & $-$.104 [$-$.187, $-$.045] & 0.564 \\
\midrule
OD & MemWin (ours) & 0.392 & -- & 0.461 \\
OD & \quad without registration & 0.378 & $-$.014 [$-$.030, $-$.001] & 0.429 \\
OD & \quad recent instead of spread memory & 0.321 & $-$.072 [$-$.146, $-$.015] & 0.403 \\
OD & \quad without memory & 0.268 & $-$.124 [$-$.198, $-$.062] & 0.336 \\
\midrule
4RC & MemWin (ours) & 0.499 & -- & -- \\
4RC & \quad without registration & 0.405 & $-$.094 [$-$.185, $-$.028] & -- \\
\bottomrule
\end{tabular}}
\caption{\textbf{MemWin components} (validation only, pre-registered). APD on PointOdyssey validation; $\Delta$: paired difference to the full method on PO-val-1000, run in the same job. Without registration, each window keeps its own predicted scale; recent: the last 8 block-end frames instead of 8 spread over the history. 4RC (10\,min per clip) ran on PO-val-1000 only.}
\label{tab:mw_ablation}
\end{table}

\subsection{Sparse coverage suffices offline}
\label{sec:findings:coverage}
How much of a long video must a model see? Up to 1000 frames and scored offline in the world frame, one encoding of $K$
frames spread over the video is as accurate as the densest strategy of the same model at a fraction of its cost
(\cref{tab:main,fig:pareto}). Uniform-$K$ comes within 0.012 APD of whole-clip encoding and MemWin, is often more
accurate, and its model inference is 6--39$\times$ faster than that of MemWin (PO-1000: 1.2\,s for UniQuery4R, 1.4\,s
for OpenD4RT, 24\,s for 4RC). One-sided bounds show non-inferiority at this margin in 42 of 47 comparisons (post hoc,
\cref{tab:supp_t30b}); the margin is the gap a middle-frame-query check found on
PO-1000 (\cref{sec:supp:robust}). The result holds for each model, Point4D with MemWin included (\cref{tab:main,tab:supp_4rc,tab:supp_t32}); for UniQuery4R,
uniform-64 needs 14--19\,GiB instead of up to 95\,GiB for whole-clip encoding. Uniform-$K$ also beats every official
chunked mode, Point4D's on all seven sets where both ran (by 0.02--0.38 APD), and the 3D tracker SpatialTrackerV2 by
0.13--0.46 APD on PO and DR (\cref{tab:supp_t11}).

\paragraph{Why sparse coverage suffices.} Three observations explain this. (i) Outside PointOdyssey, uniform-$K$ loses
almost nothing between its encoded frames: interpolating correct positions at those frames would cost almost no APD
(\cref{sec:findings:interp}), so nearly all of its error comes from its predictions at the encoded frames, and
cubic-spline instead of linear interpolation changes its APD by at most 0.0013 on every set (\cref{tab:supp_spline}).
(ii) These predictions do not improve with density: at a fixed span of 64 frames, encoding all 64 frames instead of 32
does not raise UniQuery4R's APD ($-$0.001; \cref{tab:supp_t18}). (iii) Unlike the official chunked modes, one encoding
predicts every frame from the query frame within a single window, so it meets both requirements of
\cref{sec:study:models}. On current benchmarks, accuracy therefore depends on how well the encoded frames cover the video
rather than on how densely they sample it. The $K$ sweep in supplementary \cref{fig:ksweep} is consistent with this: uniform-$K$ improves with $K$
and saturates, and for UniQuery4R it reaches MemWin at about twice the $K$ at which ground-truth interpolation first
scores 0.95 APD, so the $K$ a video needs follows how hard its motion is to interpolate.

\paragraph{Where MemWin stays ahead.} At 2000 frames on PointOdyssey, whose tracks interpolation often misses
(\cref{sec:findings:interp}), MemWin is better on dynamic points for all three query models, with intervals excluding
zero; up to 1000 frames, uniform-$K$ stays within 0.012 APD of every dense strategy on dynamic and strong tracks,
except UniQuery4R on HOT3D-1000 (\cref{sec:study:data}; post hoc, \cref{tab:supp_dyn}). Scored in each frame's own
camera (as TAPVid-3D scores), a sparse strategy must also interpolate the camera, which is much harder than
interpolating tracks in the world frame: ground-truth cameras kept at 32 frames give a 2D accuracy of only 0.27 on
ADT-long-1000 (0.99 on Dynamic Replica; post hoc, \cref{tab:supp_pose}). Uniform-$K$ therefore loses 2D accuracy to
MemWin on ADT-long-1000 and PO-1000 (\cref{tab:supp_t14}), for UniQuery4R through its cameras, not its tracks: mapping
uniform-64's tracks with MemWin's cameras recovers the loss on ADT-long-1000 and 82\% of it on PO-1000 (post hoc,
\cref{tab:supp_t21}).

\begin{figure}[t]
\centering
\includegraphics[width=\linewidth]{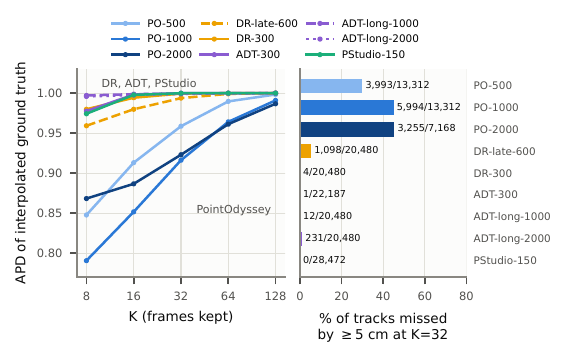}
\caption{\textbf{Ground-truth interpolation on the benchmarks.} Left: APD of ground-truth tracks kept at $K$ evenly
spaced frames and linearly interpolated (no model). Right: tracks this misses by $\geq$5\,cm on average at $K{=}32$.
Values: supplementary \cref{tab:interp}.}
\label{fig:interp}
\end{figure}

\subsection{What the benchmarks test}
\label{sec:findings:interp}
\paragraph{Interpolated ground truth.} \Cref{fig:interp} keeps the
\emph{ground-truth} tracks at $K$ evenly spaced frames and interpolates them linearly (the oracle diagnostic of
\cref{sec:study:data}). On Dynamic Replica, ADT (also at 2000 frames) and PStudio, this reaches APD $\geq$ 0.994 at
$K{=}32$ at the protocol's thresholds, and on PointOdyssey it loses 4--8\%. Per track (\cref{fig:interp}, right),
32-frame interpolation misses 30--45\% of the PointOdyssey tracks by 5\,cm or more, 5\% on DR-late-600 and at most 1.1\%
on every other set, real 2000-frame videos included. At these thresholds the benchmarks thus measure little temporal
interpolation difficulty: their difficulty lies in predicting positions from images, not in following motion between
frames. On such data a
method that recovers the motion between frames cannot be told apart from one that interpolates it, which is why we also
score hard tracks, BI and burst point-frames.

\begin{table*}[t]
\centering
\footnotesize
\setlength{\tabcolsep}{4pt}
\begin{tabular}{ll cccccccc}
\toprule
 & & \multicolumn{2}{c}{PO-500} & \multicolumn{2}{c}{PO-1000} & \multicolumn{2}{c}{PO-2000} & \multicolumn{2}{c}{DR-late-600$^\star$} \\
Model & Inference strategy & hard & BI & hard & BI & hard & BI & hard & BI \\
\midrule
UQ & Whole clip & 0.600 & 0.320 & \textbf{0.667} & 0.455 & OOM & OOM & 0.667 & \textbf{0.380} \\
UQ & MemWin (ours) & 0.605 & \textbf{0.324} & 0.664 & \textbf{0.469} & \textbf{0.765} & \textbf{0.606} & 0.650 & 0.375 \\
UQ & Uniform-64 + interp. & \textbf{0.606} & 0.291 & 0.654 & 0.384 & 0.720 & 0.512 & \textbf{0.667} & 0.348 \\
\midrule
OD & Anchor clip (official) & 0.340 & 0.134 & 0.360 & 0.175 & 0.368 & 0.275 & 0.606 & 0.236 \\
OD & MemWin (ours) & \textbf{0.445} & \textbf{0.201} & \textbf{0.496} & \textbf{0.264} & \textbf{0.513} & \textbf{0.373} & \textbf{0.636} & \textbf{0.269} \\
OD & Uniform-32 + interp. & 0.424 & 0.076 & 0.491 & 0.111 & 0.444 & 0.137 & 0.600 & 0.069 \\
\midrule
P4D & Chunk-and-chain (official) & 0.412 & 0.117 & 0.397 & 0.164 & 0.352 & 0.206 & 0.402 & 0.169 \\
\bottomrule
\end{tabular}
\caption{\textbf{Where interpolation fails}. \emph{hard}: APD on the tracks that ground-truth linear interpolation from 32 evenly spaced frames misses by 5\,cm or more on average (30\%, 45\%, 45\%, 5\% of the tracks; DR-300, ADT-300 and PStudio-150 have 4, 1 and 0 such tracks; ADT-long-1000 and -2000 have 12 and 231 of 20,480 (in 2 and 11 of 20 clips), too few for the pre-registered inclusion rule (supplementary \cref{tab:supp_adtlong})). \emph{BI} (beyond interpolation): among the point-frames where that interpolation errs by more than a threshold, the fraction a strategy gets within it, averaged over the APD thresholds. Means over sequences; bold: best within a model.}
\label{tab:hard}
\end{table*}

\paragraph{Hard tracks: where density pays off.} On hard tracks and BI (\cref{sec:study:data},
\cref{tab:hard,fig:hard_example}; defined and predicted in advance), MemWin scores higher on BI than uniform-$K$ for
both models on every set, with intervals above zero on PO-1000 and PO-2000, and its advantage in hard-track APD grows
with video length, from no significant difference at 500 frames to $+$0.046 (UniQuery4R) and $+$0.069 (OpenD4RT) at
2000 frames, where it is better on all seven sequences. MemWin encodes every frame and so observes the motion between
the reference frames, which uniform-$K$ can only interpolate. OpenD4RT's uniform-32, which encodes exactly the 32
reference frames, accordingly stays at a BI of 0.07--0.14, close to pure interpolation; UniQuery4R's uniform-64 encodes
twice as many and reaches 0.29--0.51. Over all tracks, the many easily interpolated ones dilute these differences, and
on current data the hard subset shows them only on PointOdyssey and DR-late-600. With each model's $K$ or a grid-free
definition, MemWin remains better at 2000 frames (post hoc, \cref{tab:supp_hard_defs}). Point4D shows the same pattern: with
MemWin, its BI on PO-500/1000/2000 and DR-late-600 is above that of uniform-48 on all four sets (by 0.05--0.13) and
above that of chunk-and-chain on three, all with intervals above zero (\cref{sec:supp:t32}); at 5\,cm, PointOdyssey's dynamic
points leave ample headroom (all strategies $\leq$0.25; \cref{tab:supp_fine}).

\section{Confirmatory Tests on Unseen Data}
\label{sec:confirm}
To confirm the findings of \cref{sec:findings} on data no part of the study had used, we fixed five predictions and
every configuration before evaluating anything on the unseen frames of DR-late-600, and evaluated each strategy once.

All five predictions met their pre-registered criteria (supplementary \cref{tab:confirm}). Uniform-$K$ was above
MemWin for UniQuery4R, with an interval excluding zero, and tied for OpenD4RT.

\paragraph{Real long videos.} For real video beyond 300 frames from unseen scenes, we fixed the construction of ADT-long
and eight predictions before downloading any Aria Digital Twin data, and ran each strategy once
(supplementary \cref{tab:confirm_adt}): five met their criteria, one failed and two could not be tested. Both findings hold on real
video: MemWin lifts the official modes by 0.15--0.64 APD (\cref{tab:main}), and offline uniform-$K$ is above MemWin, with
intervals above zero for both models. The real videos are as
easy to interpolate as the other sets at the standard thresholds (32-frame ground truth: 1.000 and 0.999 APD), though
not on moving points at 5\,cm (0.839 at 2000 frames).

\begin{table}[t]
\centering
\footnotesize
\setlength{\tabcolsep}{2.5pt}
\resizebox{\linewidth}{!}{%
\begin{tabular}{ll cccc cccc}
\toprule
 & & \multicolumn{4}{c}{HOT3D-500 (120 clips)} & \multicolumn{4}{c}{HOT3D-1000 (32 clips)} \\
Model & Inference strategy & all & strong & burst & BI & all & strong & burst & BI \\
\midrule
UQ & Uniform-64 + interp. & .830 & .770 & .766 & .322 & .785 & .737 & .743 & .283 \\
UQ & MemWin (ours) & \textbf{.835} & \textbf{.782} & \textbf{.798} & \textbf{.477} & \textbf{.793} & \textbf{.754} & \textbf{.794} & \textbf{.451} \\
UQ & Whole clip & .815 & .754 & .761 & .342 & -- & -- & -- & -- \\
\midrule
OD & Uniform-32 + interp. & \textbf{.723} & \textbf{.638} & .596 & .092 & .648 & .577 & .522 & .042 \\
OD & MemWin (ours) & .698 & .616 & .598 & \textbf{.136} & \textbf{.650} & \textbf{.587} & .545 & .099 \\
OD & Anchor clip (official) & .648 & .573 & \textbf{.639} & .122 & .602 & .551 & \textbf{.624} & \textbf{.116} \\
\midrule
4RC & Uniform-128 + interp. & .690 & .578 & .532 & .107 & \textbf{.658} & \textbf{.577} & .500 & .049 \\
4RC & MemWin (ours) & \textbf{.692} & \textbf{.580} & \textbf{.538} & \textbf{.126} & .655 & .575 & \textbf{.502} & \textbf{.071} \\
\midrule
P4D & Uniform-48 + interp. & \textbf{.699} & \textbf{.650} & .637 & .092 & \textbf{.647} & \textbf{.589} & .571 & .037 \\
P4D & Chunk-and-chain (official) & .670 & .638 & \textbf{.674} & \textbf{.125} & .568 & .550 & \textbf{.626} & \textbf{.112} \\
\bottomrule
\end{tabular}}
\caption{\textbf{HOT3D-Long} (pre-registered, amended before any model run). APD over all point-frames, on tracks moving $\geq$10\,cm (strong), on point-frames that 32-frame interpolation misses by $\geq$5\,cm (burst), and BI. Bold: best of the model. Paired differences: \cref{tab:supp_t25}.}
\label{tab:hot3d}
\end{table}

\paragraph{HOT3D-Long.} ADT-long cannot test \cref{sec:findings:interp} on real video, so we built HOT3D-Long from
hand--object manipulation recordings, fixing its construction, gates and predictions before reading any pose. Its
tracks move (71\% by $\geq$10\,cm) but are easy to interpolate on average: 32-frame ground truth reaches 0.996 APD, and
no track is hard at 1000 frames, below the 5\% feasibility gate. A moving track's interpolation error has a median peak
of 15\,cm but a median mean of 1\,cm, so per-track averages hide short bursts. After seeing these ground-truth
statistics but before any model run, we therefore amended the protocol (\cref{sec:supp:hot3d}): burst point-frames
(5.0\% of the point-frames at 1000 frames; \cref{sec:study:data}) replace hard tracks, and strong tracks replace dynamic
points.

All four remaining predictions met their criteria, which were stated on point estimates (\cref{tab:hot3d}). Over all
points at 500 frames, uniform-$K$ is within the 0.012 margin of MemWin for all three models (UniQuery4R
$-$0.005, OpenD4RT $+$0.024, 4RC $-$0.002), and on strong tracks as well (UniQuery4R $-$0.0116; one-sided
bounds in \cref{tab:supp_t30b}). On burst point-frames at 1000
frames, MemWin is more accurate for UniQuery4R ($+$0.052) and OpenD4RT ($+$0.024), with intervals above zero,
but not for 4RC ($+$0.003); at 500 frames only for UniQuery4R ($+$0.032). BI agrees. HOT3D-Long thus provides real
video on which denser inference pays off, in short bursts that per-track averages hide. Resampling the 78 recordings instead of the clips, or leaving out one of the 9 people,
changes none of these burst and BI conclusions (post hoc, \cref{tab:supp_t30a}).

Dense context helps the official modes on burst point-frames too: they are more accurate than uniform-$K$ there
(OpenD4RT's anchor clip $+$0.102 at 1000 frames, interval above zero; Point4D $+$0.055). Two follow-ups fixed in advance
locate these gains mostly in the predictions at the frames uniform-$K$ also encodes, and for OpenD4RT in context frames
near the target (\cref{sec:supp:t28,sec:supp:t29}).

\paragraph{A third query model.} For 4RC, added last, all three predictions fixed in advance held (DR-late-600: uniform-128
$+$0.007 [$+$.001, $+$.014] over MemWin; \cref{tab:supp_4rc}).

\section{Conclusion}
\label{sec:conclusion}
\label{sec:recommendations}
Clip-trained 4D query models could track any point through long videos, but their official long-video modes lose
accuracy between chunks, because each breaks one of two requirements of point tracking: every track keeps its identity
from the query frame, and all predictions share one scale. MemWin restores both without retraining. Every window keeps
the query frame and a memory spread over the whole past and is registered to one scale, so a clip-trained model runs
online at constant memory and improves on both official modes on nearly every test set. Our study also reveals what
current benchmarks measure: offline and up to 1000 frames, one encoding of a few evenly spread frames with interpolated
tracks matches dense inference at a fraction of its cost (\cref{tab:supp_summary}), because their motion is largely
interpolable at the standard thresholds. Where it is not, at 2000 frames on PointOdyssey and on HOT3D-Long's burst
point-frames, dense inference pays off, and this is the motion on which long-video 4D methods should be compared.

\paragraph{Recommendations.} (i) Online, for accuracy over all points, run clip-trained models with MemWin rather than
chunk by chunk. (ii) Report
uniform-$K$ as the offline baseline and MemWin as the online one; in each frame's camera, uniform-$K$ needs cameras from
elsewhere. (iii) Evaluate with a bounded metric such as APD, stratified by visibility, and on the motion that
interpolation misses: dynamic points at a few centimetres, hard tracks and burst point-frames.

\paragraph{Limitations.} Our findings concern frozen models with frame-0 queries, scored offline in a shared frame after
one global scale at the protocol's thresholds. On real video, the benefit of dense inference is measured on HOT3D-Long's
burst point-frames, defined from its ground-truth statistics before any model run; the gain lies mostly at frames
uniform-$K$ also encodes (\cref{sec:supp:t28}), and on ADT-long's burst point-frames MemWin and uniform-$K$ are not
distinguishable (\cref{sec:supp:t30}). HOT3D-Long tracks modelled objects over 500 and 1000 frames, DR-late-600 shares
its scenes with DR-300, and burst point-frames use 32 reference frames for every model. Intervals are over sequences
(7 on PO-2000; \cref{tab:supp_t30c}) and uncorrected for multiple comparisons. The study covers the four query models
with public code.

\clearpage
{
    \small
    \bibliographystyle{ieeenat_fullname}
    \bibliography{main}
}

\clearpage
\setcounter{page}{1}
\maketitlesupplementary
\appendix   
\crefname{appendix}{Sec.}{Secs.}\crefname{subappendix}{Sec.}{Secs.}

\paragraph{Reading guide.} Memory windows are the method called MemWin in the main text (\cref{sec:study:memwin}).
The evidence for MemWin comes first: its component ablation and its pre-registered port to Point4D
(\cref{sec:supp:mw}), and its rows in every test table (\cref{sec:supp:full}). For the offline finding,
\cref{tab:supp_summary} sorts the paired comparisons of uniform-$K$ with the dense and
official strategies by evaluation protocol. Over all points in the world frame at the standard thresholds, uniform-$K$ is rarely worse
than a dense strategy; in each frame's camera and where interpolation errs (hard tracks, BI, burst point-frames) it is
worse far more often. The other main claims rest on \cref{sec:supp:full} (all test
metrics), \cref{sec:supp:hot3d} (HOT3D-Long) and \cref{sec:supp:t30} (statistical sensitivity); robustness checks and
post-hoc analyses are in \cref{sec:supp:robust,sec:supp:posthoc}; designs that did not work are in
\cref{sec:supp:ondemand,sec:supp:dev,sec:supp:head}; reproducibility and disclosures, including when each
pre-registration was written and what was known then (\cref{tab:supp_prereg}), are in
\cref{sec:supp:repro,sec:supp:disclosure}.

\begin{table*}[t]
\centering
\footnotesize
\setlength{\tabcolsep}{3pt}
\resizebox{\textwidth}{!}{%
\begin{tabular}{lcccccccp{6.2cm}}
\toprule
Protocol & UQ & UQ & OD & 4RC & 4RC & OD & P4D & uniform-$K$ worse on \\
 & whole clip & memory windows & memory windows & whole clip & memory windows & anchor clip & chunk-and-chain & \\
\midrule
\multicolumn{9}{l}{\emph{World frame (first frame's camera, one global scale)}} \\
\quad all points, standard thresholds & 4/3/0 & 6/5/0 & 6/4/1 & 2/2/1 & 5/6/0 & 11/0/0 & 7/2/0 & OD windows: PO-2000; 4RC whole: DR-300 \\
\quad moving points, standard thresholds & 2/5/0 & 5/5/1 & 3/6/2 & 1/4/0 & 3/7/1 & 10/1/0 & 4/5/0 & UQ windows: PO-2000; OD windows: PO-2000, HOT3D-1000; 4RC windows: PO-2000 \\
\quad all points, 0.05\,m & 3/4/0 & 5/6/0 & 3/8/0 & -- & 2/0/0 & 8/3/0 & 6/3/0 & none \\
\quad moving points, 0.05\,m & 3/4/0 & 3/7/1 & 2/7/2 & -- & 2/0/0 & 5/6/0 & 2/7/0 & UQ windows: PO-2000; OD windows: PO-2000, DR-late-600 \\
\quad all points, queries from the middle frame & 0/2/1 & 2/1/0 & 3/0/0 & -- & -- & -- & -- & UQ whole: PO-1000 \\
\multicolumn{9}{l}{\emph{Each frame's own camera}} \\
\quad 2D $<\delta_\mathrm{avg}$, the models' own cameras & 1/2/0 & 0/2/2 & 0/1/3 & -- & -- & 0/4/0 & 1/2/0 & UQ windows: PO-1000, ADT-l-1000; OD windows: PO-1000, DR-late-600, ADT-l-1000 \\
\multicolumn{9}{l}{\emph{Where interpolation errs (world frame)}} \\
\quad hard tracks, APD & 0/2/1 & 0/3/1 & 0/2/2 & -- & 0/4/0 & 2/2/0 & -- & UQ whole: PO-1000; UQ windows: PO-2000; OD windows: PO-2000, DR-late-600 \\
\quad BI & 0/1/3 & 0/4/4 & 0/2/6 & -- & 0/4/2 & 0/3/3 & 0/1/1 & UQ whole: PO-500, PO-1000, DR-late-600; UQ windows: PO-1000, PO-2000, HOT3D-500, HOT3D-1000; OD windows: PO-500, PO-1000, PO-2000, DR-late-600, HOT3D-500, HOT3D-1000; 4RC windows: PO-1000, PO-2000; OD anchor: PO-2000, DR-late-600, HOT3D-1000; P4D chunk: HOT3D-1000 \\
\quad burst point-frames, APD & 0/1/0 & 0/3/4 & 0/4/3 & -- & 0/2/0 & 0/0/2 & 0/0/2 & UQ windows: PO-1000, PO-2000, HOT3D-500, HOT3D-1000; OD windows: PO-2000, DR-late-600, HOT3D-1000; OD anchor: HOT3D-500, HOT3D-1000; P4D chunk: HOT3D-500, HOT3D-1000 \\
\bottomrule
\end{tabular}}
\caption{\textbf{Where uniform-$K$ wins and loses, by evaluation protocol} (post hoc summary of paired comparisons reported elsewhere; no new model run). Each cell counts the sets on which uniform-$K$ of the same model ($K{=}64$ UQ, 32 OD, 128 4RC, 48 P4D) is better / not distinguishable / worse than the strategy of the column: the 95\% paired bootstrap interval over sequences (10k resamples) of uniform-$K$ $-$ strategy lies above zero / includes zero / lies below zero. An interval that includes zero does not show equivalence, and intervals are not corrected for multiple comparisons. A set counts when the comparison was run and has an interval; --: not evaluated. Sets: PO-500/1000/2000, DR-300, ADT-300, PStudio-150, DR-late-600, ADT-long-1000/2000, HOT3D-500/1000. Moving points: path $>$1\,cm, on HOT3D-Long tracks moving $\geq$10\,cm. Sources: standard thresholds \cref{tab:supp_t30b} (OpenD4RT's anchor clip from the logged per-sequence values of \cref{tab:main}); 0.05\,m the records behind \cref{tab:supp_dyn}, from regenerated predictions; middle-frame queries \cref{tab:supp_midquery}; each frame's camera \cref{tab:supp_t14}; hard tracks and BI \cref{tab:hard} (4RC from its logged per-sequence values), the sets where hard tracks are numerous; burst point-frames and BI on ADT-long \cref{tab:supp_t30d} (rebuilt query sample, \cref{tab:supp_m03}); HOT3D-Long \cref{tab:supp_t25}.}
\label{tab:supp_summary}
\end{table*}

\section{MemWin: components and Point4D}
\label{sec:supp:mw}
\paragraph{Component ablation (\cref{tab:mw_ablation}).} Written down before it was run, on validation data only: the
MemWin configurations of \cref{tab:main} (frozen code, block length and memory unchanged) with the
registration of \cref{eq:scale} switched off ($s_j{=}1$, every window keeps its own predicted scale), and, for
OpenD4RT, the 8 most recent block-end frames instead of 8 spread ones, or no memory. Each variant ran in the same job,
on the same GPU type, as the full method it is compared with; 4RC (10\,min per clip) ran on PO-val-1000 only.
UniQuery4R's memory variants had been run during development (\cref{sec:supp:dev}) on a server we no longer have,
without the per-sequence values needed for paired intervals, so they were run again in one job (they reproduce the
development values within 0.001 APD; predicted: within 0.005). Predictions: without registration each model loses at
least 0.02 APD on PO-val-1000 (not confirmed: UniQuery4R and 4RC lose 0.131 and 0.094, OpenD4RT only 0.014); for
OpenD4RT, spread memory $>$ recent memory $>$ no memory (confirmed, both steps with intervals above zero, as for
UniQuery4R).

\paragraph{Why registration matters less for OpenD4RT (post hoc).} Every window contains frame 0, so the runs with and
without registration differ only by the scale $s_j$ of each window, which we recover per frame as the median ratio of
the two predictions' norms. On PO-val-1000 the standard deviation of $\log s_j$ over a video is 0.098 for UniQuery4R,
0.096 for 4RC and 0.055 for OpenD4RT (median over sequences), and 54\%, 46\% and 12\% of the frames come from a window
whose scale is more than 10\% off that of the first window. OpenD4RT's windows thus already agree in scale, and there is
less for the registration to correct.

\paragraph{Point4D (\cref{tab:supp_t32}).}
\label{sec:supp:t32}
Point4D queries by 3D coordinates, and its chunk-and-chain mode hands tracks over between 48-frame chunks by their 3D
endpoints. We applied the frozen MemWin loop to it with a configuration fixed in advance and not tuned: $M{=}8$,
$L{=}39$, so that a window of $1{+}8{+}39$ frames fills its 48-frame clip, by the same rule as OpenD4RT's 32-frame
windows. Each window lifts the frame-0 query pixels to 3D with the depth it predicts for frame 0, in its own scene scale
as Point4D's first chunk does, takes each query's appearance embedding once from the first window, and is registered to
the first window by \cref{eq:scale}. A validation check (PO-val-1000, both strategies in one job on one GPU) would have
stopped the test runs had MemWin scored more than 0.012 APD below chunk-and-chain; it scored $+$0.172
[$+$0.090, $+$0.268] above it. To save time, the test predictions were computed while this check ran, with scoring
switched off until it had passed (a written amendment). Both predictions held (\cref{tab:supp_t32}): MemWin
beats chunk-and-chain by 0.124, 0.350, 0.558 and 0.637 APD on PO-1000, PO-2000, ADT-long-1000 and ADT-long-2000
(predicted: at least 0.05 each), and the smallest difference over the eleven sets is $-$0.0002, on HOT3D-500
(predicted: none below $-$0.012); intervals lie above zero on nine sets. Reported without prediction: offline,
uniform-48 is more accurate on four sets (ADT-300, PStudio-150, HOT3D-500/1000) and not distinguishable on the other
five where both ran. On PO-500/1000/2000 and DR-late-600 (the references paired through their logged per-sequence
values), MemWin has a higher BI than uniform-48 on all four sets (by 0.05--0.13) and than chunk-and-chain on
three, all with intervals above zero, but a higher hard-track APD than uniform-48 only on PO-1000 and DR-late-600 (by
0.020 and 0.029). On HOT3D-Long's burst point-frames it is not distinguishable from uniform-48 and falls below the
official mode at 500 frames ($-$0.052 [$-$0.093, $-$0.013]; $-$0.037 at 1000 frames, interval including zero).
The test runs used three GPU types of 48 to 96\,GB; APD does not depend on the GPU type beyond numerical differences.
The time in \cref{tab:main} comes from the 96\,GB GPU; the amendment had planned to report times only from the validation
check, where both strategies take 145 and 148\,s per clip on one such GPU.

\begin{table}[t]
\centering
\footnotesize
\setlength{\tabcolsep}{2.5pt}
\resizebox{\columnwidth}{!}{%
\begin{tabular}{l cc c c c}
\toprule
Set & Chunk-and-chain & MemWin & $\Delta$ [95\% CI] & Uniform-48 & $\Delta$ [95\% CI] \\
\midrule
PO-500 & 0.468 & 0.517 & $+$.049 [$-$.006, $+$.102] & 0.548 & $-$.031 [$-$.081, $+$.002] \\
PO-1000 & 0.394 & 0.517 & \textbf{$+$.124 [$+$.038, $+$.221]} & 0.534 & $-$.017 [$-$.060, $+$.012] \\
PO-2000 & 0.321 & 0.671 & \textbf{$+$.350 [$+$.194, $+$.505]} & 0.702 & $-$.032 [$-$.085, $+$.013] \\
DR-300 & 0.582 & 0.640 & \textbf{$+$.058 [$+$.012, $+$.113]} & 0.602 & $+$.038 [$-$.007, $+$.113] \\
ADT-300 & 0.531 & 0.651 & \textbf{$+$.119 [$+$.020, $+$.218]} & 0.692 & \textbf{$-$.041 [$-$.075, $-$.010]} \\
PStudio-150 & 0.725 & 0.736 & \textbf{$+$.011 [$+$.000, $+$.022]} & 0.755 & \textbf{$-$.019 [$-$.025, $-$.014]} \\
DR-late-600$^\star$ & 0.495 & 0.557 & \textbf{$+$.062 [$+$.012, $+$.106]} & 0.555 & $+$.002 [$-$.046, $+$.038] \\
ADT-long-1000$^\star$ & 0.179 & 0.737 & \textbf{$+$.558 [$+$.456, $+$.654]} & -- & -- \\
ADT-long-2000$^\star$ & 0.091 & 0.729 & \textbf{$+$.637 [$+$.532, $+$.728]} & -- & -- \\
HOT3D-500 & 0.670 & 0.670 & $-$.000 [$-$.024, $+$.023] & 0.699 & \textbf{$-$.029 [$-$.040, $-$.018]} \\
HOT3D-1000 & 0.568 & 0.626 & \textbf{$+$.058 [$+$.008, $+$.106]} & 0.647 & \textbf{$-$.022 [$-$.038, $-$.006]} \\
\bottomrule
\end{tabular}}
\caption{\textbf{MemWin for Point4D} (pre-registered, configuration fixed in advance by rule). APD; $\Delta$: MemWin minus the strategy to its left, paired bootstrap over sequences (bold: interval excludes zero); --: not run. $^\star$As in \cref{tab:main}.}
\label{tab:supp_t32}
\end{table}

\section{Reproducibility}
\label{sec:supp:repro}
\paragraph{Code and models.} Every run records its code version, command and seed; the memory-window configuration was tagged before
its first test run. Third-party code is pinned: UniQuery4R at commit 9511974 with its released
checkpoint, OpenD4RT at commit 403290a with the \texttt{OpenD4RT\_32CLIP\_9Dataset\_NoAUG} checkpoint, and Point4D at
commit 4da8153 with \texttt{point4d\_final.pt}. None of the strategies adds parameters or training. All tables are
generated by code from the logged runs.

\paragraph{Data conversion.} PointOdyssey clips are converted with per-frame intrinsics; we verify each sequence by
reprojecting the 3D annotations with the camera and comparing with the 2D annotations (median error below 1\,px).
Dynamic Replica clips use the left camera; the same check gives a constant 0.707\,px, the half-pixel offset between the
two pixel conventions. Images are stored as JPEG (quality 95). Tracks are sampled once with seed 0 and shared by all
methods; ADT and PStudio use the WorldTrack and TAPVid-3D files as released.

\paragraph{Input resolution.} UniQuery4R and 4RC keep the aspect ratio, with a 504- and 512-pixel long side; OpenD4RT uses $256{\times}256$; Point4D uses $294{\times}518$, and $518{\times}518$ on the square ADT frames.

\paragraph{Timing and memory.} Time is wall-clock model inference per clip after the frames are decoded and resized,
measured with CUDA synchronisation; memory is PyTorch's peak allocated memory. All timed runs used one 141\,GB data-centre GPU that was
not shared with other jobs during the run, except the ADT-long and uniform-48 runs, which used one 96\,GB GPU of the
same generation with the same software. Predictions regenerated for the post-hoc analyses (\cref{tab:supp_dyn,tab:supp_hard_defs})
ran on other GPUs; they reproduce the logged metrics (APD within 0.002, EPE within 2\%) in 49 of 50 set and strategy
files, the exception being Point4D on DR-300 (APD $+$0.0024), whose entries are kept and marked. The pre-registered
diagnostics and reference rows added later (\cref{tab:supp_t18,tab:supp_t14,tab:supp_t17,tab:supp_t15,tab:supp_t11})
ran on GPUs with 24 to 180\,GB of memory, with the 95.6\,GiB cap where more memory was available; their times are
compared only within one run on one GPU type, except SpatialTrackerV2's (one 180\,GB data-centre GPU), which we state
as such. The interleaved grids (\cref{tab:supp_t23}) and their single-grid reference ran in one job on a 24\,GB GPU. The HOT3D-Long runs, T26, T27 and the rebuild check ran on 24 to 94\,GB GPUs of another cluster; we report no times from them.

\section{Cost, error share and qualitative results}
\label{sec:supp:figs}
\begin{figure}[t]
\centering
\includegraphics[width=0.92\linewidth]{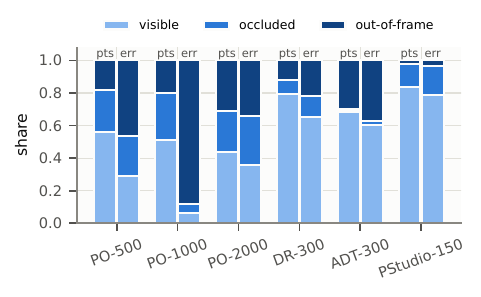}
\caption{\textbf{Where the error comes from} (UniQuery4R, memory windows): share of point-frames (pts) and of the summed
end-point error (err) per ground-truth state (\cref{sec:findings:oof}).}
\label{fig:share}
\end{figure}

\paragraph{Unobserved points.}
\label{sec:findings:oof}
Points outside the image have the lowest APD of the three visibility states for every strategy and set except
OpenD4RT on ADT-long; their unbounded errors dominate EPE (on PO-1000, 20\% of the point-frames cause 75--88\% of the
summed error; \cref{fig:share}), which is why APD is our primary metric.

\begin{figure}[t]
\centering
\includegraphics[width=\linewidth]{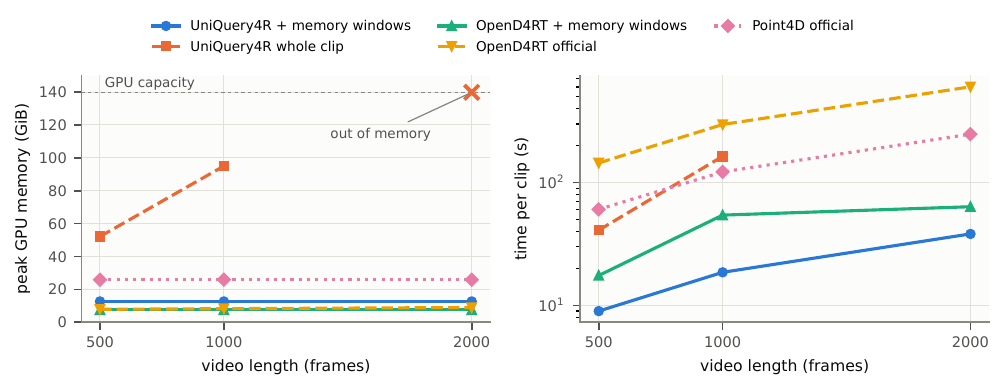}
\caption{\textbf{Cost vs.\ video length} on PointOdyssey test clips (dense strategies). Whole-clip UniQuery4R runs out of
memory at 2000 frames; memory windows stay at 12.7\,GiB (UniQuery4R) and 7.6\,GiB (OpenD4RT). Uniform-$K$ of UniQuery4R and OpenD4RT
costs 1--3\,s and 7.6--18.5\,GiB per clip at every length; 4RC and Point4D: \cref{tab:main}.}
\label{fig:supp_efficiency}
\end{figure}

\begin{figure*}[t]
\centering
\includegraphics[width=\textwidth]{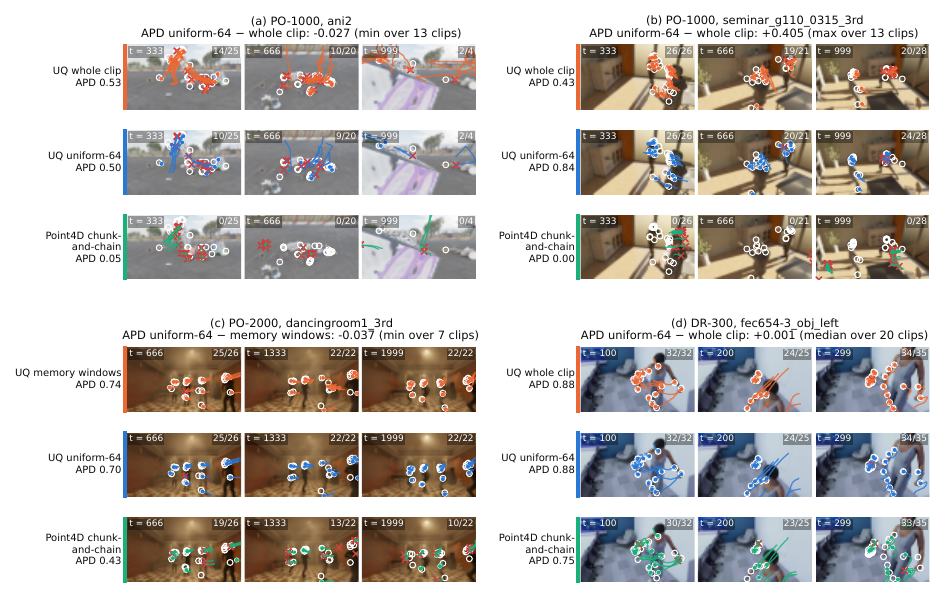}
\caption{\textbf{More examples}, drawn as \cref{fig:teaser} (40 dynamic points, seed 0; tracks of the last 40 frames
projected with the ground-truth cameras after the global scale; white rings: ground truth; dots: within 0.3\,m in 3D,
crosses: farther; corner: points within 0.3\,m / visible points; frames brightened). Clips chosen by rule from the
per-clip APD difference $d$ = uniform-64 $-$ dense strategy of UniQuery4R: (a) the lowest and (b) the highest $d$ on
PO-1000, (c) the lowest $d$ on PO-2000, where the dense strategy is memory windows since the whole clip does not fit in
memory, and (d) the median $d$ on DR-300. On the shown dynamic points the two UniQuery4R strategies are close (the dense one
ahead at $t{=}333$ in (a)); the large $d$ of (b) comes from points not shown. Point4D's chunk-and-chain keeps none of
the shown points within 0.3\,m in (a) and (b).}
\label{fig:supp_qual}
\end{figure*}

\Cref{fig:share} splits the end-point error by ground-truth visibility state, \cref{fig:supp_efficiency} plots memory
and time against video length for the dense strategies, and \cref{fig:supp_qual} shows further examples chosen by rule.

\section{All test metrics}
\begin{figure}[t]
\centering
\includegraphics[width=\linewidth]{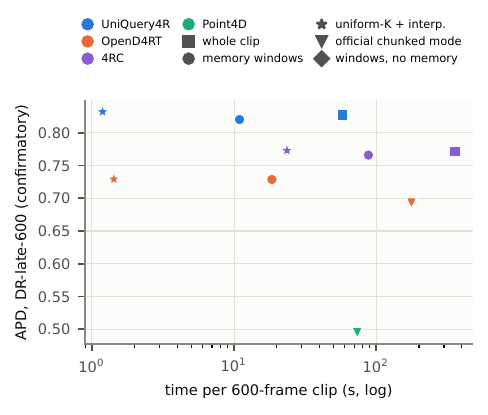}
\caption{\textbf{Accuracy vs.\ cost} of every strategy on the confirmatory set (DR-late-600; PO-1000 in
\cref{fig:teaser}). Uniform-$K$ (stars), an offline strategy, lies at the top left (high APD, low time) for each
query model (4RC timed on a newer GPU); among online strategies, memory windows are the fastest.}
\label{fig:pareto}
\end{figure}

\begin{table}[t]
\centering
\footnotesize
\setlength{\tabcolsep}{3pt}
\begin{tabular}{p{2.7cm} p{4.5cm} c}
\toprule
Prediction & Measured on DR-late-600 (paired APD difference, 95\% CI) & \\
\midrule
P1 uniform-$K$ $\geq$ windows $-$.01 & UQ $+$0.012 [$+$.002, $+$.022]; OD $+$0.000 [$-$.009, $+$.009] & \checkmark \\
P2 OD anchor clip is weak & uniform $-$ anchor $+$0.037 [$+$.026, $+$.048]; windows $-$ anchor $+$0.036 [$+$.028, $+$.044] & \checkmark \\
P3 UQ uniform-64 $\approx$ whole clip & $+$0.004 [$+$.001, $+$.009]; 1.2 vs.\ 57.9\,s per clip & \checkmark \\
P4 scale explains the anchor-clip deficit & segment-scale oracle: anchor clip $+$0.018, windows $-$0.004 & \checkmark \\
P5 out-of-frame is the hardest state & lowest APD of the three states for all 7 runs & \checkmark \\
\bottomrule
\end{tabular}
\caption{\textbf{Pre-registered predictions} and their outcome on unseen frames (20 clips). Ground-truth interpolation
from 32 frames reaches 0.994 APD on this set.}
\label{tab:confirm}
\end{table}

\begin{table}[t]
\centering
\footnotesize
\begin{tabular}{l cc}
\toprule
Set & GT interp., $K{=}32$ & $K{=}64$ \\
\midrule
PO-500 & 0.959 & 0.990 \\
PO-1000 & 0.916 & 0.964 \\
PO-2000 & 0.923 & 0.961 \\
DR-300 & 1.000 & 1.000 \\
ADT-300 & 1.000 & 1.000 \\
PStudio-150 & 1.000 & 1.000 \\
DR-late-600$^\star$ & 0.994 & 0.999 \\
ADT-long-1000$^\star$ & 1.000 & 1.000 \\
ADT-long-2000$^\star$ & 0.999 & 1.000 \\
\bottomrule
\end{tabular}
\caption{\textbf{Ground-truth interpolation.} APD of ground-truth tracks kept at $K$ evenly spaced frames and linearly interpolated to all frames (no model involved).}
\label{tab:interp}
\end{table}

\label{sec:supp:full}
\Cref{tab:supp_full} lists every metric for every method and set, including dynamic points and the visibility
stratification used in \cref{sec:findings:oof}, for the uniform-$K$ rows as well. On dynamic points every comparison of memory windows with the official
inference of the same model and with windows without memory keeps its sign (the UniQuery4R difference to whole-clip
encoding on PO-1000 shrinks from $+$0.028 to $+$0.004); only the order among baselines changes on PO-2000 and ADT.
Out-of-frame APD is the lowest of the three states in every row.

\begin{table*}[p]
\centering
\footnotesize
\setlength{\tabcolsep}{4pt}
\begin{adjustbox}{max totalheight=0.9\textheight, max width=\textwidth}
\begin{tabular}{l cccc ccc ccc}
\toprule
 & & & & & \multicolumn{3}{c}{APD$\uparrow$ by state} & \multicolumn{3}{c}{EPE$\downarrow$ by state} \\
Method & APD$\uparrow$ & EPE$\downarrow$ & Surv.$\uparrow$ & APD dyn.$\uparrow$ & vis. & occ. & out & vis. & occ. & out \\
\midrule
\multicolumn{11}{l}{\textit{PO-500}} \\
Point4D & 0.468 & 0.997 & 0.370 & 0.556 & 0.498 & 0.500 & 0.355 & 0.737 & 0.731 & 2.630 \\
OD anchor clip & 0.370 & 1.155 & 0.198 & 0.432 & 0.386 & 0.367 & 0.296 & 0.960 & 1.019 & 2.492 \\
OD windows, no mem. & 0.420 & 1.055 & 0.293 & 0.448 & 0.461 & 0.409 & 0.319 & 0.821 & 0.949 & 2.400 \\
OD memory windows & 0.520 & 0.759 & 0.357 & 0.559 & 0.556 & 0.508 & 0.420 & 0.553 & 0.643 & 2.051 \\
UQ whole clip & 0.710 & 0.482 & 0.545 & 0.726 & 0.754 & 0.713 & 0.559 & 0.268 & 0.349 & 1.839 \\
UQ windows, no mem. & 0.682 & 0.561 & 0.499 & 0.683 & 0.734 & 0.683 & 0.524 & 0.306 & 0.414 & 2.043 \\
UQ memory windows & 0.707 & 0.508 & 0.519 & 0.715 & 0.757 & 0.710 & 0.546 & 0.273 & 0.369 & 1.948 \\
UQ uniform-64 & 0.714 & 0.480 & 0.570 & 0.728 & 0.759 & 0.718 & 0.560 & 0.267 & 0.347 & 1.836 \\
OD uniform-32 & 0.535 & 0.714 & 0.432 & 0.582 & 0.561 & 0.521 & 0.443 & 0.528 & 0.590 & 2.002 \\
OD-48 uniform-48 & 0.538 & 0.716 & 0.436 & 0.573 & 0.565 & 0.522 & 0.446 & 0.521 & 0.595 & 2.016 \\
P4D uniform-48 & 0.548 & 0.770 & 0.447 & 0.581 & 0.565 & 0.538 & 0.478 & 0.596 & 0.624 & 2.061 \\
\midrule
\multicolumn{11}{l}{\textit{PO-1000}} \\
Point4D & 0.394 & 3.128 & 0.296 & 0.463 & 0.423 & 0.389 & 0.311 & 1.029 & 1.016 & 23.956 \\
OD anchor clip & 0.324 & 3.146 & 0.136 & 0.378 & 0.334 & 0.312 & 0.269 & 1.199 & 1.191 & 23.632 \\
OD windows, no mem. & 0.374 & 3.044 & 0.223 & 0.396 & 0.406 & 0.369 & 0.300 & 1.002 & 1.095 & 23.539 \\
OD memory windows & 0.483 & 2.662 & 0.298 & 0.500 & 0.511 & 0.465 & 0.405 & 0.631 & 0.725 & 23.122 \\
UQ whole clip & 0.674 & 2.361 & 0.452 & 0.686 & 0.718 & 0.697 & 0.535 & 0.309 & 0.357 & 22.957 \\
UQ windows, no mem. & 0.664 & 2.419 & 0.423 & 0.641 & 0.702 & 0.662 & 0.534 & 0.347 & 0.427 & 23.079 \\
UQ memory windows & 0.702 & 2.351 & 0.457 & 0.690 & 0.744 & 0.702 & 0.561 & 0.293 & 0.364 & 22.981 \\
UQ uniform-64 & 0.699 & 2.337 & 0.510 & 0.689 & 0.734 & 0.700 & 0.565 & 0.294 & 0.348 & 22.934 \\
OD uniform-32 & 0.495 & 2.638 & 0.370 & 0.507 & 0.515 & 0.487 & 0.409 & 0.622 & 0.669 & 23.128 \\
OD-48 uniform-48 & 0.514 & 2.625 & 0.384 & 0.515 & 0.537 & 0.505 & 0.422 & 0.602 & 0.654 & 23.136 \\
P4D uniform-48 & 0.534 & 2.655 & 0.413 & 0.514 & 0.543 & 0.514 & 0.511 & 0.656 & 0.678 & 23.094 \\
\midrule
\multicolumn{11}{l}{\textit{PO-2000}} \\
Point4D & 0.321 & 1.505 & 0.231 & 0.437 & 0.379 & 0.348 & 0.210 & 1.110 & 1.124 & 2.440 \\
OD anchor clip & 0.352 & 0.994 & 0.107 & 0.421 & 0.382 & 0.344 & 0.293 & 1.001 & 1.051 & 1.158 \\
OD windows, no mem. & \multicolumn{10}{c}{not run} \\
OD memory windows & 0.536 & 0.528 & 0.312 & 0.526 & 0.565 & 0.516 & 0.487 & 0.477 & 0.585 & 0.595 \\
UQ whole clip & \multicolumn{10}{c}{out of memory} \\
UQ windows, no mem. & 0.740 & 0.305 & 0.446 & 0.696 & 0.782 & 0.732 & 0.660 & 0.223 & 0.330 & 0.464 \\
UQ memory windows & 0.799 & 0.203 & 0.512 & 0.770 & 0.829 & 0.798 & 0.730 & 0.164 & 0.205 & 0.308 \\
UQ uniform-64 & 0.792 & 0.207 & 0.600 & 0.733 & 0.810 & 0.782 & 0.742 & 0.178 & 0.218 & 0.289 \\
OD uniform-32 & 0.488 & 0.626 & 0.374 & 0.449 & 0.497 & 0.460 & 0.461 & 0.607 & 0.719 & 0.645 \\
OD-48 uniform-48 & 0.538 & 0.518 & 0.410 & 0.489 & 0.551 & 0.504 & 0.492 & 0.478 & 0.572 & 0.615 \\
P4D uniform-48 & 0.702 & 0.302 & 0.564 & 0.582 & 0.695 & 0.666 & 0.735 & 0.305 & 0.346 & 0.287 \\
\midrule
\multicolumn{11}{l}{\textit{DR-300}} \\
Point4D & 0.582 & 0.705 & 0.542 & 0.684 & 0.586 & 0.596 & 0.170 & 0.706 & 0.505 & 2.486 \\
OD anchor clip & 0.714 & 0.290 & 0.569 & 0.733 & 0.720 & 0.674 & 0.562 & 0.279 & 0.364 & 0.459 \\
OD windows, no mem. & 0.736 & 0.274 & 0.636 & 0.745 & 0.745 & 0.686 & 0.569 & 0.261 & 0.355 & 0.452 \\
OD memory windows & 0.747 & 0.262 & 0.649 & 0.760 & 0.754 & 0.705 & 0.588 & 0.249 & 0.338 & 0.438 \\
UQ whole clip & 0.837 & 0.186 & 0.785 & 0.812 & 0.847 & 0.773 & 0.654 & 0.169 & 0.294 & 0.382 \\
UQ windows, no mem. & 0.822 & 0.199 & 0.731 & 0.796 & 0.833 & 0.753 & 0.644 & 0.181 & 0.316 & 0.392 \\
UQ memory windows & 0.827 & 0.194 & 0.736 & 0.805 & 0.836 & 0.763 & 0.650 & 0.176 & 0.305 & 0.384 \\
UQ uniform-64 & 0.838 & 0.185 & 0.791 & 0.811 & 0.848 & 0.773 & 0.655 & 0.168 & 0.295 & 0.380 \\
OD uniform-32 & 0.759 & 0.250 & 0.719 & 0.765 & 0.767 & 0.717 & 0.593 & 0.239 & 0.319 & 0.435 \\
OD-48 uniform-48 & 0.757 & 0.251 & 0.716 & 0.758 & 0.765 & 0.707 & 0.594 & 0.238 & 0.330 & 0.432 \\
P4D uniform-48 & 0.602 & 0.734 & 0.566 & 0.686 & 0.606 & 0.600 & 0.199 & 0.738 & 0.529 & 2.557 \\
\midrule
\multicolumn{11}{l}{\textit{ADT-300}} \\
Point4D & 0.531 & 1.169 & 0.496 & 0.636 & 0.667 & 0.599 & 0.376 & 0.452 & 0.619 & 1.905 \\
OD anchor clip & 0.348 & 1.090 & 0.194 & 0.382 & 0.357 & 0.368 & 0.303 & 1.175 & 1.158 & 1.142 \\
OD windows, no mem. & 0.441 & 0.984 & 0.351 & 0.447 & 0.496 & 0.485 & 0.354 & 0.910 & 1.117 & 1.294 \\
OD memory windows & 0.530 & 0.885 & 0.426 & 0.495 & 0.561 & 0.561 & 0.457 & 0.828 & 1.273 & 2.138 \\
UQ whole clip & 0.744 & 0.283 & 0.660 & 0.690 & 0.788 & 0.740 & 0.682 & 0.242 & 0.317 & 0.343 \\
UQ windows, no mem. & 0.621 & 0.635 & 0.528 & 0.568 & 0.672 & 0.644 & 0.546 & 0.580 & 0.583 & 0.753 \\
UQ memory windows & 0.715 & 0.301 & 0.609 & 0.668 & 0.754 & 0.714 & 0.653 & 0.259 & 0.324 & 0.379 \\
UQ uniform-64 & 0.746 & 0.279 & 0.676 & 0.692 & 0.790 & 0.739 & 0.687 & 0.239 & 0.316 & 0.335 \\
OD uniform-32 & 0.580 & 0.677 & 0.552 & 0.522 & 0.595 & 0.572 & 0.526 & 0.660 & 0.685 & 0.862 \\
OD-48 uniform-48 & 0.586 & 0.745 & 0.559 & 0.533 & 0.606 & 0.576 & 0.523 & 0.719 & 0.770 & 1.065 \\
P4D uniform-48 & 0.692 & 0.619 & 0.664 & 0.589 & 0.707 & 0.688 & 0.649 & 0.610 & 0.627 & 0.739 \\
\midrule
\multicolumn{11}{l}{\textit{PStudio-150}} \\
Point4D & 0.725 & 0.247 & 0.648 & 0.725 & 0.734 & 0.684 & 0.574 & 0.240 & 0.283 & 0.433 \\
OD anchor clip & 0.754 & 0.211 & 0.641 & 0.754 & 0.762 & 0.721 & 0.654 & 0.204 & 0.241 & 0.316 \\
OD windows, no mem. & 0.758 & 0.210 & 0.635 & 0.758 & 0.767 & 0.726 & 0.653 & 0.204 & 0.240 & 0.322 \\
OD memory windows & 0.783 & 0.187 & 0.667 & 0.783 & 0.792 & 0.749 & 0.680 & 0.179 & 0.216 & 0.306 \\
UQ whole clip & 0.851 & 0.135 & 0.745 & 0.851 & 0.861 & 0.814 & 0.713 & 0.126 & 0.161 & 0.312 \\
UQ windows, no mem. & 0.840 & 0.139 & 0.725 & 0.840 & 0.848 & 0.805 & 0.709 & 0.132 & 0.163 & 0.284 \\
UQ memory windows & 0.847 & 0.134 & 0.728 & 0.847 & 0.855 & 0.813 & 0.716 & 0.128 & 0.157 & 0.283 \\
UQ uniform-64 & 0.856 & 0.131 & 0.754 & 0.856 & 0.866 & 0.819 & 0.719 & 0.123 & 0.157 & 0.306 \\
OD uniform-32 & 0.803 & 0.167 & 0.712 & 0.803 & 0.809 & 0.767 & 0.699 & 0.162 & 0.194 & 0.275 \\
OD-48 uniform-48 & 0.794 & 0.175 & 0.710 & 0.794 & 0.800 & 0.759 & 0.700 & 0.170 & 0.202 & 0.260 \\
P4D uniform-48 & 0.755 & 0.216 & 0.670 & 0.755 & 0.762 & 0.717 & 0.612 & 0.212 & 0.251 & 0.379 \\
\bottomrule
\end{tabular}
\end{adjustbox}
\caption{\textbf{All test metrics}. UQ = UniQuery4R, OD = OpenD4RT. ``dyn.'': points whose ground-truth path is longer than 1\,cm. States: visible, occluded inside the image, out of frame; same global scale as the all-point metrics. OD windows without memory were run on the five main sets only.}
\label{tab:supp_full}
\end{table*}

\begin{table*}[t]
\centering
\footnotesize
\setlength{\tabcolsep}{3pt}
\resizebox{\textwidth}{!}{%
\begin{tabular}{l cccccccc}
\toprule
Set & GT interp. $K{=}32$ & UQ whole & UQ windows & UQ uniform-64 & OD anchor clip & OD windows & OD uniform-32 & Point4D \\
\midrule
PO-500 & 0.944 / 0.714 / 0.505 & 0.70 / 0.11 / 0.01 & 0.70 / 0.11 / 0.01 & 0.71 / 0.11 / 0.01 & 0.39 / 0.01 / 0.00 & 0.54 / 0.02 / 0.00 & 0.54 / 0.02 / 0.00 & 0.51 / 0.02 / 0.00 \\
PO-1000 & 0.883 / 0.505 / 0.308 & 0.67 / 0.08 / 0.01 & 0.69 / 0.09 / 0.01 & 0.67 / 0.08 / 0.01 & 0.34 / 0.01 / 0.00 & 0.48 / 0.02 / 0.00 & 0.49 / 0.01 / 0.00 & 0.39 / 0.01 / 0.00 \\
PO-2000 & 0.841 / 0.317 / 0.153 & -- & 0.76 / 0.11 / 0.02 & 0.72 / 0.05 / 0.00 & 0.37 / 0.01 / 0.00 & 0.51 / 0.02 / 0.00 & 0.44 / 0.01 / 0.00 & 0.35 / 0.01 / 0.00 \\
DR-300 & 0.998 / 0.957 / 0.838 & 0.82 / 0.23 / 0.05 & 0.81 / 0.21 / 0.05 & 0.82 / 0.24 / 0.05 & 0.73 / 0.10 / 0.02 & 0.76 / 0.13 / 0.02 & 0.77 / 0.14 / 0.03 & 0.61 / 0.07 / 0.01 \\
ADT-300 & 1.000 / 0.997 / 0.949 & 0.67 / 0.16 / 0.05 & 0.65 / 0.16 / 0.04 & 0.67 / 0.16 / 0.05 & 0.36 / 0.02 / 0.00 & 0.48 / 0.07 / 0.01 & 0.49 / 0.07 / 0.00 & 0.55 / 0.13 / 0.05 \\
PStudio-150 & 1.000 / 0.998 / 0.978 & 0.85 / 0.15 / 0.01 & 0.85 / 0.13 / 0.01 & 0.86 / 0.15 / 0.01 & 0.75 / 0.06 / 0.00 & 0.78 / 0.07 / 0.01 & 0.80 / 0.08 / 0.01 & 0.73 / 0.05 / 0.00 \\
DR-late-600$^\star$ & 0.979 / 0.831 / 0.628 & 0.80 / 0.25 / 0.06 & 0.79 / 0.24 / 0.06 & 0.80 / 0.25 / 0.06 & 0.70 / 0.09 / 0.01 & 0.73 / 0.13 / 0.02 & 0.73 / 0.11 / 0.02 & 0.53 / 0.04 / 0.00 \\
\bottomrule
\end{tabular}}
\caption{\textbf{Dynamic points at finer thresholds}. APD on dynamic points (ground-truth path $>$ 1\,cm) at the standard thresholds / at 0.05\,m / at 0.02\,m, same global scale as the protocol. First column: ground-truth tracks kept at 32 evenly spaced frames and linearly interpolated (no model).}
\label{tab:supp_fine}
\end{table*}

\paragraph{ADT-long.} \Cref{tab:supp_adtlong} gives the visibility strata, dynamic points at 5\,cm, BI and the
uniform-$K$ sweep on the real long videos. Before building the sets we regenerated five ADT-300 clips from the raw
recordings: frames, cameras and released tracks were reproduced (track error below $10^{-14}$\,m); the visibility
tolerance (5\,cm, with person masks) was chosen by agreement with the released visibility (0.992), without any model.
UniQuery4R's uniform-$K$ saturates at $K{=}16$--32, where ground-truth interpolation already scores 0.998 APD.

\begin{table*}[t]
\centering
\footnotesize
\setlength{\tabcolsep}{3pt}
\begin{tabular}{l cccc cccc}
\toprule
 & \multicolumn{4}{c}{ADT-long-1000} & \multicolumn{4}{c}{ADT-long-2000} \\
Strategy & APD & vis / occ / out & dyn.\ 5\,cm & BI & APD & vis / occ / out & dyn.\ 5\,cm & BI \\
\midrule
UQ memory windows & 0.757 & 0.79 / 0.79 / 0.74 & 0.133 & 0.135 & 0.740 & 0.78 / 0.79 / 0.73 & 0.104 & 0.177 \\
UQ uniform-64 & 0.787 & 0.82 / 0.81 / 0.77 & 0.165 & 0.116 & 0.776 & 0.82 / 0.82 / 0.76 & 0.123 & 0.137 \\
OD anchor clip & 0.297 & 0.29 / 0.32 / 0.30 & 0.008 & 0.000 & 0.269 & 0.27 / 0.29 / 0.27 & 0.004 & 0.026 \\
OD memory windows & 0.491 & 0.49 / 0.48 / 0.49 & 0.018 & 0.026 & 0.415 & 0.42 / 0.40 / 0.42 & 0.014 & 0.029 \\
OD uniform-32 & 0.621 & 0.61 / 0.59 / 0.63 & 0.040 & 0.008 & 0.495 & 0.48 / 0.47 / 0.50 & 0.033 & 0.017 \\
P4D chunk-and-chain & 0.179 & 0.26 / 0.27 / 0.13 & 0.015 & 0.034 & 0.091 & 0.15 / 0.14 / 0.07 & 0.004 & 0.097 \\
\midrule
GT interp.\ $K{=}32$ & 1.000 & -- & 0.941 & -- & 0.999 & -- & 0.839 & -- \\
\bottomrule
\end{tabular}
\caption{\textbf{ADT-long in detail}. APD; APD by ground-truth visibility state; APD on dynamic points (path $>$ 1\,cm) at 0.05\,m; beyond-interpolation score BI (mean over the clips with a valid threshold). Uniform-$K$ sweep on ADT-long-2000 (APD): UQ 8: 0.739, UQ 16: 0.774, UQ 32: 0.778, UQ 64: 0.776, UQ 128: 0.772, UQ 256: 0.768, OD 8: 0.416, OD 16: 0.478, OD 32: 0.495. Hard tracks (ground-truth interpolation from 32 frames misses by $\geq$ 5\,cm): ADT-long-1000 and -2000 have 12 and 231 of 20,480 (in 2 and 11 of 20 clips), too few for the pre-registered inclusion rule.}
\label{tab:supp_adtlong}
\end{table*}

\begin{table}[t]
\centering
\footnotesize
\setlength{\tabcolsep}{3pt}
\begin{tabular}{p{2.7cm} p{4.5cm} c}
\toprule
Prediction & Measured on ADT-long-1000 / 2000 (paired APD difference) & \\
\midrule
P13 GT interp.\ ($K{=}32$) $\geq$ 0.95 & 1.000 / 0.999 & \checkmark \\
P14 \ldots\ but $<$ 0.90 on dynamic points at 5\,cm & 0.839 (ADT-long-2000) & \checkmark \\
P15 uniform-$K$ $\geq$ windows $-$.01 & UQ $+$0.030 / $+$0.036; OD $+$0.130 / $+$0.080 & \checkmark \\
P16 OD anchor clip is weak & uniform $-$ anchor $+$0.324 / $+$0.225; windows $-$ anchor $+$0.194 / $+$0.146 & \checkmark \\
P17 UQ uniform-64 $\approx$ whole clip & not run (memory) & -- \\
P18 out-of-frame is the hardest state & holds in 6 of 12 runs; fails for all 6 OD runs & $\times$ \\
P21 BI: windows $>$ uniform (2000) & UQ $+$0.040 [$-$0.001, $+$0.080]; OD $+$0.013 [$-$0.018, $+$0.050] & \checkmark \\
P22 hard APD: windows $>$ uniform & not testable: 2 of 20 clips have $\geq$ 20 hard tracks & -- \\
\bottomrule
\end{tabular}
\caption{\textbf{Pre-registered predictions on real long video} (20 unseen Aria Digital Twin sequences). Paired differences are means over sequences; P21 with 95\% bootstrap interval (pre-registered on the point estimate, \checkmark: the sign holds; both intervals include zero). P17 needed about 156\,GiB; P22's inclusion rule requires five clips.}
\label{tab:confirm_adt}
\end{table}

\paragraph{A second query sample of ADT-long.} Our first copy of the derived data was deleted from the cluster, so we rebuilt it and re-ran part of the study. PO-1000, PO-2000 and DR-late-600 reproduce within $|\Delta\text{APD}|\leq 0.0001$ on all 12 runs. ADT-long failed our pre-set criterion ($|\Delta\text{APD}|\leq 0.002$) on three of four runs checked: the person masks, recomputed with another software build and GPU, differ slightly, so the candidate pixels and the 1024 tracks drawn differ. On the 9 clips with unchanged counts the runs agree closely (UniQuery4R within 0.003, OpenD4RT within 0.016), on the other 11 single clips move by up to 0.375. Set means thus change by up to 0.027, and the paired conclusions do not (\cref{tab:supp_m03}). Absolute values on ADT-long depend on the query sample; the main text keeps the logged sample, and \cref{tab:supp_t26,tab:supp_t27} use the rebuilt one.

\begin{table*}[t]
\centering
\footnotesize
\setlength{\tabcolsep}{3pt}
\begin{tabular}{ll cc cc}
\toprule
Model & Set & uniform-$K$, logged $\to$ rebuilt & windows, logged $\to$ rebuilt & uniform $-$ windows, logged & uniform $-$ windows, rebuilt \\
\midrule
UQ & ADT-long-1000 & 0.787 $\to$ 0.760 & 0.757 $\to$ 0.734 & \textbf{$+$.030 [$+$.023, $+$.038]} & \textbf{$+$.026 [$+$.019, $+$.034]} \\
UQ & ADT-long-2000 & 0.776 $\to$ 0.784 & 0.740 $\to$ 0.746 & \textbf{$+$.036 [$+$.023, $+$.050]} & \textbf{$+$.038 [$+$.026, $+$.051]} \\
OD & ADT-long-1000 & 0.621 $\to$ 0.619 & 0.491 $\to$ 0.487 & \textbf{$+$.130 [$+$.095, $+$.165]} & \textbf{$+$.132 [$+$.097, $+$.167]} \\
OD & ADT-long-2000 & 0.495 $\to$ 0.493 & 0.415 $\to$ 0.420 & \textbf{$+$.080 [$+$.031, $+$.128]} & \textbf{$+$.073 [$+$.024, $+$.122]} \\
\bottomrule
\end{tabular}
\caption{\textbf{ADT-long, two query samples}. The rebuilt clips hold the same frames; slightly different person masks change the candidate pixels and hence which 1024 tracks are drawn. \Cref{tab:main,tab:confirm_adt} report the logged sample. Differences: mean, 95\% paired bootstrap interval; bold: excludes zero.}
\label{tab:supp_m03}
\end{table*}

\paragraph{4RC.} \Cref{tab:supp_4rc} gives the paired differences behind the 4RC rows of \cref{tab:main}. Its settings were selected on PointOdyssey validation data (uniform-$K$ from $\{16,32,64,128\}$: 0.516--0.587 APD; windows $L{=}16$ / 32: 0.571 / 0.538). Peak memory of one whole-clip pass: 14.6, 41.3 and 75.3\,GiB at 64, 256 and 500 frames, out of memory at 1000. Hard tracks ($\geq$5\,cm, descriptive): BI of memory windows minus uniform-128 is $+$0.026 [$+$0.003, $+$0.052] on PO-1000 and $+$0.021 [$+$0.004, $+$0.038] on PO-2000, the same direction as for the other two models (\cref{sec:findings:interp}).

\begin{table}[t]
\centering
\footnotesize
\setlength{\tabcolsep}{2pt}
\resizebox{\columnwidth}{!}{%
\begin{tabular}{l ccc}
\toprule
 & \multicolumn{2}{c}{uniform-128 $-$ windows} & uniform-128 $-$ whole \\
Set & all points & dynamic points & all points \\
\midrule
PO-500 & $+$0.006 [$-$0.009, $+$0.024] & $+$0.006 [$-$0.006, $+$0.021] & $+$0.008 [$+$0.001, $+$0.015] \\
PO-1000 & $-$0.005 [$-$0.031, $+$0.018] & $-$0.001 [$-$0.020, $+$0.014] & OOM \\
PO-2000 & $+$0.000 [$-$0.007, $+$0.008] & $-$0.007 [$-$0.013, $-$0.001] & OOM \\
DR-300 & $+$0.002 [$-$0.001, $+$0.005] & $+$0.004 [$-$0.004, $+$0.012] & $-$0.002 [$-$0.003, $-$0.000] \\
ADT-300 & $+$0.006 [$+$0.001, $+$0.012] & $+$0.006 [$+$0.001, $+$0.014] & $+$0.000 [$-$0.001, $+$0.002] \\
PStudio-150 & $+$0.027 [$+$0.019, $+$0.036] & $+$0.027 [$+$0.019, $+$0.036] & $-$0.000 [$-$0.001, $+$0.000] \\
DR-late-600$^\star$ & $+$0.007 [$+$0.001, $+$0.014] & $+$0.003 [$-$0.004, $+$0.010] & $+$0.002 [$+$0.000, $+$0.003] \\
ADT-long-1000$^\star$ & $+$0.007 [$+$0.002, $+$0.012] & $+$0.011 [$+$0.004, $+$0.019] & OOM \\
ADT-long-2000$^\star$ & $+$0.007 [$+$0.001, $+$0.013] & $+$0.004 [$-$0.006, $+$0.015] & OOM \\
\bottomrule
\end{tabular}}
\caption{\textbf{4RC, pre-registered third query model}: paired APD differences, mean [95\% CI] over sequences (10k bootstrap resamples). Memory windows $L{=}16$, $M{=}8$ and $K{=}128$ selected on validation data. Dynamic: ground-truth path above 1\,cm (descriptive).}
\label{tab:supp_4rc}
\end{table}

\begin{figure}[t]
\centering
\includegraphics[width=\linewidth]{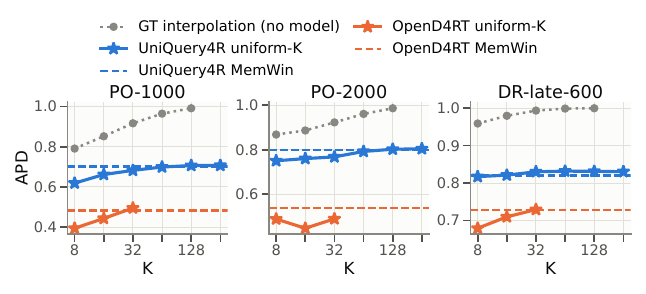}
\caption{\textbf{Uniform-$K$ against the number of encoded frames.} APD as a function of $K$, with MemWin of the
same model (dashed) and ground-truth interpolation from $K$ frames (dotted, no model).}
\label{fig:ksweep}
\end{figure}

\paragraph{Density at a fixed span.} The full-span $K$ sweep (\cref{fig:ksweep}) cannot tell ``denser encoding does
not help'' from ``the models degrade once the span exceeds their training length''. A diagnostic with two questions,
fixed before it was run (\cref{tab:supp_t18}), separates the two. (a) Within 64 frames, does encoding more than 32
frames raise APD by more than 0.01 (interval above zero)? For none of the three models. (b) At a fixed $K{=}32$, how
fast does uniform-32 lose APD as the span grows, compared with dense strategies? Every strategy loses APD: from 64 to
1000 frames of PO-1000, whole-clip UniQuery4R by 0.088, uniform-32 by 0.074 and memory windows by 0.043. Uniform-32
falls behind memory windows on PointOdyssey at 1000 frames ($-$0.019; on dynamic points from 512 frames), and stays
ahead of memory windows and of the whole clip at every span on ADT-long.

\begin{table*}[t]
\centering
\footnotesize
\setlength{\tabcolsep}{3.5pt}
\begin{tabular}{l cccc c c}
\toprule
\multicolumn{7}{l}{(a) Span fixed at 64 frames (WorldTrack-64, 200 clips): APD of uniform-$K$ and of encoding all 64 frames} \\
Model & $K{=}8$ & 16 & 32 & 48 & all 64 frames & all 64 $-$ $K{=}32$ \\
\midrule
UQ & 0.831 & 0.832 & 0.830 & -- & 0.829 & $-$0.001 [$-$0.002, $+$0.000] \\
OD & 0.720 & 0.732 & 0.742 & -- & 0.718 & $-$0.024 [$-$0.031, $-$0.017] \\
P4D & 0.720 & 0.723 & 0.723 & 0.722 & 0.717 & $-$0.006 [$-$0.013, $-$0.000] \\
\bottomrule
\end{tabular}

\vspace{0.6em}
\resizebox{\textwidth}{!}{%
\begin{tabular}{l ccc ccc}
\toprule
\multicolumn{7}{l}{(b) $K{=}32$ fixed, span $S$ growing (first $S$ frames): uniform-32 $-$ dense strategy, APD} \\
 & \multicolumn{3}{c}{PO-1000 (13 clips)} & \multicolumn{3}{c}{ADT-long-1000 (20 clips)} \\
$S$ & UQ $-$ whole & UQ $-$ windows & OD $-$ windows & UQ $-$ whole & UQ $-$ windows & OD $-$ windows \\
\midrule
64 & $-$0.006 [$-$0.014, $-$0.000] & $+$0.012 [$-$0.000, $+$0.026] & $+$0.048 [$+$0.024, $+$0.080] & $+$0.002 [$+$0.001, $+$0.004] & $+$0.018 [$+$0.011, $+$0.026] & $+$0.045 [$+$0.017, $+$0.080] \\
128 & $-$0.003 [$-$0.008, $+$0.000] & $+$0.015 [$-$0.007, $+$0.039] & $+$0.048 [$+$0.017, $+$0.083] & $+$0.004 [$+$0.001, $+$0.007] & $+$0.032 [$+$0.023, $+$0.043] & $+$0.046 [$+$0.030, $+$0.063] \\
256 & $-$0.003 [$-$0.010, $+$0.003] & $+$0.009 [$-$0.002, $+$0.021] & $+$0.016 [$-$0.006, $+$0.036] & $+$0.009 [$+$0.006, $+$0.013] & $+$0.033 [$+$0.024, $+$0.043] & $+$0.081 [$+$0.060, $+$0.103] \\
512 & $-$0.010 [$-$0.019, $-$0.001] & $-$0.005 [$-$0.019, $+$0.008] & $+$0.027 [$+$0.003, $+$0.054] & $+$0.016 [$+$0.011, $+$0.021] & $+$0.040 [$+$0.030, $+$0.052] & $+$0.118 [$+$0.083, $+$0.154] \\
1000 & $+$0.008 [$-$0.033, $+$0.078] & $-$0.019 [$-$0.031, $-$0.007] & $+$0.012 [$-$0.019, $+$0.047] & OOM & $+$0.033 [$+$0.023, $+$0.043] & $+$0.130 [$+$0.095, $+$0.165] \\
\bottomrule
\end{tabular}}
\caption{\textbf{Density at a fixed span, span at a fixed density} (pre-registered diagnostic). Paired bootstrap over clips (10k resamples, 95\% CI). (a) All 64 frames: UniQuery4R whole clip, OpenD4RT official windows, Point4D chunk-and-chain; Point4D $K{=}48$ $-$ $K{=}32$: $-$0.000 [$-$0.002, $+$0.001]. (b) OOM: whole clip out of memory at 1000 frames on ADT-long.}
\label{tab:supp_t18}
\end{table*}

\paragraph{Each frame's camera.} \Cref{tab:supp_t14} scores the strategies of \cref{tab:main} in each frame's own
camera, as TAPVid-3D does, with the camera each model predicts (UniQuery4R and Point4D: their camera heads; OpenD4RT:
fitted from its outputs at two camera times, as in D4RT; uniform-$K$: interpolated between the encoded frames). The
world-frame APD of every run reproduces the logged values within 0.001 (\cref{tab:main} within 0.002). Our two predictions did not hold as stated: we
expected uniform-$K$ to lose 2D parity with memory windows on both ADT sets (it does on ADT-long-1000, not on ADT-300)
and to keep it on DR-late-600 for both models (UniQuery4R does; OpenD4RT loses 0.034 in 2D). It also loses on PO-1000.
Where UniQuery4R loses, its interpolated cameras have 2.3--2.6$\times$ the rotation error of memory windows. Against
the whole clip and the official modes, uniform-$K$ stays at parity or better, except UniQuery4R on PO-1000 (2D
$-$0.073, interval includes zero).

\begin{table*}[t]
\centering
\footnotesize
\setlength{\tabcolsep}{3pt}
\resizebox{\textwidth}{!}{%
\begin{tabular}{l l cc cccc c}
\toprule
 & & \multicolumn{2}{c}{each frame's camera, uniform / dense} & \multicolumn{3}{c}{each frame's camera, difference} & world frame & rotation error ($^\circ$) \\
Set & Pair & 2D $<\delta_\mathrm{avg}$ & 3D APD & 2D $<\delta_\mathrm{avg}$ & 3D APD & 3D APD@0.05\,m & APD difference & uniform / dense \\
\midrule
ADT-300 & UQ uniform-64 $-$ memory windows & 0.326 / 0.334 & 0.747 / 0.724 & $-$0.008 [$-$0.025, $+$0.009] & $+$0.023 [$+$0.005, $+$0.041] & $-$0.002 [$-$0.030, $+$0.021] & $+$0.031 [$+$0.017, $+$0.047] & 1.1 / 1.1 \\
 & UQ uniform-64 $-$ whole clip & 0.326 / 0.328 & 0.747 / 0.738 & $-$0.001 [$-$0.006, $+$0.003] & $+$0.009 [$+$0.003, $+$0.015] & $-$0.005 [$-$0.013, $+$0.003] & $+$0.002 [$-$0.004, $+$0.007] & 1.1 / 1.0 \\
 & OD uniform-32 $-$ memory windows & 0.193 / 0.202 & 0.541 / 0.477 & $-$0.008 [$-$0.037, $+$0.017] & $+$0.065 [$+$0.037, $+$0.093] & $+$0.010 [$+$0.001, $+$0.022] & $+$0.050 [$+$0.023, $+$0.077] & 5.9 / 11.9 \\
 & OD uniform-32 $-$ anchor clip & 0.193 / 0.182 & 0.541 / 0.366 & $+$0.012 [$-$0.017, $+$0.040] & $+$0.176 [$+$0.104, $+$0.246] & $+$0.025 [$+$0.005, $+$0.053] & $+$0.232 [$+$0.185, $+$0.281] & 5.9 / 34.0 \\
 & P4D uniform-48 $-$ chunk-and-chain & 0.238 / 0.261 & 0.626 / 0.521 & $-$0.023 [$-$0.050, $+$0.005] & $+$0.105 [$+$0.017, $+$0.192] & $+$0.034 [$-$0.008, $+$0.078] & $+$0.160 [$+$0.053, $+$0.266] & 3.6 / 3.0 \\
\midrule
ADT-long-1000 & UQ uniform-64 $-$ memory windows & 0.261 / 0.324 & 0.728 / 0.751 & $-$0.063 [$-$0.085, $-$0.041] & $-$0.023 [$-$0.042, $-$0.004] & $-$0.008 [$-$0.022, $+$0.004] & $+$0.030 [$+$0.023, $+$0.038] & 2.3 / 0.9 \\
 & OD uniform-32 $-$ memory windows & 0.103 / 0.129 & 0.388 / 0.333 & $-$0.026 [$-$0.042, $-$0.009] & $+$0.056 [$+$0.006, $+$0.111] & $+$0.007 [$+$0.001, $+$0.016] & $+$0.130 [$+$0.095, $+$0.165] & 22.4 / 27.1 \\
 & OD uniform-32 $-$ anchor clip & 0.103 / 0.086 & 0.388 / 0.192 & $+$0.017 [$-$0.011, $+$0.047] & $+$0.196 [$+$0.127, $+$0.273] & $+$0.013 [$+$0.004, $+$0.024] & $+$0.324 [$+$0.286, $+$0.363] & 22.4 / 41.7 \\
\midrule
PO-1000 & UQ uniform-64 $-$ memory windows & 0.407 / 0.516 & 0.646 / 0.687 & $-$0.109 [$-$0.218, $-$0.025] & $-$0.041 [$-$0.093, $-$0.002] & $-$0.093 [$-$0.205, $-$0.010] & $-$0.003 [$-$0.010, $+$0.005] & 1.1 / 0.5 \\
 & UQ uniform-64 $-$ whole clip & 0.407 / 0.480 & 0.646 / 0.664 & $-$0.073 [$-$0.186, $+$0.023] & $-$0.019 [$-$0.084, $+$0.050] & $-$0.080 [$-$0.191, $+$0.002] & $+$0.025 [$-$0.011, $+$0.090] & 1.1 / 0.6 \\
 & OD uniform-32 $-$ memory windows & 0.204 / 0.254 & 0.411 / 0.429 & $-$0.050 [$-$0.087, $-$0.017] & $-$0.018 [$-$0.073, $+$0.029] & $-$0.005 [$-$0.011, $-$0.001] & $+$0.012 [$-$0.019, $+$0.047] & 4.8 / 7.3 \\
 & OD uniform-32 $-$ anchor clip & 0.204 / 0.195 & 0.411 / 0.317 & $+$0.009 [$-$0.059, $+$0.079] & $+$0.094 [$+$0.018, $+$0.174] & $-$0.003 [$-$0.009, $+$0.003] & $+$0.171 [$+$0.090, $+$0.265] & 4.8 / 17.7 \\
 & P4D uniform-48 $-$ chunk-and-chain & 0.191 / 0.196 & 0.418 / 0.371 & $-$0.005 [$-$0.047, $+$0.038] & $+$0.046 [$+$0.010, $+$0.083] & $+$0.003 [$-$0.002, $+$0.009] & $+$0.140 [$+$0.039, $+$0.274] & 3.4 / 4.1 \\
\midrule
DR-late-600 & UQ uniform-64 $-$ memory windows & 0.783 / 0.780 & 0.836 / 0.822 & $+$0.003 [$-$0.001, $+$0.007] & $+$0.014 [$+$0.007, $+$0.020] & $+$0.036 [$+$0.004, $+$0.061] & $+$0.012 [$+$0.002, $+$0.022] & 0.1 / 0.1 \\
 & UQ uniform-64 $-$ whole clip & 0.783 / 0.754 & 0.836 / 0.832 & $+$0.029 [$+$0.020, $+$0.040] & $+$0.004 [$+$0.001, $+$0.008] & $+$0.021 [$+$0.009, $+$0.034] & $+$0.004 [$+$0.001, $+$0.009] & 0.1 / 0.1 \\
 & OD uniform-32 $-$ memory windows & 0.640 / 0.674 & 0.729 / 0.730 & $-$0.034 [$-$0.048, $-$0.020] & $-$0.001 [$-$0.011, $+$0.008] & $-$0.003 [$-$0.017, $+$0.013] & $+$0.000 [$-$0.009, $+$0.009] & 0.6 / 0.6 \\
 & OD uniform-32 $-$ anchor clip & 0.640 / 0.617 & 0.729 / 0.692 & $+$0.024 [$-$0.004, $+$0.053] & $+$0.037 [$+$0.028, $+$0.046] & $+$0.038 [$+$0.019, $+$0.059] & $+$0.037 [$+$0.026, $+$0.048] & 0.6 / 0.7 \\
 & P4D uniform-48 $-$ chunk-and-chain & 0.647 / 0.422 & 0.552 / 0.490 & $+$0.226 [$+$0.196, $+$0.254] & $+$0.062 [$-$0.000, $+$0.135] & $+$0.049 [$+$0.016, $+$0.087] & $+$0.057 [$-$0.007, $+$0.131] & 0.5 / 1.8 \\
\bottomrule
\end{tabular}}
\caption{\textbf{Uniform-$K$ scored in each frame's own camera} (T14, pre-registered). Every strategy's tracks mapped into each frame's camera with the model's own predicted camera (uniform-$K$: cameras interpolated between the encoded frames, as the tracks), one median-norm scale per sequence; 2D: projection with the true intrinsics, 1--16\,px at 256-pixel width. Absolute values (mean over sequences) and differences uniform $-$ dense with paired-bootstrap 95\% CI (10k resamples). The whole clip is out of memory on ADT-long; Point4D uniform-48 is not run there (as \cref{tab:main}).}
\label{tab:supp_t14}
\end{table*}

\paragraph{Motion-adaptive keyframes.} Does spending the same budget where the scene moves beat spreading it evenly?
A two-pass rule, fixed before it was run: encode $\rho K$ evenly spaced frames, measure the predicted 3D motion between
consecutive ones, and give the remaining frames to the segments in proportion to it ($\rho$ and the motion statistic
selected on PointOdyssey validation clips). \Cref{tab:supp_t17}: for UniQuery4R, adaptive frames change APD by at most
0.007 on any set, at 64 and at 80 frames. OpenD4RT gains at its own 32-frame clip on PointOdyssey and ADT-long
($+$0.015 on average, up to $+$0.049), not at 48 frames, where it falls back to anchor-clip inference. Gains on hard
tracks are not where we predicted them (at least $+$0.01 on half the sets: 1/9 and 2/9). Pass 1 adds 0.1--1.7\,s per clip.

\begin{table}[t]
\centering
\footnotesize
\setlength{\tabcolsep}{2pt}
\resizebox{\columnwidth}{!}{%
\begin{tabular}{l cccc}
\toprule
Set & UQ $K{=}64$ & UQ $K{=}80$ & OD $K{=}32$ & OD $K{=}48$ \\
\midrule
PO-500 & $-$0.000 [$-$0.007, $+$0.008] & $+$0.000 [$-$0.004, $+$0.004] & $+$0.015 [$+$0.002, $+$0.029] & $+$0.007 [$-$0.006, $+$0.016] \\
PO-1000 & $+$0.000 [$-$0.005, $+$0.007] & $+$0.003 [$-$0.003, $+$0.010] & $+$0.017 [$+$0.007, $+$0.029] & $+$0.005 [$-$0.006, $+$0.017] \\
PO-2000 & $-$0.000 [$-$0.005, $+$0.005] & $-$0.001 [$-$0.003, $+$0.002] & $+$0.035 [$-$0.008, $+$0.087] & $-$0.008 [$-$0.018, $+$0.002] \\
DR-300 & $-$0.003 [$-$0.010, $+$0.001] & $-$0.003 [$-$0.010, $+$0.001] & $-$0.002 [$-$0.008, $+$0.004] & $+$0.001 [$-$0.001, $+$0.004] \\
ADT-300 & $+$0.007 [$+$0.000, $+$0.015] & $+$0.005 [$-$0.000, $+$0.011] & $+$0.006 [$-$0.004, $+$0.015] & $+$0.000 [$-$0.008, $+$0.009] \\
PStudio-150 & $-$0.001 [$-$0.003, $+$0.001] & $+$0.001 [$-$0.001, $+$0.002] & $-$0.000 [$-$0.003, $+$0.003] & $+$0.001 [$-$0.002, $+$0.003] \\
DR-late-600 & $-$0.000 [$-$0.002, $+$0.001] & $+$0.000 [$-$0.002, $+$0.003] & $-$0.004 [$-$0.010, $+$0.002] & $+$0.003 [$-$0.001, $+$0.007] \\
ADT-long-1000 & $-$0.003 [$-$0.006, $-$0.000] & $-$0.001 [$-$0.003, $+$0.001] & $+$0.021 [$-$0.001, $+$0.049] & $-$0.006 [$-$0.031, $+$0.014] \\
ADT-long-2000 & $+$0.001 [$-$0.002, $+$0.003] & $-$0.004 [$-$0.005, $-$0.002] & $+$0.049 [$+$0.006, $+$0.098] & $+$0.008 [$-$0.022, $+$0.037] \\
\midrule
Mean of the nine sets & $-$0.00001 & $+$0.00007 & $+$0.01519 & $+$0.00106 \\
\bottomrule
\end{tabular}}
\caption{\textbf{Motion-adaptive keyframes $-$ uniform-$K$ at the same budget}, APD (T17, pre-registered; configuration selected on PointOdyssey validation clips). Paired-bootstrap 95\% CI over sequences. Sliding-hard (2\,cm) gains $\geq$0.01 on 1/9 sets (UQ) and 2/9 (OD).}
\label{tab:supp_t17}
\end{table}

\paragraph{Point4D's chunk-and-chain.} \Cref{tab:supp_t15} decomposes its gap to uniform-48 with three oracles fixed
before they were run, each keeping the ones before it: a per-chunk scale, a per-chunk Sim(3) to the ground truth, and
re-initialising the queries from the ground truth at every chunk hand-over (58--86\% of the queries per hand-over; the
others have no ground truth in the image at that frame). The decomposition is not monotone: the least-squares Sim(3), fitted on all
point-frames of a chunk without outlier rejection, is not an upper bound for APD, and on DR-late-600 it lowers APD by
0.134 (by 0.196 when applied per segment to uniform-48, which has no chunks), so that set is not interpretable with
these oracles. Elsewhere, per-chunk scale closes 10--17\% of the gap on PointOdyssey and 44\% on ADT-300; the
re-query closes the rest of the gap on PO-1000 (0.555 vs.\ 0.534 for uniform-48) and a quarter of it on PO-2000, and
changes ADT-300 by 0.01. On PointOdyssey these oracles point to the hand-over of the queries between chunks rather than
the registration of the chunks.

\begin{table}[t]
\centering
\footnotesize
\setlength{\tabcolsep}{2pt}
\resizebox{\columnwidth}{!}{%
\begin{tabular}{l ccc c cc}
\toprule
 & \multicolumn{4}{c}{Point4D chunk-and-chain} & \multicolumn{2}{c}{uniform-48} \\
Set & as run & (a) scale & (b) Sim(3) & (c) re-query & as run & (b) Sim(3) \\
\midrule
PO-1000 & 0.394 & 0.418 & 0.411 & 0.555 (0.411) & 0.534 & 0.558 \\
PO-2000 & 0.321 & 0.357 & 0.373 & 0.470 (0.372) & 0.702 & 0.738 \\
DR-late-600 & 0.496 & 0.491 & 0.357 & 0.307 (0.357) & 0.555 & 0.359 \\
ADT-300 & 0.531 & 0.601 & 0.539 & 0.549 (0.539) & 0.692 & 0.779 \\
\bottomrule
\end{tabular}}
\caption{\textbf{Point4D's chunk-and-chain against uniform-48} (T15, pre-registered diagnostic; ground truth used as oracle). APD. Each oracle keeps the ones before it: (a) per-chunk median-norm scale, (b) per-chunk least-squares Sim(3) to the ground truth, (c) queries re-initialised from the ground truth at every chunk hand-over (in parentheses: (b) of the plain chunk-and-chain re-run in the same job). Last column: the same per-segment Sim(3) applied to uniform-48, which has no chunks.}
\label{tab:supp_t15}
\end{table}

\paragraph{A dedicated 3D tracker.} SpatialTrackerV2~\cite{xiao2025spatialtrackerv2} was added as reference rows,
with no prediction (\cref{tab:supp_t11}): its released offline pipeline (front model on 60-frame windows with 16
overlapping, tracker on 500-frame windows with bundle adjustment), our frame-0 queries, our scorer. The pre-registered
check on WorldTrack-64 flagged the first run (PO 15.0, DR 7.1 APD). Cause: in the first window the pipeline drops
queries of low depth confidence and pads the list with duplicates of the kept ones, so its output order no longer
matches the queries; its own evaluation scores a grid and is unaffected. With the pipeline's \texttt{full\_point}
option the order is kept, and the re-run passed. On the test sets, under the 95.6\,GiB cap of the query models, it
ran out of memory on every PointOdyssey, Dynamic Replica and ADT-long clip and on 24 of 49 ADT-300 clips. On the
clips it completed it is below UniQuery4R uniform-64 (ADT-300 $-$0.031, interval includes zero; PStudio $-$0.130), at
67--78\,s per clip on a 180\,GB data-centre GPU. The ADT-300 clips it completed are harder than average (UniQuery4R uniform-64: 0.721 on
them, 0.746 on all clips).

Because these failures could reflect the 500-frame tracker window rather than the method, a second pre-registered run
(T22) used the window of the checkpoint's own configuration (200 frames, overlap 4), chosen on validation data over the
released online model (mean APD 0.310 vs.\ 0.250 on PO-valA), with the same check (passed; at 64 frames both windows
give the same result). It completes every PointOdyssey and Dynamic Replica clip up to 2000 frames and all of ADT-300,
and runs out of memory on 9 of 20 ADT-long-1000 clips and on all ADT-long-2000 clips. It is below UniQuery4R
uniform-64 on every set (by 0.13--0.59, all intervals below zero) and below OpenD4RT uniform-32 on all eight (intervals below zero on six), and
its APD falls with length on PointOdyssey (0.496, 0.390, 0.333 at 500, 1000, 2000 frames), at 80--930\,s per clip.

\begin{table*}[t]
\centering
\footnotesize
\setlength{\tabcolsep}{3pt}
\begin{tabular}{l cccc}
\toprule
\multicolumn{5}{l}{(a) WorldTrack-64, APD (\%)} \\
& \multicolumn{2}{c}{T11, window 500} & T22 & lowest \\
Subset & first run & order fixed & window 200 & published \\
\midrule
PStudio & 50.6 & 72.3 & 72.3 & 49.9 \\
PO & 15.0 & 69.2 & 69.2 & 53.5 \\
DR & 7.1 & 65.7 & 65.7 & 54.3 \\
ADT & 37.2 & 91.8 & 91.8 & 69.4 \\
\bottomrule
\end{tabular}

\vspace{0.6em}
\resizebox{\textwidth}{!}{%
\begin{tabular}{l ccc ccc cc c}
\toprule
\multicolumn{10}{l}{(b) Test sets, APD on the clips SpatialTrackerV2 completed} \\
& \multicolumn{3}{c}{T11, window 500} & \multicolumn{6}{c}{T22, window 200} \\
\cmidrule(lr){2-4}\cmidrule(lr){5-10}
Set & done & SpaTrkV2 & UQ uni-64 & done & SpaTrkV2 & UQ uni-64 & OD uni-32 & SpaTrkV2 $-$ UQ & s/clip \\
\midrule
PO-500 & 0/13 & \multicolumn{2}{c}{out of memory} & 13/13 & 0.496 & 0.714 & 0.535 & $-$0.218 [$-$0.298, $-$0.150] & 257 \\
PO-1000 & 0/13 & \multicolumn{2}{c}{out of memory} & 13/13 & 0.390 & 0.699 & 0.495 & $-$0.309 [$-$0.427, $-$0.213] & 539 \\
PO-2000 & 0/7 & \multicolumn{2}{c}{out of memory} & 7/7 & 0.333 & 0.792 & 0.488 & $-$0.459 [$-$0.611, $-$0.332] & 933 \\
DR-300 & 0/20 & \multicolumn{2}{c}{out of memory} & 20/20 & 0.660 & 0.838 & 0.759 & $-$0.178 [$-$0.226, $-$0.134] & 211 \\
ADT-300 & 25/49 & 0.690 & 0.721 & 49/49 & 0.529 & 0.746 & 0.580 & $-$0.218 [$-$0.278, $-$0.158] & 144 \\
PStudio-150 & 156/156 & 0.726 & 0.856 & 156/156 & 0.726 & 0.856 & 0.803 & $-$0.130 [$-$0.148, $-$0.114] & 79 \\
DR-late-600 & 0/20 & \multicolumn{2}{c}{out of memory} & 20/20 & 0.704 & 0.832 & 0.729 & $-$0.128 [$-$0.155, $-$0.104] & 419 \\
ADT-long-1000 & 0/20 & \multicolumn{2}{c}{out of memory} & 11/20 & 0.150 & 0.742 & 0.522 & $-$0.592 [$-$0.679, $-$0.504] & 427 \\
ADT-long-2000 & 0/20 & \multicolumn{2}{c}{out of memory} & 0/20 & \multicolumn{2}{c}{out of memory} & -- & -- & -- \\
\bottomrule
\end{tabular}}
\caption{\textbf{SpatialTrackerV2 as a reference} (T11 and T22, pre-registered). Offline checkpoint, our frame-0 queries, same 95.6\,GiB memory cap as the query models; T11: the released long-video configuration (tracker window 500 frames), T22: the checkpoint's own window of 200 frames, chosen on validation data over the online model. (a) The pre-registered check flagged T11's first run; cause and fix in the text. Lowest published value: UniQuery4R Tab.~4. (b) done: clips completed / clips with frame-0 queries, the rest out of memory. UQ uni-64 and OD uni-32 on the same clips. Paired bootstrap 95\% CI on the completed clips; s/clip: one 180\,GB data-centre GPU.}
\label{tab:supp_t11}
\end{table*}

\section{HOT3D-Long}
\label{sec:supp:hot3d}
\paragraph{Construction.} Data: HOT3D-Clips~\cite{banerjee2024hot3d}, training split, Aria RGB stream. Sequences and object annotations are CC BY-SA, object models CC BY-SA with no sale; we do not use the hand annotations. Clips of one sequence with gaps below 50\,ms form a run: 121 runs have at least 500 frames, 32 at least 1000 and 2 at least 2000, too few for a set. One 500-frame run yields no track candidates, leaving 120. Frames are re-projected to a linear camera ($f{=}280$, $512{\times}512$), rotated by $-90^\circ$ and stored as JPEG (quality 95). At the first frame, each pixel inside a modelled object's projection gets its front surface point, which moves with the ground-truth object and camera poses; up to 1024 tracks per clip (seed 0). Visibility: in the image, in the object's released modal mask, front-facing; it is used for strata only. HOT3D is not mentioned in the papers of D4RT, UniQuery4R, 4RC or Point4D or in OpenD4RT's training configuration (checked by text search, not a guarantee about the released weights).

\paragraph{Gates and amendment.} The design was committed before any pose or track was read. The validation gate passed (mean IoU of projected models and released amodal masks 0.951--0.966 on five runs). The feasibility gate failed as written: 0.0\% hard tracks on HOT3D-1000 against the required 5\%, with ground truth from 32 frames at 0.9955 APD and 0.950 on dynamic points at 0.05\,m; prediction P-T25a ($\geq$10\% hard tracks, below 0.90 at 0.05\,m) therefore failed on both counts, and the rule said to run no model on the set. After a ground-truth-only diagnostic we wrote amendment A1 and committed it before the first model job on the set was submitted, then continued. A1 replaces the gate by one that the measured statistics pass by construction ($\geq$3\% of point-frames with 32-frame interpolation error $\geq$5\,cm: 5.0\%; $\geq$50\% of tracks moving $\geq$10\,cm: 70.6\%), and replaces the then untestable P-T25c by a prediction on burst point-frames. The burst metric is thus a post hoc definition with respect to the ground truth of this set, though not to any model output. Thresholds are those of the earlier hard-track definition (5\,cm, $K_\mathrm{ref}{=}32$), and the burst metric has no parameter fitted on HOT3D.

\paragraph{Predictions.} P-T25a failed; P-T25c not testable. P-T25b (BI of windows above uniform-$K$ on HOT3D-1000 for all models, interval above zero for two of three) held, for UniQuery4R and OpenD4RT. P-T25c$'$ (burst APD of windows above uniform-$K$ at 1000 frames for UniQuery4R, OpenD4RT) held. P-T25d (all points, uniform-$K$ $\geq$ windows $-$0.012 at 500 frames) held. P-T25e (the same on strong tracks) held narrowly, at $-$0.0116 for UniQuery4R. Paired differences are in \cref{tab:supp_t25}. On the other sets the burst metric is in \cref{tab:supp_t26}.

\paragraph{Using the set.} HOT3D-Long is an evaluation set built from public data; we do not redistribute its images or tracks. The supplementary code package contains its construction and scoring code, the fixed query indices of every clip, SHA-256 checksums of the built arrays and of the HOT3D files we used, and the package versions; it will be made public with the paper. Re-scoring a logged run with the packaged scorer reproduces every per-clip value of \cref{tab:supp_t25} exactly. \Cref{tab:supp_hot3d_clips} lists the clips. The burst metric needs only ground-truth tracks: a point-frame counts if linear interpolation of the ground truth from 32 evenly spaced frames misses it by $\geq$5\,cm, and APD is computed on those point-frames after the protocol's scale.

\begin{table*}[t]
\centering
\scriptsize
\setlength{\tabcolsep}{6pt}
\begin{tabular}{llll}
\toprule
P0001\_4bf4e21a\_c001859 & P0009\_8c0caf6c\_c002295 & P0011\_4dcdcfec\_c002650 & P0014\_0de48e2c\_c003037 \\
P0001\_624f2ba9\_c001875 & P0009\_8c0caf6c\_c002301$^\ast$ & P0011\_76ea6d47\_c002659 & P0014\_0de48e2c\_c003041$^\ast$ \\
P0001\_a68492d5\_c001919 & P0009\_927973d7\_c002321$^\ast$ & P0011\_ad5f7dee\_c002688 & P0014\_0de48e2c\_c003048 \\
P0001\_a9d6c83d\_c001926 & P0009\_9e03121a\_c002336 & P0011\_ccc678c7\_c002704 & P0014\_1fdca00e\_c003054$^\ast$ \\
P0001\_a9d6c83d\_c001930$^\ast$ & P0009\_9e03121a\_c002340 & P0011\_ccc678c7\_c002709 & P0014\_24cb3bf0\_c003073 \\
P0001\_b2bcbe28\_c001944 & P0009\_9e03121a\_c002344 & P0011\_ccc678c7\_c002717 & P0014\_24cb3bf0\_c003080 \\
P0001\_b2bcbe28\_c001951 & P0009\_b1e71d7f\_c002356$^\ast$ & P0011\_cd22f5e0\_c002723 & P0014\_65c6a968\_c003087 \\
P0001\_f6cc0cc8\_c001961 & P0009\_b1e71d7f\_c002364 & P0011\_cd22f5e0\_c002729 & P0014\_6db96fd0\_c003114 \\
P0002\_016222d1\_c001971$^\ast$ & P0009\_cf323827\_c002379 & P0011\_cee8fe4f\_c002737 & P0014\_8254f925\_c003122$^\ast$ \\
P0002\_016222d1\_c001984$^\ast$ & P0009\_e71e2f24\_c002407 & P0011\_d0f907a0\_c002747$^\ast$ & P0014\_8254f925\_c003134 \\
P0002\_2ea9af5b\_c001991 & P0009\_e71e2f24\_c002415 & P0011\_dbf1ebb7\_c002765 & P0014\_84ea2dcc\_c003141$^\ast$ \\
P0002\_2ea9af5b\_c002002 & P0009\_ea91844d\_c002423 & P0011\_ff7cfc3a\_c002788 & P0014\_84ea2dcc\_c003153$^\ast$ \\
P0002\_59a84a3a\_c002010 & P0010\_0ecbf39f\_c002432 & P0012\_0323d770\_c002801$^\ast$ & P0014\_84ea2dcc\_c003162 \\
P0002\_59a84a3a\_c002014 & P0010\_0ecbf39f\_c002438$^\ast$ & P0012\_44c5f677\_c002832$^\ast$ & P0014\_9a25ec6a\_c003172 \\
P0002\_65085bfc\_c002025 & P0010\_1573a837\_c002455$^\ast$ & P0012\_476bae57\_c002854 & P0014\_9b7a0725\_c003177 \\
P0002\_65085bfc\_c002032$^\ast$ & P0010\_1c9fe708\_c002479 & P0012\_476bae57\_c002860 & P0014\_e40eec5d\_c003184 \\
P0003\_5766eae8\_c002071 & P0010\_924e574e\_c002512 & P0012\_6e4f7815\_c002864 & P0014\_f7ba43e0\_c003204 \\
P0003\_5766eae8\_c002075$^\ast$ & P0010\_99385ad8\_c002518 & P0012\_73e66984\_c002873 & P0015\_1eb4f17f\_c003214 \\
P0003\_743d3087\_c002084 & P0010\_99385ad8\_c002528 & P0012\_73e66984\_c002878 & P0015\_1eb4f17f\_c003218 \\
P0003\_743d3087\_c002096 & P0010\_b152143e\_c002537 & P0012\_73e66984\_c002886 & P0015\_1eb4f17f\_c003222 \\
P0003\_cbd17f20\_c002114$^\ast$ & P0010\_fd1891a8\_c002562$^\ast$ & P0012\_af3dab9a\_c002902 & P0015\_3c7f5241\_c003233 \\
P0003\_e3a74169\_c002138 & P0010\_fd1891a8\_c002573 & P0012\_af3dab9a\_c002907$^\ast$ & P0015\_42b8b389\_c003253 \\
P0003\_e3a74169\_c002146 & P0011\_0c2d00ed\_c002586 & P0012\_af3dab9a\_c002916 & P0015\_53358a64\_c003268 \\
P0003\_ebdc6ff7\_c002153$^\ast$ & P0011\_0c2d00ed\_c002591 & P0012\_b8fc4c1b\_c002922 & P0015\_60573a3b\_c003275 \\
P0003\_f4730606\_c002176 & P0011\_11475e24\_c002596 & P0012\_b8fc4c1b\_c002930$^\ast$ & P0015\_7e95628d\_c003292 \\
P0003\_f4730606\_c002180$^\ast$ & P0011\_11475e24\_c002600$^\ast$ & P0012\_ca1f6626\_c002950$^\ast$ & P0015\_b0c5102b\_c003303$^\ast$ \\
P0009\_02511c2f\_c002199$^\ast$ & P0011\_2255f410\_c002612$^\ast$ & P0012\_ca1f6626\_c002962 & P0015\_c3e1f590\_c003318 \\
P0009\_0e02bf39\_c002209 & P0011\_47878e48\_c002628 & P0012\_d6272ce1\_c002968 & P0015\_cc5dfd13\_c003333 \\
P0009\_0e02bf39\_c002219 & P0011\_47878e48\_c002634$^\ast$ & P0012\_e846d3cc\_c003002 & P0015\_e7458eb3\_c003348$^\ast$ \\
P0009\_1b21bb01\_c002233$^\ast$ & P0011\_4dcdcfec\_c002645 & P0012\_f7e3880b\_c003033 & P0015\_e7458eb3\_c003355 \\
\bottomrule
\end{tabular}
\caption{\textbf{HOT3D-Long clips}. Name: HOT3D sequence and the first HOT3D-Clips training clip (Aria) of a run of contiguous clips; HOT3D-500 uses its first 500 frames (120 clips), HOT3D-1000 its first 1000 ($^\ast$, 32 clips).}
\label{tab:supp_hot3d_clips}
\end{table*}

\begin{table*}[t]
\centering
\footnotesize
\setlength{\tabcolsep}{3pt}
\resizebox{\textwidth}{!}{%
\begin{tabular}{l cccccc}
\toprule
Pair & all & strong & burst & BI & all, 5\,cm$^\ddagger$ & strong, 5\,cm$^\ddagger$ \\
\midrule
\multicolumn{7}{l}{\emph{HOT3D-500}} \\
UQ windows $-$ uniform-64 & $+$.005 [$-$.006, $+$.017] & $+$.012 [$-$.001, $+$.026] & \textbf{$+$.032 [$+$.011, $+$.054]} & \textbf{$+$.154 [$+$.065, $+$.248]} & \textbf{$-$.018 [$-$.040, $-$.000]} & $-$.007 [$-$.029, $+$.012] \\
UQ whole clip $-$ uniform-64 & \textbf{$-$.015 [$-$.025, $-$.006]} & \textbf{$-$.016 [$-$.027, $-$.007]} & $-$.006 [$-$.016, $+$.003] & $+$.019 [$-$.016, $+$.057] & \textbf{$-$.007 [$-$.013, $-$.000]} & \textbf{$-$.006 [$-$.011, $-$.000]} \\
OD windows $-$ uniform-32 & \textbf{$-$.024 [$-$.036, $-$.014]} & \textbf{$-$.022 [$-$.034, $-$.011]} & $+$.002 [$-$.017, $+$.020] & \textbf{$+$.044 [$+$.002, $+$.086]} & \textbf{$-$.069 [$-$.093, $-$.046]} & \textbf{$-$.026 [$-$.047, $-$.007]} \\
OD anchor clip $-$ uniform-32 & \textbf{$-$.074 [$-$.092, $-$.058]} & \textbf{$-$.065 [$-$.084, $-$.047]} & \textbf{$+$.043 [$+$.015, $+$.071]} & $+$.029 [$-$.012, $+$.072] & \textbf{$-$.192 [$-$.231, $-$.152]} & \textbf{$-$.078 [$-$.103, $-$.054]} \\
4RC windows $-$ uniform-128 & $+$.002 [$-$.002, $+$.006] & $+$.002 [$-$.001, $+$.005] & $+$.007 [$-$.000, $+$.015] & $+$.018 [$-$.005, $+$.047] & \textbf{$-$.028 [$-$.039, $-$.018]} & \textbf{$-$.013 [$-$.023, $-$.003]} \\
P4D chunk-and-chain $-$ uniform-48$^\dagger$ & \textbf{$-$.029 [$-$.050, $-$.007]} & $-$.012 [$-$.036, $+$.011] & \textbf{$+$.037 [$+$.006, $+$.068]} & $+$.033 [$-$.015, $+$.081] & $-$.006 [$-$.019, $+$.007] & $-$.003 [$-$.015, $+$.009] \\
\midrule
\multicolumn{7}{l}{\emph{HOT3D-1000}} \\
UQ windows $-$ uniform-64 & $+$.008 [$-$.009, $+$.025] & $+$.017 [$-$.002, $+$.036] & \textbf{$+$.052 [$+$.030, $+$.075]} & \textbf{$+$.168 [$+$.108, $+$.236]} & $+$.011 [$-$.009, $+$.034] & $+$.018 [$-$.001, $+$.040] \\
OD windows $-$ uniform-32 & $+$.003 [$-$.008, $+$.012] & \textbf{$+$.010 [$+$.001, $+$.018]} & \textbf{$+$.024 [$+$.004, $+$.044]} & \textbf{$+$.057 [$+$.016, $+$.119]} & \textbf{$-$.081 [$-$.138, $-$.033]} & $-$.023 [$-$.053, $+$.004] \\
OD anchor clip $-$ uniform-32 & \textbf{$-$.046 [$-$.074, $-$.017]} & \textbf{$-$.026 [$-$.051, $-$.000]} & \textbf{$+$.102 [$+$.059, $+$.148]} & \textbf{$+$.074 [$+$.022, $+$.140]} & \textbf{$-$.189 [$-$.276, $-$.108]} & \textbf{$-$.102 [$-$.161, $-$.047]} \\
4RC windows $-$ uniform-128 & $-$.002 [$-$.007, $+$.002] & $-$.003 [$-$.006, $+$.000] & $+$.003 [$-$.004, $+$.010] & $+$.022 [$-$.004, $+$.069] & \textbf{$-$.023 [$-$.035, $-$.011]} & \textbf{$-$.019 [$-$.031, $-$.009]} \\
P4D chunk-and-chain $-$ uniform-48$^\dagger$ & \textbf{$-$.080 [$-$.127, $-$.032]} & $-$.039 [$-$.089, $+$.016] & \textbf{$+$.055 [$+$.003, $+$.110]} & \textbf{$+$.075 [$+$.033, $+$.127]} & \textbf{$-$.025 [$-$.040, $-$.011]} & $-$.007 [$-$.023, $+$.006] \\
\bottomrule
\end{tabular}}
\caption{\textbf{Paired differences on HOT3D-Long}: mean, 95\% paired bootstrap interval over clips (10k resamples); bold: excludes zero. Subsets count a clip when it has the required tracks or point-frames. $^\dagger$Not among the pairs named in advance; computed post hoc from the logged per-clip values. $^\ddagger$APD at the single threshold 0.05\,m, post hoc. UniQuery4R's whole clip was planned on HOT3D-500 only.}
\label{tab:supp_t25}
\end{table*}

\section{Density on demand and predicting $K$}
\label{sec:supp:ondemand}
\paragraph{Density on demand (T26).} We asked whether uniform-$K$ can decide by itself where to add memory-window blocks. Self-error: how far a track's prediction at an encoded frame lies from the interpolation of its two neighbours on the grid, relative to the median norm; it needs no ground truth. Configurations were selected on validation data; 4RC had no admissible configuration and no test run, and the first search also had none for UniQuery4R or OpenD4RT, so we added larger thresholds and a block budget (amendment A2, the single further attempt, written after uniform-$K$ vs.\ windows on HOT3D-Long had been seen, but no gated test result). All four predictions failed (\cref{tab:supp_t26}): no loss over all points against uniform-$K$ (P-T26a: UniQuery4R $-$0.005 and $-$0.008 on ADT-long, margin 0.005); half of the windows' BI gain recovered (b: 18--51\% of it); block share at most 0.5 (c: up to 0.526; the budget rounds up); $+$0.01 burst APD on HOT3D-1000 (d: $+$0.005 for both). The self-error itself does rank tracks (AUROC 0.79--0.93 for hard or strong tracks), so the flagged segments hold only part of the windows' advantage.

\begin{table*}[t]
\centering
\footnotesize
\setlength{\tabcolsep}{3pt}
\resizebox{\textwidth}{!}{%
\begin{tabular}{l cccc cccc}
\toprule
 & \multicolumn{4}{c}{UniQuery4R} & \multicolumn{4}{c}{OpenD4RT} \\
Set & all & burst & BI & blocks & all & burst & BI & blocks \\
\midrule
PO-1000 & .699 / .702 / .703 & .655 / .678 / .665 & .384 / .469 / .428 & 0.50 & .495 / .483 / .499 & .463 / .469 / .470 & .111 / .264 / .153 & 0.50 \\
PO-2000 & .792 / .799 / .797 & .699 / .749 / .712 & .512 / .606 / .554 & 0.51 & .488 / .536 / .487 & .425 / .500 / .425 & .137 / .373 / .209 & 0.51 \\
DR-late-600 & .832 / .820 / .832 & .724 / .715 / .726 & .348 / .375 / .360 & 0.53 & .729 / .729 / .730 & .627 / .667 / .634 & .069 / .269 / .158 & 0.50 \\
ADT-l-1000 & .760 / .734 / .755 & .427 / .409 / .423 & .135 / .156 / .125 & 0.50 & .619 / .487 / .619 & .188 / .152 / .189 & .006 / .024 / .006 & 0.45 \\
ADT-l-2000 & .784 / .746 / .775 & .412 / .388 / .405 & .143 / .176 / .141 & 0.51 & .493 / .420 / .492 & .154 / .127 / .155 & .017 / .031 / .034 & 0.44 \\
HOT3D-500 & .830 / .835 / .829 & .766 / .798 / .766 & .322 / .477 / .320 & 0.49 & .723 / .698 / .722 & .596 / .598 / .597 & .092 / .136 / .103 & 0.46 \\
HOT3D-1000 & .785 / .793 / .783 & .743 / .794 / .748 & .283 / .451 / .313 & 0.50 & .648 / .650 / .647 & .522 / .545 / .526 & .042 / .099 / .054 & 0.46 \\
\bottomrule
\end{tabular}}
\caption{\textbf{Density on demand} (T26; negative result). APD on all point-frames, APD on burst point-frames and BI, as uniform-$K$ / memory windows / gated; blocks: share of the memory-window blocks the gate runs. ADT-long rows use the rebuilt clips (\cref{tab:supp_m03}). The burst columns also give the burst metric on the sets other than HOT3D-Long (post hoc).}
\label{tab:supp_t26}
\end{table*}

\paragraph{Predicting $K$ (T27).} On PointOdyssey the number of frames a video needs appeared to follow from its motion. Fixed in advance: Spearman correlation of $K_\mathrm{int}$ and $K_\mathrm{sat}$ at least 0.5 pooled and 0.4 on HOT3D-500, and a self-error rule (Auto-$K$) matching $K{=}64$. Both failed (\cref{tab:supp_t27}): 0.37 and 0.09, and Auto-$K$ 0.009 and 0.037 below $K{=}64$ on HOT3D-500 and -1000 (threshold selected on validation; the self-error's scale does not transfer). Elsewhere we keep the $K$ chosen on validation.

\begin{table*}[t]
\centering
\footnotesize
\setlength{\tabcolsep}{4pt}
\begin{tabular}{lc cccccc ccc c}
\toprule
Set & $n$ & $K{=}8$ & $K{=}16$ & $K{=}32$ & $K{=}64$ & $K{=}128$ & $K{=}256$ & $K_\mathrm{int}$ & $K_\mathrm{sat}$ & $\rho$ & Auto-$K$ (mean $K$ / APD) \\
\midrule
PO-1000 & 13 & .619 & .662 & .682 & .699 & .706 & .707 & 84 & 89 & 0.58 & 62 / 0.680 \\
PO-2000 & 7 & .750 & .760 & .767 & .792 & .802 & .804 & 119 & 104 & 0.32 & 16 / 0.760 \\
DR-late-600 & 20 & .817 & .821 & .830 & .832 & .831 & .830 & 26 & 31 & 0.42 & 16 / 0.821 \\
ADT-l-1000 & 20 & .755 & .768 & .763 & .760 & .758 & .755 & 14 & 14 & 0.31 & 16 / 0.768 \\
HOT3D-500 & 120 & .827 & .835 & .832 & .830 & .824 & .819 & 9 & 30 & 0.09 & 59 / 0.821 \\
HOT3D-1000 & 32 & .786 & .782 & .797 & .785 & .760 & .750 & 10 & 26 & 0.18 & 102 / 0.748 \\
\bottomrule
\end{tabular}
\caption{\textbf{UniQuery4R's APD by number of encoded frames} (T27; both predictions not confirmed). $K_\mathrm{int}$: smallest $K$ at which ground-truth interpolation reaches 0.95 APD on dynamic points, $K_\mathrm{sat}$: smallest $K$ within 0.005 of APD at $K{=}256$ (means over clips), $\rho$: their Spearman correlation over clips. ADT-long-1000 uses the rebuilt clips (\cref{tab:supp_m03}).}
\label{tab:supp_t27}
\end{table*}

\paragraph{Where the official modes gain on burst point-frames (T28).}
\label{sec:supp:t28}
We had suggested that the official modes observe the frames between uniform-$K$'s encoded frames. Fixed in advance (pre-registered after T25, before any per-frame breakdown; saved predictions, no new model run): on HOT3D-1000, for OpenD4RT's anchor clip and Point4D's chunk-and-chain, (a) the advantage over uniform-$K$ on burst point-frames is larger by $\geq$0.03 far from uniform-$K$'s frames (more than a quarter of their spacing away) than near them, and (b) keeping the official prediction only at uniform-$K$'s frames and interpolating it removes at least half of the advantage. Both predictions failed for both models (\cref{tab:supp_t28}): the advantage is as large near as far, and resampling removes 0.014 of OpenD4RT's $+$0.102 and 0.003 of Point4D's $+$0.055. As a descriptive secondary pair, UniQuery4R's memory windows keep $+$0.040 of their $+$0.052 after the same resampling; for OpenD4RT's windows the remainder, $+$0.015, has an interval including zero. On HOT3D-Long the burst gains of the dense and official strategies therefore lie mostly in their predictions at frames that uniform-$K$ also encodes, not in motion observed between them: kept at those frames and interpolated, the official predictions remain $+$0.088 (OpenD4RT) and $+$0.052 (Point4D) above uniform-$K$ (last column). A post hoc reading for OpenD4RT: its official mode encodes, for each target frame, frame 0 and the 31 frames up to the target (OpenD4RT's \texttt{infer\_track\_3d.py}), while uniform-32 encodes frame 0, the target and 30 frames spread over the video. At the frames uniform-32 encodes, the two predictions therefore come from inputs that differ only in those 30 frames, so the $+$0.088 is due to the consecutive frames around the target. The other two pairs differ in more than the context frames.

\begin{table*}[t]
\centering
\footnotesize
\setlength{\tabcolsep}{3pt}
\resizebox{\textwidth}{!}{%
\begin{tabular}{lcccccc}
\toprule
Pair & near & far & far $-$ near & all burst & loss by resampling & resampled $-$ uniform \\
\midrule
\multicolumn{7}{l}{\emph{HOT3D-500}} \\
OD anchor clip $-$ uniform-32 & \textbf{$+$.051 [$+$.019, $+$.083]} & \textbf{$+$.042 [$+$.013, $+$.069]} & $-$.003 [$-$.017, $+$.011] & \textbf{$+$.043 [$+$.015, $+$.071]} & $+$.000 [$-$.007, $+$.008] & \textbf{$+$.043 [$+$.014, $+$.072]} \\
P4D chunk-and-chain $-$ uniform-48 & \textbf{$+$.042 [$+$.010, $+$.073]} & \textbf{$+$.036 [$+$.005, $+$.068]} & $-$.005 [$-$.017, $+$.005] & \textbf{$+$.037 [$+$.006, $+$.068]} & $-$.000 [$-$.003, $+$.003] & \textbf{$+$.037 [$+$.007, $+$.068]} \\
UQ windows $-$ uniform-64$^\ast$ & \textbf{$+$.031 [$+$.010, $+$.054]} & \textbf{$+$.033 [$+$.011, $+$.056]} & $+$.002 [$-$.004, $+$.008] & \textbf{$+$.032 [$+$.011, $+$.054]} & \textbf{$+$.003 [$+$.000, $+$.005]} & \textbf{$+$.029 [$+$.009, $+$.051]} \\
OD windows $-$ uniform-32$^\ast$ & $+$.005 [$-$.017, $+$.028] & $+$.002 [$-$.017, $+$.020] & $-$.003 [$-$.015, $+$.008] & $+$.002 [$-$.017, $+$.020] & \textbf{$+$.008 [$+$.002, $+$.014]} & $-$.006 [$-$.025, $+$.012] \\
\midrule
\multicolumn{7}{l}{\emph{HOT3D-1000}} \\
OD anchor clip $-$ uniform-32 & \textbf{$+$.112 [$+$.072, $+$.153]} & \textbf{$+$.101 [$+$.056, $+$.152]} & $-$.010 [$-$.032, $+$.010] & \textbf{$+$.102 [$+$.059, $+$.148]} & $+$.014 [$-$.004, $+$.036] & \textbf{$+$.088 [$+$.051, $+$.128]} \\
P4D chunk-and-chain $-$ uniform-48 & \textbf{$+$.058 [$+$.004, $+$.114]} & \textbf{$+$.053 [$+$.002, $+$.107]} & $-$.004 [$-$.017, $+$.010] & \textbf{$+$.055 [$+$.003, $+$.110]} & $+$.003 [$-$.001, $+$.007] & \textbf{$+$.052 [$+$.000, $+$.106]} \\
UQ windows $-$ uniform-64$^\ast$ & \textbf{$+$.048 [$+$.026, $+$.072]} & \textbf{$+$.055 [$+$.033, $+$.078]} & \textbf{$+$.007 [$+$.001, $+$.013]} & \textbf{$+$.052 [$+$.030, $+$.075]} & \textbf{$+$.012 [$+$.006, $+$.020]} & \textbf{$+$.040 [$+$.018, $+$.063]} \\
OD windows $-$ uniform-32$^\ast$ & \textbf{$+$.024 [$+$.002, $+$.047]} & \textbf{$+$.024 [$+$.005, $+$.045]} & $+$.000 [$-$.013, $+$.013] & \textbf{$+$.024 [$+$.004, $+$.044]} & $+$.009 [$-$.001, $+$.018] & $+$.015 [$-$.004, $+$.034] \\
\bottomrule
\end{tabular}}
\caption{\textbf{Burst point-frames by distance to uniform-$K$'s frames} (T28; both predictions not confirmed). Burst APD differences, mean and 95\% paired bootstrap interval over clips; bold: excludes zero. Near: within a quarter of uniform-$K$'s frame spacing; far: beyond. Resampled: the first strategy's prediction kept at uniform-$K$'s frames and linearly interpolated. $^\ast$Descriptive, not among the predictions.}
\label{tab:supp_t28}
\end{table*}

\paragraph{Which context helps (T29).}
\label{sec:supp:t29}
Fixed in advance after T28, before any run of these rules: each of uniform-32's frames $t$ is predicted by OpenD4RT from its own 32-frame clip (frame 0, $t$ and 30 further frames chosen by a rule), and the 32 predictions are interpolated as uniform-32's. The rules are the official anchor clip (frames $t{-}30\ldots t{-}1$), uniform-32's own frames (spread; one clip for every $t$), 30 consecutive frames 100 frames away (shifted) and every fourth frame before $t$ (strided). The official and spread rules reproduce T28's resampled official prediction and uniform-32 to within $10^{-7}$ burst APD. Both predictions held on HOT3D-1000 (\cref{tab:supp_t29}): of the official rule's $+$0.088 over spread, the shifted rule keeps none ($-$0.001; P-T29a: at most half) and the strided rule keeps $+$0.065 (P-T29b: at least half). HOT3D-500 agrees ($+$0.043, $-$0.059, $+$0.031). Over all point-frames every per-target rule is below spread, since its clips do not share a scale. With each clip's prediction rescaled through its prediction of frame 0 (no ground truth), the official and strided gains on burst point-frames shrink to $+$0.021 at 1000 frames (intervals including zero) and vanish at 500 ($-$0.008, $-$0.010), while the shifted rule stays the lowest. This check had no prediction and cannot separate context from scale: in a clip whose other frames are far from frame 0, the prediction of frame 0 may itself be less accurate. Compute: about 5 GPU-hours on 24\,GB GPUs, against the 2 hours we had estimated.

\begin{table*}[t]
\centering
\footnotesize
\setlength{\tabcolsep}{4pt}
\begin{tabular}{l cccc}
\toprule
Context of the clip for target $t$ & burst, over clips & over recordings & burst, scale-aligned & all point-frames \\
\midrule
\multicolumn{5}{l}{\emph{HOT3D-500} (spread burst APD 0.596)} \\
official: frames $t{-}30$\ldots$t{-}1$ & $+$.043 \textbf{[$+$.014, $+$.072]} (72/108) & \textbf{[$+$.015, $+$.070]} & $-$.008 [$-$.035, $+$.018] & $-$.071 \textbf{[$-$.088, $-$.055]} \\
shifted: 30 consecutive, 100 frames away & $-$.059 \textbf{[$-$.083, $-$.036]} (33/108) & \textbf{[$-$.085, $-$.034]} & $-$.052 \textbf{[$-$.071, $-$.033]} & $-$.082 \textbf{[$-$.097, $-$.067]} \\
strided: $t{-}4j$, $j{=}1\ldots30$ & $+$.031 \textbf{[$+$.004, $+$.057]} (69/108) & \textbf{[$+$.006, $+$.056]} & $-$.010 [$-$.032, $+$.011] & $-$.038 \textbf{[$-$.054, $-$.023]} \\
\multicolumn{5}{l}{\emph{HOT3D-1000} (spread burst APD 0.522)} \\
official: frames $t{-}30$\ldots$t{-}1$ & $+$.088 \textbf{[$+$.051, $+$.128]} (21/31) & \textbf{[$+$.051, $+$.129]} & $+$.021 [$-$.005, $+$.049] & $-$.038 \textbf{[$-$.065, $-$.009]} \\
shifted: 30 consecutive, 100 frames away & $-$.001 [$-$.029, $+$.029] (12/31) & [$-$.029, $+$.029] & $-$.011 [$-$.031, $+$.008] & $-$.045 \textbf{[$-$.070, $-$.021]} \\
strided: $t{-}4j$, $j{=}1\ldots30$ & $+$.065 \textbf{[$+$.031, $+$.103]} (24/31) & \textbf{[$+$.030, $+$.105]} & $+$.020 [$-$.003, $+$.042] & $-$.025 \textbf{[$-$.050, $-$.002]} \\
\bottomrule
\end{tabular}
\caption{\textbf{Which context helps OpenD4RT on burst point-frames} (T29, pre-registered on HOT3D-1000; P-T29a held, P-T29b held). Each uniform-32 frame $t$ is predicted from its own 32-frame clip: frame 0, $t$ and 30 frames under the rule, then interpolated as uniform-32. Entries: APD difference to the spread clip (uniform-32's own frames): mean, 95\% paired bootstrap interval over clips (bold: excludes zero) and clips on which the rule scores higher; the interval over recordings; burst APD with each clip's prediction scaled through its frame-0 prediction (no ground truth); APD over all point-frames. The official and spread rules reproduce the logged runs of T28 to within $10^{-7}$ burst APD.}
\label{tab:supp_t29}
\end{table*}

\section{Statistical sensitivity (T30)}
\label{sec:supp:t30}
Written down before it was run; post hoc with respect to every result it
re-analyses (logged per-clip values, no new model run).

\paragraph{HOT3D-Long by recording.} HOT3D-500's 120 clips come from 78 recordings of 9 people, and each HOT3D-1000 clip extends a HOT3D-500 clip, so the two lengths are not independent tests. \Cref{tab:supp_t30a} repeats the main paired comparisons with recordings as the bootstrap unit and with each person's clips left out. Over recordings, every interval keeps whether it excludes zero except Point4D's burst gains at 1000 frames ($+$0.055 directly, $+$0.052 resampled), whose intervals then include zero; leaving one person out has the same effect in 6 and 7 of the 9 cases. Elsewhere this status changes in at most 3 of the 9 cases, except for OpenD4RT's windows' BI at 500 frames (6).

\paragraph{Non-inferiority.} \Cref{tab:supp_t30b} gives, for every comparison behind ``uniform-$K$ comes within 0.012 APD of the dense strategies'', the one-sided 95\% upper bound of the difference. Up to 1000 frames and over all points it is below 0.012 in 42 of 47 comparisons; the exceptions are the memory windows of OpenD4RT and 4RC on PO-1000 (0.014, 0.026) and of UniQuery4R on HOT3D-500 and HOT3D-1000 (0.015, 0.022), and Point4D's chunk-and-chain on DR-300 (0.028, mean $-$0.019). At 0.01, the margin of the pre-registered P1 (\cref{tab:confirm}), 41 of the 47 are non-inferior, and 36 at 0.005. The margin of 0.012 is itself post hoc: our first claim was parity, and we widened it to 0.012 after the middle-frame-query check found that gap on PO-1000 (\cref{sec:supp:robust}). The pre-registered margin predictions (P15, P-T25d, P-T25e) were stated on point estimates and held as stated.

\paragraph{PO-2000 per sequence.} \Cref{tab:supp_t30c} lists every strategy on the seven sequences. On the hard tracks, memory windows score higher than uniform-$K$ on all seven for both UniQuery4R and OpenD4RT.

\paragraph{The burst metric on every set.} \Cref{tab:supp_t30d} applies it to the other long sets. Memory windows are more accurate on burst point-frames for UniQuery4R on PO-1000 and PO-2000 and for OpenD4RT on PO-2000 and DR-late-600. On ADT-long neither model's windows are (UniQuery4R $-$0.019 and $-$0.024, OpenD4RT $-$0.036 and $-$0.026, intervals including zero), while BI still leans towards them ($+$0.013 to $+$0.033, intervals including zero). We did not investigate why.

\begin{table*}[t]
\centering
\footnotesize
\setlength{\tabcolsep}{2.5pt}
\resizebox{\textwidth}{!}{%
\begin{tabular}{ll cccc cccc}
\toprule
 & & \multicolumn{4}{c}{HOT3D-500} & \multicolumn{4}{c}{HOT3D-1000} \\
Pair & Points & mean & clips & recordings & one participant out & mean & clips & recordings & one participant out \\
\midrule
UQ windows $-$ uniform-64 & all & $+$.005 & [$-$.006, $+$.017] & [$-$.006, $+$.016] & $-$.000, $+$.008 (0) & $+$.008 & [$-$.009, $+$.025] & [$-$.010, $+$.024] & $-$.000, $+$.015 (0) \\
UQ windows $-$ uniform-64 & strong & $+$.012 & [$-$.001, $+$.026] & [$-$.002, $+$.025] & $+$.005, $+$.015 (1) & $+$.017 & [$-$.002, $+$.036] & [$-$.001, $+$.036] & $+$.009, $+$.025 (1) \\
UQ windows $-$ uniform-64 & burst & $+$.032 & \textbf{[$+$.011, $+$.054]} & \textbf{[$+$.010, $+$.053]} & $+$.023, $+$.036 (0) & $+$.052 & \textbf{[$+$.030, $+$.075]} & \textbf{[$+$.031, $+$.076]} & $+$.045, $+$.056 (0) \\
UQ windows $-$ uniform-64 & BI & $+$.154 & \textbf{[$+$.065, $+$.248]} & \textbf{[$+$.058, $+$.254]} & $+$.116, $+$.176 (0) & $+$.168 & \textbf{[$+$.108, $+$.236]} & \textbf{[$+$.107, $+$.239]} & $+$.146, $+$.183 (0) \\
OD windows $-$ uniform-32 & burst & $+$.002 & [$-$.017, $+$.020] & [$-$.017, $+$.019] & $-$.005, $+$.007 (0) & $+$.024 & \textbf{[$+$.004, $+$.044]} & \textbf{[$+$.004, $+$.044]} & $+$.021, $+$.028 (0) \\
OD windows $-$ uniform-32 & BI & $+$.044 & \textbf{[$+$.002, $+$.086]} & \textbf{[$+$.003, $+$.082]} & $+$.027, $+$.062 (6) & $+$.057 & \textbf{[$+$.016, $+$.119]} & \textbf{[$+$.015, $+$.122]} & $+$.034, $+$.064 (0) \\
OD anchor clip $-$ uniform-32 & burst & $+$.043 & \textbf{[$+$.015, $+$.071]} & \textbf{[$+$.016, $+$.070]} & $+$.033, $+$.051 (0) & $+$.102 & \textbf{[$+$.059, $+$.148]} & \textbf{[$+$.059, $+$.149]} & $+$.084, $+$.118 (0) \\
OD anchor clip $-$ uniform-32 & BI & $+$.029 & [$-$.012, $+$.072] & [$-$.010, $+$.067] & $+$.018, $+$.039 (1) & $+$.074 & \textbf{[$+$.022, $+$.140]} & \textbf{[$+$.022, $+$.144]} & $+$.047, $+$.087 (0) \\
4RC windows $-$ uniform-128 & burst & $+$.007 & [$-$.000, $+$.015] & [$-$.000, $+$.015] & $+$.005, $+$.008 (0) & $+$.003 & [$-$.004, $+$.010] & [$-$.004, $+$.010] & $-$.000, $+$.006 (1) \\
4RC windows $-$ uniform-128 & BI & $+$.018 & [$-$.005, $+$.047] & [$-$.006, $+$.047] & $+$.008, $+$.024 (0) & $+$.022 & [$-$.004, $+$.069] & [$-$.005, $+$.066] & $-$.001, $+$.027 (0) \\
P4D chunk-and-chain $-$ uniform-48 & burst & $+$.037 & \textbf{[$+$.006, $+$.068]} & \textbf{[$+$.004, $+$.070]} & $+$.025, $+$.047 (3) & $+$.055 & \textbf{[$+$.003, $+$.110]} & [$-$.001, $+$.112] & $+$.040, $+$.073 (6) \\
P4D chunk-and-chain $-$ uniform-48 & BI & $+$.033 & [$-$.015, $+$.081] & [$-$.018, $+$.086] & $+$.014, $+$.044 (0) & $+$.075 & \textbf{[$+$.033, $+$.127]} & \textbf{[$+$.034, $+$.124]} & $+$.060, $+$.088 (0) \\
\midrule
OD anchor clip, resampled $-$ uniform-32 & burst & $+$.043 & \textbf{[$+$.014, $+$.072]} & \textbf{[$+$.015, $+$.070]} & $+$.031, $+$.051 (1) & $+$.088 & \textbf{[$+$.051, $+$.128]} & \textbf{[$+$.051, $+$.129]} & $+$.072, $+$.100 (0) \\
P4D chunk-and-chain, resampled $-$ uniform-48 & burst & $+$.037 & \textbf{[$+$.007, $+$.068]} & \textbf{[$+$.005, $+$.070]} & $+$.026, $+$.048 (2) & $+$.052 & \textbf{[$+$.000, $+$.106]} & [$-$.004, $+$.108] & $+$.036, $+$.069 (7) \\
UQ windows, resampled $-$ uniform-64 & burst & $+$.029 & \textbf{[$+$.009, $+$.051]} & \textbf{[$+$.008, $+$.051]} & $+$.020, $+$.034 (1) & $+$.040 & \textbf{[$+$.018, $+$.063]} & \textbf{[$+$.019, $+$.063]} & $+$.034, $+$.044 (0) \\
\bottomrule
\end{tabular}}
\caption{\textbf{HOT3D-Long by recording} (T30, post hoc). Mean paired difference with its 95\% bootstrap interval over clips (as \cref{tab:supp_t25}) and over recordings (HOT3D-500: 120 clips from 78 recordings of 9 participants; HOT3D-1000: 32 clips from 30 recordings, each extending a HOT3D-500 clip); bold: excludes zero. One participant out: range of the mean over the 9 cases and, in parentheses, in how many of them the interval over clips changes whether it excludes zero. Resampled: kept at uniform-$K$'s frames and interpolated (\cref{tab:supp_t28}).}
\label{tab:supp_t30a}
\end{table*}

\begin{table*}[t]
\centering
\footnotesize
\setlength{\tabcolsep}{3pt}
\resizebox{\textwidth}{!}{%
\begin{tabular}{llccccccccccc}
\toprule
Model & Dense strategy & PO-500 & PO-1000 & DR-300 & ADT-300 & PStudio & DR-late-600 & ADT-l-1000 & HOT3D-500 & HOT3D-1000 & PO-2000 & ADT-l-2000 \\
\midrule
\multicolumn{13}{l}{\emph{all points}} \\
UQ & whole clip & $-$.001 & $+$.010 & $+$.000 & $+$.003 & $-$.004 & $-$.001 & -- & $-$.008 & -- & -- & -- \\
UQ & memory windows & $+$.002 & $+$.009 & $-$.006 & $-$.019 & $-$.005 & $-$.004 & $-$.024 & \textbf{$+$.015} & \textbf{$+$.022} & \textbf{$+$.021} & $-$.025 \\
OD & memory windows & $+$.001 & \textbf{$+$.014} & $-$.007 & $-$.027 & $-$.014 & $+$.008 & $-$.100 & $-$.016 & $+$.011 & \textbf{$+$.090} & $-$.040 \\
4RC & whole clip & $-$.002 & -- & $+$.003 & $+$.001 & $+$.001 & $-$.000 & -- & -- & -- & -- & -- \\
4RC & memory windows & $+$.007 & \textbf{$+$.026} & $+$.001 & $-$.002 & $-$.020 & $-$.002 & $-$.003 & $+$.005 & $+$.001 & $+$.006 & $-$.002 \\
P4D & chunk-and-chain & $-$.015 & $-$.052 & \textbf{$+$.028} & $-$.069 & $-$.021 & $-$.006 & -- & $-$.010 & $-$.040 & $-$.240 & -- \\
\multicolumn{13}{l}{\emph{moving points}} \\
UQ & whole clip & $+$.001 & $+$.011 & $+$.002 & $+$.004 & $-$.004 & $+$.000 & -- & $-$.009 & -- & -- & -- \\
UQ & memory windows & $-$.007 & $+$.009 & $-$.000 & $-$.006 & $-$.005 & $+$.004 & $-$.026 & \textbf{$+$.023} & \textbf{$+$.033} & \textbf{$+$.075} & $-$.038 \\
OD & memory windows & $-$.001 & \textbf{$+$.016} & $+$.005 & $-$.003 & $-$.014 & \textbf{$+$.035} & $-$.065 & $-$.013 & \textbf{$+$.017} & \textbf{$+$.133} & $+$.007 \\
4RC & whole clip & $-$.001 & -- & $+$.007 & $+$.000 & $+$.001 & $+$.012 & -- & -- & -- & -- & -- \\
4RC & memory windows & $+$.004 & \textbf{$+$.017} & $+$.003 & $-$.002 & $-$.020 & $+$.003 & $-$.005 & $+$.004 & $-$.000 & $+$.012 & $+$.004 \\
P4D & chunk-and-chain & $-$.003 & $-$.009 & \textbf{$+$.017} & \textbf{$+$.127} & $-$.021 & $-$.009 & -- & $+$.007 & $+$.006 & $-$.075 & -- \\
\bottomrule
\end{tabular}}
\caption{\textbf{Non-inferiority of uniform-$K$ at the 0.012 margin} (T30, post hoc). One-sided 95\% upper bound of the mean APD difference dense strategy $-$ uniform-$K$ (paired bootstrap over sequences, 10k resamples); below 0.012, uniform-$K$ is non-inferior at that margin; bold: not shown. Up to 1000 frames, all points: 42 of 47 comparisons; at 0.01, the margin of the pre-registered P1, 41, and at 0.005, 36. The margin of 0.012 is itself post hoc: it is the gap that the middle-frame-query check found on PO-1000 (\cref{sec:supp:robust}), after which our claim was widened from parity to this margin. Moving points: dynamic points (path $>$ 1\,cm), on HOT3D-Long tracks moving $\geq$10\,cm. With recordings as the unit on HOT3D-Long the bounds differ by at most 0.003 and change no verdicts.}
\label{tab:supp_t30b}
\end{table*}

\begin{table*}[t]
\centering
\footnotesize
\setlength{\tabcolsep}{3pt}
\resizebox{\textwidth}{!}{%
\begin{tabular}{lcccccccc}
\toprule
Strategy & cab\_e\_3rd & dancingroom1\_3rd & dancingroom1\_3rd1 & dancingroom1\_3rd2 & seminar\_g110\_0315\_3rd & seminar\_g110\_0315\_ego1 & seminar\_g110\_0315\_ego2 & mean \\
\midrule
\multicolumn{9}{l}{\emph{APD, all points}} \\
UQ Memory windows & 0.718 & 0.741 & 0.748 & 0.698 & 0.810 & 0.953 & 0.925 & 0.799 \\
UQ Uniform-64 & 0.711 & 0.704 & 0.735 & 0.667 & 0.856 & 0.953 & 0.919 & 0.792 \\
OD Anchor clip (official) & 0.334 & 0.624 & 0.198 & 0.211 & 0.052 & 0.520 & 0.528 & 0.352 \\
OD Memory windows & 0.626 & 0.641 & 0.374 & 0.321 & 0.393 & 0.726 & 0.673 & 0.536 \\
OD Uniform-32 & 0.633 & 0.596 & 0.385 & 0.139 & 0.309 & 0.706 & 0.648 & 0.488 \\
OD Uniform-48$^\dagger$ & 0.550 & 0.624 & 0.463 & 0.230 & 0.476 & 0.739 & 0.687 & 0.538 \\
P4D Chunk-and-chain (official) & 0.439 & 0.431 & 0.385 & 0.193 & 0.000 & 0.379 & 0.421 & 0.321 \\
P4D Uniform-48 & 0.701 & 0.451 & 0.626 & 0.513 & 0.782 & 0.953 & 0.890 & 0.702 \\
4RC Memory windows & 0.700 & 0.563 & 0.576 & 0.622 & 0.777 & 0.970 & 0.921 & 0.733 \\
4RC Uniform-128 & 0.696 & 0.545 & 0.589 & 0.639 & 0.777 & 0.969 & 0.915 & 0.733 \\
\multicolumn{9}{l}{\emph{APD, hard tracks}} \\
UQ Memory windows & 0.720 & 0.775 & 0.778 & 0.674 & 0.820 & 0.714 & 0.877 & 0.765 \\
UQ Uniform-64 & 0.712 & 0.740 & 0.770 & 0.623 & 0.801 & 0.566 & 0.824 & 0.720 \\
OD Anchor clip (official) & 0.363 & 0.698 & 0.210 & 0.210 & 0.007 & 0.453 & 0.635 & 0.368 \\
OD Memory windows & 0.665 & 0.725 & 0.399 & 0.319 & 0.224 & 0.561 & 0.700 & 0.513 \\
OD Uniform-32 & 0.655 & 0.653 & 0.377 & 0.068 & 0.213 & 0.496 & 0.649 & 0.444 \\
P4D Chunk-and-chain (official) & 0.499 & 0.572 & 0.440 & 0.238 & 0.002 & 0.253 & 0.462 & 0.352 \\
\bottomrule
\end{tabular}}
\caption{\textbf{PO-2000 per sequence} (T30). APD of every strategy of \cref{tab:main} on each of the seven sequences, over all points and on the hard tracks of \cref{tab:hard} (--: not run).}
\label{tab:supp_t30c}
\end{table*}

\begin{table*}[t]
\centering
\footnotesize
\setlength{\tabcolsep}{4pt}
\begin{tabular}{l cc cc}
\toprule
 & \multicolumn{2}{c}{UQ memory windows $-$ uniform-64} & \multicolumn{2}{c}{OD memory windows $-$ uniform-32} \\
Set & burst & BI & burst & BI \\
\midrule
PO-1000 & $+$.023 \textbf{[$+$.009, $+$.038]} (10/13) & $+$.085 \textbf{[$+$.046, $+$.125]} (12/13) & $+$.006 [$-$.027, $+$.040] (5/13) & $+$.153 \textbf{[$+$.066, $+$.258]} (12/13) \\
PO-2000 & $+$.050 \textbf{[$+$.019, $+$.096]} (7/7) & $+$.094 \textbf{[$+$.052, $+$.146]} (7/7) & $+$.075 \textbf{[$+$.026, $+$.133]} (6/7) & $+$.236 \textbf{[$+$.092, $+$.385]} (6/7) \\
DR-late-600 & $-$.009 [$-$.020, $+$.001] (10/20) & $+$.027 [$-$.003, $+$.055] (15/19) & $+$.040 \textbf{[$+$.021, $+$.059]} (17/20) & $+$.200 \textbf{[$+$.105, $+$.307]} (17/19) \\
ADT-l-1000 & $-$.019 [$-$.062, $+$.020] (9/17) & $+$.021 [$-$.084, $+$.106] (8/14) & $-$.036 [$-$.075, $+$.003] (5/17) & $+$.018 [$-$.009, $+$.055] (3/14) \\
ADT-l-2000 & $-$.024 [$-$.073, $+$.018] (10/20) & $+$.033 [$-$.010, $+$.076] (12/20) & $-$.026 [$-$.068, $+$.012] (6/20) & $+$.013 [$-$.021, $+$.053] (6/20) \\
HOT3D-500 & $+$.032 \textbf{[$+$.011, $+$.054]} (71/108) & $+$.154 \textbf{[$+$.065, $+$.248]} (36/61) & $+$.002 [$-$.017, $+$.020] (64/108) & $+$.044 \textbf{[$+$.002, $+$.086]} (27/61) \\
HOT3D-1000 & $+$.052 \textbf{[$+$.030, $+$.075]} (26/31) & $+$.168 \textbf{[$+$.108, $+$.236]} (24/31) & $+$.024 \textbf{[$+$.004, $+$.044]} (22/31) & $+$.057 \textbf{[$+$.016, $+$.119]} (17/31) \\
\bottomrule
\end{tabular}
\caption{\textbf{The burst metric on every set} (T30 (d), post hoc outside HOT3D-Long). Mean difference, 95\% paired bootstrap interval over sequences (bold: excludes zero) and sequences on which memory windows score higher; burst APD on burst point-frames (a sequence counts with $\geq$100), BI as \cref{tab:hard}. Values from the runs of \cref{tab:supp_t26}.}
\label{tab:supp_t30d}
\end{table*}

\section{Post-hoc analyses}
\label{sec:supp:posthoc}
The analyses in this section were defined after the test results were known; each definition was written down before
it was computed. They need the predictions of
the earlier test runs, which we regenerated with the logged commands and configurations (\cref{sec:supp:repro}).

\paragraph{Moving points.} \Cref{tab:supp_dyn} repeats every uniform-$K$ comparison on dynamic and on strongly moving
points, with paired intervals (\cref{sec:findings:coverage}).

\begin{figure*}[t]
\centering
\includegraphics[width=\textwidth]{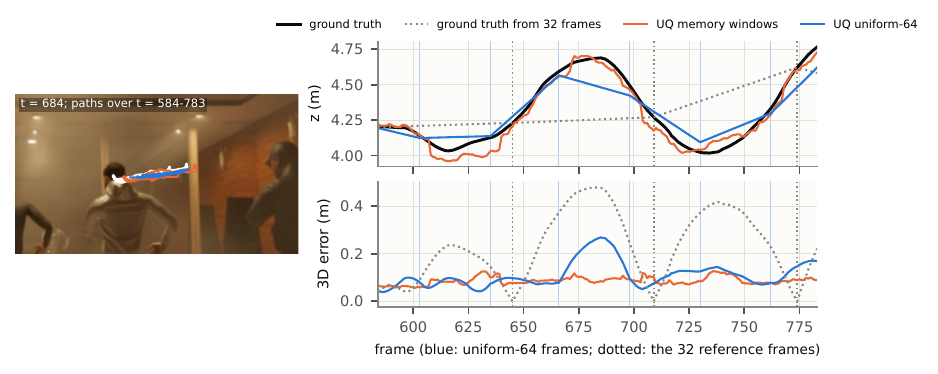}
\caption{\textbf{A hard track} (post hoc illustration). UniQuery4R on PO-2000; the clip with the median per-clip
difference in hard-track APD between memory windows and uniform-64 (dancingroom1\_3rd, $+$0.035; positive on all seven
clips), and in it the hard track with the median ground-truth interpolation error (0.14\,m), over the 200 frames
around that error's maximum. Left: paths projected with the true cameras (white: ground truth; dotted: ground truth
interpolated from the 32 reference frames). Right: the coordinate with the largest range, and the 3D error. Mean 3D
error over the clip: memory windows 0.086\,m, uniform-64 0.106\,m.}
\label{fig:hard_example}
\end{figure*}

\paragraph{Hard-track definitions.} \Cref{tab:supp_hard_defs} compares three definitions of a hard track: the one of
\cref{tab:hard} ($K_\mathrm{ref}{=}32$ for every model), each model's own $K$, and a sliding definition that does not
depend on any frame grid (the distance of the true position from the midpoint of its positions 16 frames before and
after). \Cref{fig:hard_example} shows one hard track (rule in the caption): memory windows follow its motion between
the encoded frames of uniform-64, which can only interpolate it.

\paragraph{Cameras.} \Cref{tab:supp_pose} bounds what an offline sparse strategy can reach when points are scored in
each frame's own camera: even ground-truth cameras, interpolated from $K$ frames, lose accuracy wherever the camera
turns quickly.

\begin{figure*}[t]
\centering
\includegraphics[width=\textwidth]{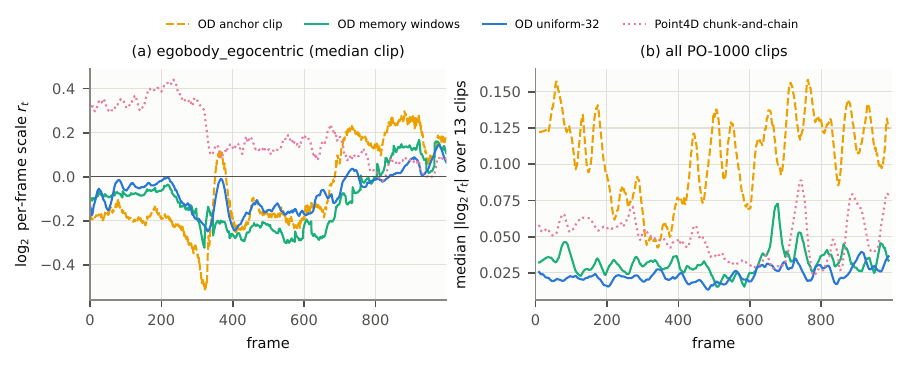}
\caption{\textbf{Per-frame scale after the global scale} (post hoc illustration of \cref{sec:findings:scale}). $r_t$: median over points of
$\lVert\mathbf{X}_\mathrm{gt}\rVert / \lVert\hat{\mathbf{X}}\rVert$ in frame $t$ (frame-0 camera), after the protocol's
single median-norm scale; $\log_2 r_t{=}0$ is consistent with it. It mixes scale and depth errors. (a) PO-1000 clip with
the median APD difference uniform-32 $-$ anchor clip (egobody\_egocentric). (b) Median of $|\log_2 r_t|$ over the 13
PO-1000 clips (21-frame moving average for display); mean over frames: anchor clip 0.106, Point4D chunk-and-chain
0.049, memory windows 0.033, uniform-32 0.024.}
\label{fig:scale_drift}
\end{figure*}

\paragraph{The official OpenD4RT mode, per set.} \Cref{tab:supp_f2} splits the gap between OpenD4RT's anchor-clip mode
and uniform-32 into the parts closed by a per-segment scale oracle, by registering windows to the query frame, and by
a memory of spread keyframes (\cref{sec:findings:scale}). \Cref{fig:scale_drift} shows the inconsistent scale directly: after the single
global scale, the per-frame scale of the anchor-clip predictions departs from that scale about three to four times as
much as that of memory windows or uniform-32.

\paragraph{Temporal smoothing.} Uniform-$K$ has a higher survival than the dense strategies at about the same APD
(\cref{tab:supp_full}), and survival is sensitive to single-frame errors. \Cref{tab:supp_t20} asks whether its
interpolation merely smooths: each dense prediction is sampled at the frames uniform-$K$ encodes and interpolated, or
filtered by a moving average. We predicted that uniform-$K$ stays within 0.012 APD of both variants on every set up to
1000 frames (it does, for all three models) and that sampling closes at least half of the survival gaps of 0.02 or
more in at least half of the cases (it does in 3 of 29; the moving average in 7). Smoothing raises the survival of
UniQuery4R's dense strategies most, but explains only a minority of the gap; uniform-$K$'s survival advantage is not
explained by smoothing alone. At 2000 frames, OpenD4RT's memory windows stay ahead of uniform-32 after smoothing.

\paragraph{Uniform-$K$ tracks with per-frame cameras.} \Cref{tab:supp_t21} maps uniform-$K$'s tracks into each
frame's camera with the cameras the same model's memory windows predict. For UniQuery4R this recovers the 2D accuracy
that interpolated cameras cost (ADT-long-1000: 0.344 vs.\ 0.324 for memory windows and 0.261 for uniform-64; 82\% of the
gap on PO-1000), losing at most 0.009 3D APD (ADT-300). OpenD4RT's memory-window cameras, fitted from its outputs, have larger
rotation errors than its interpolated uniform-32 cameras, and the combination loses 3D accuracy on three of four sets.
Both predictions (half of the 2D gap recovered on ADT-long-1000 and PO-1000 for both models; no 3D loss) therefore
failed, on OpenD4RT.

\paragraph{Interleaved grids.} A fixed-clip model can observe more frames without a longer clip:
\cref{tab:supp_t23} encodes several grids of $K$ frames, each holding frame 0 and frames spread over the whole video,
offset from each other, and merges them after one scale per grid fitted on the frame-0 predictions. On validation data
more grids did not help UniQuery4R (APD 0.672 for one to eight grids), and two grids raised OpenD4RT from 0.435 to
0.451. On the test sets two grids cost OpenD4RT no accuracy on any set (at most $-$0.004), recover its whole 2D gap to
memory windows in each frame's camera on ADT-long-1000 (0.130 vs.\ 0.103 and 0.129) and raise BI by up to 0.12, at
3.3\,s instead of 1.6\,s per clip; but on PO-2000 they stay below memory windows (0.499 vs.\ 0.536), and BI rises by
less than the predicted 0.05 on PO-1000. Two of four predictions held (no loss; 2D gap).

\paragraph{Coverage plus density.} \cref{tab:supp_t24} adds to uniform-$K$'s tracks $\lambda$ times the memory
windows' motion between uniform-$K$'s frames ($\lambda$ chosen on validation data: 0.75 for UniQuery4R, 1 for
OpenD4RT, none for 4RC, where no value helped). For UniQuery4R the fused tracks are at least as accurate as memory
windows on every set and gain up to 0.009 APD and 0.021 hard-track APD over uniform-64 on PointOdyssey, but lose up to
0.009 on ADT-long; for OpenD4RT they lose 0.045--0.063 on ADT-long. BI rises for both models and survival falls,
consistent with the windows' motion carrying both signal and their frame-to-frame noise. Of the three predictions only
the BI gain held; the fused prediction also needs both runs.

\begin{table*}[t]
\centering
\footnotesize
\setlength{\tabcolsep}{3pt}
\resizebox{\textwidth}{!}{%
\begin{tabular}{lllccccccccc}
\toprule
Model & Pair & Points & PO-500 & PO-1000 & PO-2000 & DR-300 & DR-late-600 & ADT-300 & PStudio & ADT-l-1000 & ADT-l-2000 \\
\midrule
UQ & uniform-64 $-$ memory windows & dynamic & $+$0.004 & \textbf{$-$0.011} & \textbf{$-$0.045} & \textbf{$+$0.014} & \textbf{$+$0.010} & \textbf{$+$0.030} & \textbf{$+$0.009} & \textbf{$+$0.040} & \textbf{$+$0.043} \\
UQ & uniform-64 $-$ memory windows & moving $\geq$ 10\,cm & $+$0.004 & \textbf{$-$0.011} & \textbf{$-$0.045} & \textbf{$+$0.016} & \textbf{$+$0.012} & $+$0.019 & \textbf{$+$0.010} & $+$0.001 & $-$0.025 \\
UQ & uniform-64 $-$ memory windows & dynamic, 0.05\,m & $-$0.003 & $-$0.011 & \textbf{$-$0.056} & \textbf{$+$0.026} & $+$0.015 & $+$0.018 & \textbf{$+$0.027} & $+$0.035 & \textbf{$+$0.033} \\
\midrule
UQ & uniform-64 $-$ whole clip & dynamic & \textbf{$+$0.007} & $+$0.001 & -- & $-$0.000 & $-$0.001 & $+$0.001 & \textbf{$+$0.005} & -- & -- \\
UQ & uniform-64 $-$ whole clip & moving $\geq$ 10\,cm & \textbf{$+$0.007} & $+$0.001 & -- & $-$0.000 & $-$0.000 & $+$0.001 & \textbf{$+$0.005} & -- & -- \\
UQ & uniform-64 $-$ whole clip & dynamic, 0.05\,m & $+$0.001 & $-$0.000 & -- & \textbf{$+$0.005} & $-$0.001 & $-$0.001 & \textbf{$+$0.006} & -- & -- \\
\midrule
OD & uniform-32 $-$ memory windows & dynamic & $+$0.007 & $+$0.004 & \textbf{$-$0.069} & $+$0.008 & $-$0.003 & $+$0.017 & \textbf{$+$0.020} & \textbf{$+$0.083} & $+$0.016 \\
OD & uniform-32 $-$ memory windows & moving $\geq$ 10\,cm & $+$0.007 & $+$0.004 & \textbf{$-$0.069} & $+$0.007 & $-$0.001 & $+$0.005 & \textbf{$+$0.020} & $+$0.028 & $+$0.001 \\
OD & uniform-32 $-$ memory windows & dynamic, 0.05\,m & $-$0.003 & $-$0.006 & \textbf{$-$0.012} & $+$0.013 & \textbf{$-$0.019} & $-$0.004 & \textbf{$+$0.013} & $+$0.025 & $+$0.024 \\
\midrule
OD & uniform-32 $-$ anchor clip & dynamic & \textbf{$+$0.151} & \textbf{$+$0.152} & $+$0.077 & \textbf{$+$0.034} & \textbf{$+$0.034} & \textbf{$+$0.125} & \textbf{$+$0.048} & \textbf{$+$0.241} & \textbf{$+$0.104} \\
OD & uniform-32 $-$ anchor clip & moving $\geq$ 10\,cm & \textbf{$+$0.151} & \textbf{$+$0.152} & $+$0.077 & \textbf{$+$0.033} & \textbf{$+$0.036} & \textbf{$+$0.108} & \textbf{$+$0.049} & $+$0.074 & $+$0.020 \\
OD & uniform-32 $-$ anchor clip & dynamic, 0.05\,m & $+$0.002 & $+$0.000 & $-$0.006 & \textbf{$+$0.035} & $+$0.015 & \textbf{$+$0.056} & \textbf{$+$0.026} & $+$0.038 & $+$0.037 \\
\midrule
P4D & uniform-48 $-$ chunk-and-chain & dynamic & $+$0.020 & \textbf{$+$0.097} & \textbf{$+$0.223} & $-$0.005$^\ddagger$ & $+$0.034 & $-$0.039 & \textbf{$+$0.030} & -- & -- \\
P4D & uniform-48 $-$ chunk-and-chain & moving $\geq$ 10\,cm & $+$0.020 & \textbf{$+$0.097} & \textbf{$+$0.223} & $-$0.007$^\ddagger$ & $+$0.038 & $-$0.077 & \textbf{$+$0.029} & -- & -- \\
P4D & uniform-48 $-$ chunk-and-chain & dynamic, 0.05\,m & $+$0.015 & \textbf{$+$0.016} & $+$0.011 & $-$0.005$^\ddagger$ & $+$0.015 & \textbf{$+$0.107} & $+$0.005 & -- & -- \\
\bottomrule
\end{tabular}}
\caption{\textbf{Uniform-$K$ vs.\ dense strategies on moving points} (post hoc). Mean per-sequence APD difference (standard thresholds unless stated), paired bootstrap over sequences (10k resamples); bold: 95\% interval excludes 0. Dynamic: ground-truth path $>$ 1\,cm; moving: maximum displacement from the frame-0 position $\geq$ 10\,cm; a sequence counts with $\geq$ 20 such tracks. On PointOdyssey every dynamic track also moves $\geq$ 10\,cm. $^\ddagger$Regenerated predictions outside the reproduction tolerance (Point4D chunk-and-chain on DR-300, APD $+$0.0024 vs.\ the logged run).}
\label{tab:supp_dyn}
\end{table*}

\begin{table*}[t]
\centering
\footnotesize
\setlength{\tabcolsep}{3pt}
\resizebox{\textwidth}{!}{%
\begin{tabular}{lllccccccccc}
\toprule
Model & Pair & Hard tracks & PO-500 & PO-1000 & PO-2000 & DR-300 & DR-late-600 & ADT-300 & PStudio & ADT-l-1000 & ADT-l-2000 \\
\midrule
UQ & uniform-64 $-$ memory windows & sliding, 2\,cm & $+$0.004 & \textbf{$-$0.012} & \textbf{$-$0.045} & \textbf{$+$0.018} & \textbf{$+$0.014} & $+$0.013 & \textbf{$+$0.010} & \textbf{$-$0.014} & -- \\
UQ & uniform-64 $-$ memory windows & sliding, 5\,cm & $+$0.003 & \textbf{$-$0.013} & \textbf{$-$0.044} & \textbf{$+$0.017} & $+$0.011 & $+$0.010 & \textbf{$+$0.010} & -- & -- \\
UQ & uniform-64 $-$ memory windows & $K_\mathrm{ref}{=}64$ & $-$0.005 & \textbf{$-$0.021} & \textbf{$-$0.051} & -- & -- & -- & -- & -- & -- \\
UQ & uniform-64 $-$ memory windows & $K_\mathrm{ref}{=}32$ & $+$0.001 & $-$0.011 & \textbf{$-$0.046} & -- & $+$0.018 & -- & -- & -- & -- \\
\midrule
UQ & uniform-64 $-$ whole clip & sliding, 2\,cm & \textbf{$+$0.007} & $-$0.001 & -- & $-$0.000 & $-$0.001 & $+$0.001 & \textbf{$+$0.005} & -- & -- \\
UQ & uniform-64 $-$ whole clip & sliding, 5\,cm & $+$0.004 & $-$0.005 & -- & $-$0.000 & $-$0.001 & $-$0.003 & \textbf{$+$0.005} & -- & -- \\
UQ & uniform-64 $-$ whole clip & $K_\mathrm{ref}{=}64$ & $-$0.004 & \textbf{$-$0.018} & -- & -- & -- & -- & -- & -- & -- \\
UQ & uniform-64 $-$ whole clip & $K_\mathrm{ref}{=}32$ & $+$0.006 & \textbf{$-$0.014} & -- & -- & $+$0.000 & -- & -- & -- & -- \\
\midrule
OD & uniform-32 $-$ memory windows & sliding, 2\,cm & $+$0.007 & $+$0.007 & \textbf{$-$0.069} & $+$0.003 & $+$0.000 & $+$0.004 & \textbf{$+$0.018} & $+$0.039 & -- \\
OD & uniform-32 $-$ memory windows & sliding, 5\,cm & $-$0.006 & $+$0.011 & \textbf{$-$0.069} & $+$0.004 & $-$0.009 & $-$0.002 & \textbf{$+$0.018} & -- & -- \\
OD & uniform-32 $-$ memory windows & $K_\mathrm{ref}{=}32$ & $-$0.021 & $-$0.005 & \textbf{$-$0.069} & -- & \textbf{$-$0.036} & -- & -- & -- & -- \\
\midrule
OD & uniform-32 $-$ anchor clip & sliding, 2\,cm & \textbf{$+$0.151} & \textbf{$+$0.155} & $+$0.077 & \textbf{$+$0.023} & \textbf{$+$0.038} & \textbf{$+$0.108} & \textbf{$+$0.049} & $+$0.103 & -- \\
OD & uniform-32 $-$ anchor clip & sliding, 5\,cm & \textbf{$+$0.113} & \textbf{$+$0.158} & $+$0.075 & \textbf{$+$0.026} & \textbf{$+$0.029} & \textbf{$+$0.098} & \textbf{$+$0.049} & -- & -- \\
OD & uniform-32 $-$ anchor clip & $K_\mathrm{ref}{=}32$ & \textbf{$+$0.084} & \textbf{$+$0.131} & $+$0.076 & -- & $-$0.006 & -- & -- & -- & -- \\
\midrule
P4D & uniform-48 $-$ chunk-and-chain & sliding, 2\,cm & $+$0.021 & \textbf{$+$0.099} & \textbf{$+$0.223} & $-$0.011$^\ddagger$ & $+$0.041 & $-$0.104 & \textbf{$+$0.029} & -- & -- \\
P4D & uniform-48 $-$ chunk-and-chain & sliding, 5\,cm & $+$0.019 & \textbf{$+$0.099} & \textbf{$+$0.220} & $+$0.018$^\ddagger$ & $+$0.040 & \textbf{$-$0.189} & \textbf{$+$0.029} & -- & -- \\
P4D & uniform-48 $-$ chunk-and-chain & $K_\mathrm{ref}{=}48$ & $+$0.012 & $+$0.067 & \textbf{$+$0.217} & --$^\ddagger$ & -- & -- & -- & -- & -- \\
P4D & uniform-48 $-$ chunk-and-chain & $K_\mathrm{ref}{=}32$ & $+$0.012 & $+$0.062 & \textbf{$+$0.222} & --$^\ddagger$ & $+$0.046 & -- & -- & -- & -- \\
\bottomrule
\end{tabular}}
\caption{\textbf{Hard-track APD under three definitions} (post hoc). Mean per-sequence difference uniform-$K$ $-$ dense strategy (standard thresholds); bold: 95\% interval excludes 0; --: fewer qualifying sequences than the inclusion rule (5; PO-2000: 3; a sequence qualifies with $\geq$ 20 hard tracks). Sliding: the mean over frames $t$ of $\lVert x(t) - \frac{1}{2}(x(t{-}16) + x(t{+}16))\rVert$ of the ground truth exceeds 2 or 5\,cm (independent of the encoded frames). $K_\mathrm{ref}$: ground-truth linear interpolation from $K_\mathrm{ref}$ evenly spaced frames misses by $\geq$ 5\,cm on average (\cref{tab:hard} uses $K_\mathrm{ref}{=}32$ for every model). $^\ddagger$Regenerated predictions outside the reproduction tolerance (Point4D chunk-and-chain on DR-300, APD $+$0.0024 vs.\ the logged run).}
\label{tab:supp_hard_defs}
\end{table*}

\begin{table}[t]
\centering
\footnotesize
\setlength{\tabcolsep}{2.5pt}
\resizebox{\columnwidth}{!}{%
\begin{tabular}{lcccccc}
\toprule
Set & $K{=}16$ & $K{=}32$ & $K{=}64$ & $K{=}128$ & $^\circ$/frame & $>$1$^\circ$ \\
\midrule
PO-500 & 0.79 / 0.80 & 0.85 / 0.86 & 0.89 / 0.89 & 0.95 / 0.94 & 0.22 / 2.29 & 10\% \\
PO-1000 & 0.56 / 0.66 & 0.76 / 0.78 & 0.85 / 0.84 & 0.90 / 0.89 & 0.16 / 1.73 & 10\% \\
PO-2000 & 0.32 / 0.40 & 0.47 / 0.56 & 0.68 / 0.69 & 0.77 / 0.77 & 0.29 / 2.32 & 16\% \\
DR-300 & 1.00 / 1.00 & 1.00 / 1.00 & 1.00 / 1.00 & 1.00 / 1.00 & 0.04 / 0.11 & 0\% \\
DR-late-600 & 0.96 / 0.97 & 1.00 / 0.99 & 1.00 / 1.00 & 1.00 / 1.00 & 0.05 / 0.14 & 0\% \\
ADT-300 & 0.61 / 0.43 & 0.85 / 0.64 & 0.98 / 0.84 & 1.00 / 0.95 & 0.73 / 2.73 & 35\% \\
PStudio & \multicolumn{4}{c}{static camera} & 0.00 / 0.00 & 0\% \\
ADT-l-1000 & 0.17 / 0.16 & 0.32 / 0.27 & 0.54 / 0.44 & 0.77 / 0.63 & 0.61 / 2.79 & 31\% \\
ADT-l-2000 & 0.10 / 0.10 & 0.20 / 0.17 & 0.34 / 0.28 & 0.56 / 0.44 & 0.55 / 2.65 & 28\% \\
\bottomrule
\end{tabular}}
\caption{\textbf{Per-frame camera evaluation needs camera poses at every frame} (no model; post hoc). The ground-truth camera is kept at $K$ evenly spaced frames and interpolated in between (rotation slerp, camera centre linear); true tracks mapped into each frame's camera with it. Entries: 3D APD at 0.05\,m in each frame's camera / 2D $<\delta_\mathrm{avg}$ (1--16\,px at 256-pixel width). Camera angular speed: median / 95th percentile, and share of frames above 1$^\circ$/frame.}
\label{tab:supp_pose}
\end{table}

\begin{table*}[t]
\centering
\footnotesize
\begin{tabular}{l ccccc ccc}
\toprule
 & \multicolumn{5}{c}{APD$\uparrow$} & \multicolumn{3}{c}{share of the gap anchor $\to$ uniform-32} \\
Set & anchor clip & + seg.\ scale oracle & windows, no mem. & memory windows & uniform-32 & scale oracle & scale reg. & memory \\
\midrule
PO-500 & 0.370 & 0.432 & 0.420 & 0.520 & 0.535 & 38\% & 31\% & 60\% \\
PO-1000 & 0.324 & 0.387 & 0.374 & 0.483 & 0.495 & 37\% & 29\% & 64\% \\
DR-300 & 0.714 & 0.733 & 0.736 & 0.747 & 0.759 & 42\% & 49\% & 23\% \\
ADT-300 & 0.348 & 0.485 & 0.441 & 0.530 & 0.580 & 59\% & 40\% & 38\% \\
PStudio-150 & 0.754 & 0.789 & 0.758 & 0.783 & 0.803 & 73\% & 8\% & 51\% \\
\bottomrule
\end{tabular}
\caption{\textbf{Where OpenD4RT's long-video gap comes from, per set} (post hoc). Seg.\ scale oracle: the anchor-clip output with each 23-frame segment rescaled to the ground truth. Windows, no mem.: our windows with frame 0 as the anchor and no memory keyframes (T01b). Shares: oracle $-$ anchor, no-memory windows $-$ anchor, memory windows $-$ no-memory windows, each over uniform-32 $-$ anchor.}
\label{tab:supp_f2}
\end{table*}

\begin{table*}[t]
\centering
\footnotesize
\setlength{\tabcolsep}{3pt}
\resizebox{\textwidth}{!}{%
\begin{tabular}{lccccccccc}
\toprule
(a) APD difference & PO-500 & PO-1000 & PO-2000 & DR-300 & DR-late-600 & ADT-300 & PStudio & ADT-l-1000 & ADT-l-2000 \\
\midrule
UQ uniform-64 $-$ whole clip, sampled + interp. & \textbf{$+$0.006} & \textbf{$+$0.033} & -- & $+$0.001 & \textbf{$+$0.005} & $+$0.002 & \textbf{$+$0.005} & -- & -- \\
UQ uniform-64 $-$ whole clip, moving average & $+$0.003 & $+$0.027 & -- & $+$0.001 & \textbf{$+$0.004} & $+$0.003 & \textbf{$+$0.004} & -- & -- \\
UQ uniform-64 $-$ memory windows, sampled + interp. & $+$0.009 & $+$0.005 & $+$0.002 & \textbf{$+$0.011} & \textbf{$+$0.012} & \textbf{$+$0.030} & \textbf{$+$0.008} & \textbf{$+$0.026} & \textbf{$+$0.029} \\
UQ uniform-64 $-$ memory windows, moving average & $+$0.007 & $-$0.001 & $-$0.007 & \textbf{$+$0.011} & \textbf{$+$0.011} & \textbf{$+$0.031} & \textbf{$+$0.008} & \textbf{$+$0.024} & \textbf{$+$0.025} \\
OD uniform-32 $-$ memory windows, sampled + interp. & $+$0.016 & $+$0.022 & $-$0.039 & \textbf{$+$0.012} & $+$0.002 & \textbf{$+$0.047} & \textbf{$+$0.018} & \textbf{$+$0.113} & \textbf{$+$0.063} \\
OD uniform-32 $-$ memory windows, moving average & $+$0.014 & $+$0.011 & \textbf{$-$0.051} & \textbf{$+$0.012} & $+$0.000 & \textbf{$+$0.049} & \textbf{$+$0.018} & \textbf{$+$0.114} & $+$0.050 \\
4RC uniform-128 $-$ whole clip, sampled + interp. & \textbf{$+$0.008} & -- & -- & \textbf{$-$0.001} & $+$0.002 & $+$0.000 & $-$0.001 & -- & -- \\
4RC uniform-128 $-$ whole clip, moving average & \textbf{$+$0.007} & -- & -- & \textbf{$-$0.002} & $+$0.001 & $+$0.000 & $-$0.000 & -- & -- \\
4RC uniform-128 $-$ memory windows, sampled + interp. & $+$0.006 & $-$0.003 & $+$0.001 & $+$0.002 & \textbf{$+$0.007} & \textbf{$+$0.006} & \textbf{$+$0.027} & \textbf{$+$0.007} & \textbf{$+$0.007} \\
4RC uniform-128 $-$ memory windows, moving average & $+$0.006 & $-$0.005 & $+$0.000 & $+$0.002 & \textbf{$+$0.007} & \textbf{$+$0.006} & \textbf{$+$0.027} & \textbf{$+$0.007} & \textbf{$+$0.007} \\
\midrule
(b) Survival & PO-500 & PO-1000 & PO-2000 & DR-300 & DR-late-600 & ADT-300 & PStudio & ADT-l-1000 & ADT-l-2000 \\
\midrule
UQ uniform-64 & 0.570 & 0.510 & 0.600 & 0.791 & 0.773 & 0.676 & 0.754 & 0.655 & 0.613 \\
UQ memory windows & 0.519 & 0.457 & 0.512 & 0.736 & 0.702 & 0.609 & 0.728 & 0.534 & 0.460 \\
UQ memory windows, sampled + interp. & 0.539 & 0.478 & 0.563 & 0.740 & 0.708 & 0.619 & 0.731 & 0.582 & 0.533 \\
UQ memory windows, moving average & 0.543 & 0.494 & 0.597 & 0.741 & 0.710 & 0.622 & 0.733 & 0.600 & 0.557 \\
\midrule
OD uniform-32 & 0.432 & 0.370 & 0.374 & 0.719 & 0.672 & 0.552 & 0.712 & 0.588 & 0.459 \\
OD memory windows & 0.357 & 0.298 & 0.312 & 0.649 & 0.599 & 0.426 & 0.667 & 0.298 & 0.217 \\
OD memory windows, sampled + interp. & 0.362 & 0.301 & 0.326 & 0.655 & 0.605 & 0.432 & 0.676 & 0.326 & 0.259 \\
OD memory windows, moving average & 0.369 & 0.315 & 0.359 & 0.656 & 0.610 & 0.432 & 0.675 & 0.333 & 0.281 \\
\midrule
4RC uniform-128 & 0.538 & 0.522 & 0.631 & 0.733 & 0.732 & 0.641 & 0.612 & 0.810 & 0.788 \\
4RC memory windows & 0.507 & 0.495 & 0.596 & 0.704 & 0.694 & 0.590 & 0.555 & 0.687 & 0.663 \\
4RC memory windows, sampled + interp. & 0.509 & 0.499 & 0.599 & 0.704 & 0.696 & 0.590 & 0.556 & 0.687 & 0.663 \\
4RC memory windows, moving average & 0.510 & 0.502 & 0.603 & 0.705 & 0.696 & 0.590 & 0.555 & 0.687 & 0.663 \\
\bottomrule
\end{tabular}}
\caption{\textbf{Uniform-$K$ and temporal smoothing} (T20, pre-registered before it was run; post hoc with respect to the test data). Each dense prediction is sampled at the frames uniform-$K$ of the same model encodes and linearly interpolated, or filtered by a centred moving average as wide as their spacing. (a) Mean per-sequence APD difference, paired bootstrap (10k resamples); bold: 95\% interval excludes 0; --: strategy not run (out of memory). (b) Survival. Sampling closes at least half of a survival gap $\geq$ 0.02 in 3 of 29 cases.}
\label{tab:supp_t20}
\end{table*}

\begin{table*}[t]
\centering
\footnotesize
\setlength{\tabcolsep}{3pt}
\resizebox{\textwidth}{!}{%
\begin{tabular}{l l cc ccc c}
\toprule
 & & \multicolumn{2}{c}{uniform / windows / hybrid} & hybrid $-$ windows & \multicolumn{2}{c}{hybrid $-$ uniform} & rotation error ($^\circ$) \\
Set & Model & 2D $<\delta_\mathrm{avg}$ & 3D APD & 2D & 2D & 3D APD & uniform / windows \\
\midrule
ADT-300 & UQ & 0.326 / 0.334 / 0.331 & 0.747 / 0.724 / 0.738 & $-$0.003 [$-$0.020, $+$0.014] & $+$0.005 [$-$0.002, $+$0.012] & $-$0.009 [$-$0.018, $-$0.001] & 1.1 / 1.1 \\
 & OD & 0.193 / 0.202 / 0.179 & 0.541 / 0.477 / 0.504 & $-$0.023 [$-$0.050, $+$0.001] & $-$0.015 [$-$0.028, $-$0.003] & $-$0.037 [$-$0.062, $-$0.013] & 5.9 / 11.9 \\
\midrule
ADT-long-1000 & UQ & 0.261 / 0.324 / 0.344 & 0.728 / 0.751 / 0.775 & $+$0.020 [$+$0.008, $+$0.033] & $+$0.083 [$+$0.059, $+$0.107] & $+$0.047 [$+$0.028, $+$0.068] & 2.3 / 0.9 \\
 & OD & 0.103 / 0.129 / 0.136 & 0.388 / 0.333 / 0.353 & $+$0.007 [$-$0.005, $+$0.019] & $+$0.032 [$+$0.016, $+$0.049] & $-$0.035 [$-$0.092, $+$0.018] & 22.4 / 27.1 \\
\midrule
PO-1000 & UQ & 0.407 / 0.516 / 0.496 & 0.646 / 0.687 / 0.679 & $-$0.019 [$-$0.029, $-$0.009] & $+$0.089 [$-$0.000, $+$0.205] & $+$0.034 [$-$0.005, $+$0.087] & 1.1 / 0.5 \\
 & OD & 0.204 / 0.254 / 0.198 & 0.411 / 0.429 / 0.395 & $-$0.055 [$-$0.086, $-$0.030] & $-$0.005 [$-$0.039, $+$0.033] & $-$0.016 [$-$0.063, $+$0.043] & 4.8 / 7.3 \\
\midrule
DR-late-600 & UQ & 0.783 / 0.780 / 0.782 & 0.836 / 0.822 / 0.836 & $+$0.002 [$-$0.002, $+$0.005] & $-$0.001 [$-$0.003, $-$0.000] & $+$0.000 [$-$0.000, $+$0.000] & 0.1 / 0.1 \\
 & OD & 0.640 / 0.674 / 0.635 & 0.729 / 0.730 / 0.729 & $-$0.039 [$-$0.052, $-$0.027] & $-$0.005 [$-$0.015, $+$0.003] & $-$0.000 [$-$0.002, $+$0.001] & 0.6 / 0.6 \\
\bottomrule
\end{tabular}}
\caption{\textbf{Uniform-$K$ tracks with per-frame cameras of memory windows} (T21, pre-registered before it was run; post hoc with respect to the test data). Hybrid: the uniform-$K$ tracks (UQ $K{=}64$, OD $K{=}32$) mapped into each frame's camera with the camera that the same model's memory windows predict, after one scale between the two runs fitted on the predictions only; scored as \cref{tab:supp_t14}. Paired bootstrap 95\% CI (10k resamples).}
\label{tab:supp_t21}
\end{table*}

\begin{table*}[t]
\centering
\footnotesize
\setlength{\tabcolsep}{3pt}
\resizebox{\textwidth}{!}{%
\begin{tabular}{lccccccccc}
\toprule
OpenD4RT & PO-500 & PO-1000 & PO-2000 & DR-300 & DR-late-600 & ADT-300 & PStudio & ADT-l-1000 & ADT-l-2000 \\
\midrule
APD uniform-32 & 0.535 & 0.495 & 0.488 & 0.759 & 0.729 & 0.580 & 0.802 & 0.621 & 0.495 \\
APD interleaved 2$\times$32 & 0.538 & 0.502 & 0.499 & 0.761 & 0.728 & 0.582 & 0.803 & 0.631 & 0.491 \\
APD memory windows & 0.520 & 0.483 & 0.536 & 0.747 & 0.729 & 0.530 & 0.783 & 0.491 & 0.415 \\
\midrule
interleaved $-$ uniform, APD & $+$0.003 & $+$0.007 & $+$0.011 & $+$0.002 & $-$0.002 & $+$0.001 & $+$0.001 & $+$0.010 & $-$0.004 \\
interleaved $-$ windows, APD & \textbf{$+$0.018} & $+$0.019 & \textbf{$-$0.037} & \textbf{$+$0.014} & $-$0.001 & \textbf{$+$0.051} & \textbf{$+$0.020} & \textbf{$+$0.139} & \textbf{$+$0.076} \\
interleaved $-$ uniform, hard-track APD & $+$0.007 & $+$0.007 & $+$0.015 & -- & \textbf{$+$0.020} & -- & -- & -- & \textbf{$-$0.006} \\
interleaved $-$ uniform, BI & \textbf{$+$0.028} & \textbf{$+$0.041} & \textbf{$+$0.120} & \textbf{$+$0.107} & \textbf{$+$0.123} & -- & $-$0.013 & $-$0.002 & $-$0.002 \\
interleaved $-$ windows, BI & \textbf{$-$0.096} & \textbf{$-$0.112} & \textbf{$-$0.116} & \textbf{$-$0.153} & \textbf{$-$0.077} & -- & $+$0.007 & $-$0.020 & $-$0.015 \\
survival uniform / interleaved & 0.43 / 0.42 & 0.37 / 0.36 & 0.37 / 0.36 & 0.72 / 0.71 & 0.67 / 0.66 & 0.55 / 0.54 & 0.71 / 0.71 & 0.59 / 0.54 & 0.46 / 0.38 \\
s per clip uniform / interleaved / windows & 1.6 / 3.4 / 19 & 1.6 / 3.3 / 40 & 1.6 / 3.3 / 80 & 1.7 / 3.4 / 11 & 1.6 / 3.4 / 23 & 0.9 / 1.9 / 7 & 0.6 / 1.3 / 2 & 1.6 / 3.3 / 34 & 1.6 / 3.2 / 68 \\
\midrule
each frame's camera, 2D $\delta_\mathrm{avg}$ uni. / interl. / win. & -- & 0.20 / 0.22 / 0.25 & -- & -- & 0.64 / 0.65 / 0.67 & 0.19 / 0.20 / 0.20 & -- & 0.10 / 0.13 / 0.13 & -- \\
rotation error ($^\circ$) uni. / interl. / win. & -- & 4.8 / 4.4 / 7.3 & -- & -- & 0.6 / 0.6 / 0.6 & 5.9 / 5.7 / 11.9 & -- & 22.4 / 20.3 / 27.1 & -- \\
\bottomrule
\end{tabular}}
\caption{\textbf{Interleaved uniform grids} (T23, pre-registered before it was run; post hoc with respect to the test data). 2 grids of 32 frames, each holding frame 0 and frames spread over the whole video, offset from each other; one encoding per grid, merged after one scale per grid fitted on the frame-0 predictions. The number of grids was chosen on validation data (1 for UniQuery4R, which therefore has no test run). Differences: mean per sequence, paired bootstrap (10k resamples); bold: 95\% interval excludes 0; --: not evaluable. Hard tracks and BI as \cref{tab:hard}; time on a 24\,GB GPU. Last two rows: the four sets of \cref{tab:supp_t14}.}
\label{tab:supp_t23}
\end{table*}

\begin{table*}[t]
\centering
\footnotesize
\setlength{\tabcolsep}{3pt}
\resizebox{\textwidth}{!}{%
\begin{tabular}{lccccccccc}
\toprule
& PO-500 & PO-1000 & PO-2000 & DR-300 & DR-late-600 & ADT-300 & PStudio & ADT-l-1000 & ADT-l-2000 \\
\midrule
\multicolumn{10}{l}{\emph{UniQuery4R, uniform-64 + 0.75 $\times$ windows residual}} \\
fused $-$ uniform, APD & \textbf{$+$0.001} & \textbf{$+$0.005} & \textbf{$+$0.009} & $-$0.000 & $+$0.000 & \textbf{$-$0.002} & \textbf{$-$0.000} & \textbf{$-$0.006} & \textbf{$-$0.009} \\
fused $-$ windows, APD & $+$0.008 & $+$0.002 & $+$0.002 & \textbf{$+$0.011} & \textbf{$+$0.012} & \textbf{$+$0.030} & \textbf{$+$0.008} & \textbf{$+$0.024} & \textbf{$+$0.027} \\
fused $-$ uniform, hard-track APD & $+$0.002 & \textbf{$+$0.012} & \textbf{$+$0.021} & -- & \textbf{$+$0.003} & -- & -- & -- & \textbf{$-$0.013} \\
fused $-$ uniform, BI & \textbf{$+$0.036} & \textbf{$+$0.058} & \textbf{$+$0.074} & \textbf{$+$0.016} & \textbf{$+$0.015} & -- & $-$0.009 & $-$0.002 & $-$0.000 \\
survival uniform / fused & 0.57 / 0.54 & 0.51 / 0.48 & 0.60 / 0.54 & 0.79 / 0.77 & 0.77 / 0.75 & 0.68 / 0.65 & 0.75 / 0.75 & 0.65 / 0.58 & 0.61 / 0.51 \\
\midrule
\multicolumn{10}{l}{\emph{OpenD4RT, uniform-32 + 1 $\times$ windows residual}} \\
fused $-$ uniform, APD & $-$0.002 & $+$0.000 & $-$0.009 & $-$0.001 & $+$0.001 & $-$0.003 & \textbf{$-$0.002} & \textbf{$-$0.045} & \textbf{$-$0.063} \\
fused $-$ windows, APD & $+$0.014 & $+$0.012 & \textbf{$-$0.057} & \textbf{$+$0.012} & $+$0.001 & \textbf{$+$0.048} & \textbf{$+$0.018} & \textbf{$+$0.085} & $+$0.017 \\
fused $-$ uniform, hard-track APD & $+$0.001 & $+$0.005 & $-$0.004 & -- & \textbf{$+$0.016} & -- & -- & -- & $-$0.003 \\
fused $-$ uniform, BI & \textbf{$+$0.091} & \textbf{$+$0.083} & \textbf{$+$0.130} & \textbf{$+$0.196} & \textbf{$+$0.181} & -- & $-$0.003 & $+$0.003 & $+$0.011 \\
survival uniform / fused & 0.43 / 0.38 & 0.37 / 0.31 & 0.37 / 0.28 & 0.72 / 0.68 & 0.67 / 0.62 & 0.55 / 0.47 & 0.71 / 0.69 & 0.59 / 0.36 & 0.46 / 0.23 \\
\bottomrule
\end{tabular}}
\caption{\textbf{Coverage plus density} (T24, pre-registered before it was run; post hoc with respect to the test data). Fused: uniform-$K$ tracks plus $\lambda$ times the memory windows' motion between uniform-$K$'s frames (the windows' tracks minus their own interpolation from those frames, after one scale fitted on the predictions). $\lambda$ was chosen on validation data; for 4RC no $\lambda$ raised hard-track APD on validation, so it has no test run. The fused prediction needs both runs. Differences as \cref{tab:supp_t23}.}
\label{tab:supp_t24}
\end{table*}

\section{Robustness checks}
\label{sec:supp:robust}
The four checks below were added after the main results, each with a prediction written down before it was run.

\paragraph{Interpolation difficulty.} \Cref{tab:supp_difficulty} groups the tracks of each set by the mean error of
ground-truth linear interpolation from the $K$ frames of the model's uniform-$K$ strategy. Prediction: on the hardest
tracks ($\geq$20\,cm) memory windows beat uniform-$K$ for both models on PO-1000 and PO-2000, and on the easiest
($<$1\,cm) uniform-$K$ is not below memory windows by more than 0.01. The first part holds in all four cases. The
second holds in 13 of 14 model--set pairs and fails for OpenD4RT on PO-2000 ($-$0.025), where uniform-32 also trails in
the two middle groups; on that set its deficit is not confined to tracks that interpolate badly. The short real sets
have almost no tracks that interpolation misses by more than 1\,cm.

\begin{table*}[t]
\centering
\footnotesize
\setlength{\tabcolsep}{4pt}
\begin{tabular}{ll cccc}
\toprule
Set & Model & $<$1\,cm & 1--5\,cm & 5--20\,cm & $\geq$20\,cm \\
\midrule
PO-500 & UQ & 0.800 / 0.790 (8277) & 0.610 / 0.606 (3858) & 0.456 / 0.453 (1177) & -- \\
 & OD & 0.595 / 0.564 (5489) & 0.677 / 0.653 (3830) & 0.325 / 0.340 (3851) & 0.077 / 0.120 (142) \\
PO-1000 & UQ & 0.789 / 0.784 (5551) & 0.768 / 0.764 (4004) & 0.494 / 0.516 (3718) & 0.184 / 0.204 (39) \\
 & OD & 0.561 / 0.536 (5466) & 0.659 / 0.640 (1852) & 0.496 / 0.483 (3852) & 0.182 / 0.211 (2142) \\
PO-2000 & UQ & 0.848 / 0.838 (3897) & 0.764 / 0.781 (823) & 0.747 / 0.777 (2212) & 0.390 / 0.421 (236) \\
 & OD & 0.510 / 0.535 (3897) & 0.436 / 0.494 (16) & 0.522 / 0.586 (2713) & 0.161 / 0.298 (542) \\
DR-300 & UQ & 0.839 / 0.827 (20407) & 0.651 / 0.652 (73) & -- & -- \\
 & OD & 0.760 / 0.745 (17663) & 0.758 / 0.760 (2813) & 0.315 / 0.387 (4) & -- \\
ADT-300 & UQ & 0.737 / 0.704 (22186) & 0.000 / 0.000 (1) & -- & -- \\
 & OD & 0.527 / 0.506 (21724) & 0.113 / 0.066 (462) & 0.018 / 0.020 (1) & -- \\
PStudio-150 & UQ & 0.874 / 0.863 (28470) & 0.638 / 0.585 (2) & -- & -- \\
 & OD & 0.838 / 0.821 (27467) & 0.639 / 0.604 (1005) & -- & -- \\
DR-late-600$^\star$ & UQ & 0.845 / 0.833 (18193) & 0.757 / 0.748 (2178) & 0.079 / 0.086 (109) & -- \\
 & OD & 0.733 / 0.730 (15648) & 0.763 / 0.764 (3734) & 0.557 / 0.595 (1098) & -- \\
\bottomrule
\end{tabular}
\caption{\textbf{APD by interpolation difficulty}: uniform-$K$ / memory windows (number of tracks). A track's difficulty is the mean error of ground-truth linear interpolation from the $K$ frames of the model's uniform-$K$ strategy ($K{=}64$ UniQuery4R, $K{=}32$ OpenD4RT); point-frames are pooled per bin after each sequence's protocol scale.}
\label{tab:supp_difficulty}
\end{table*}

\paragraph{Queries from the middle frame.} All other results query points in the first frame. Here the queries are the
points visible in the middle frame $s$, tracked forward and backward over the whole clip and evaluated in frame $s$'s
camera (\cref{tab:supp_midquery}). Memory windows run forward from $s$ and on the time-reversed first half, with the
backward run scaled to the forward one by the queries' depths at $s$; uniform-$K$ adds frame $s$ to its $K$ frames.
OpenD4RT's anchor-clip mode is left out: when the query frame is not the first, its clips do not share a reference
camera. Prediction: UniQuery4R uniform-64 is within 0.01 APD of whole-clip encoding on each set, and uniform-$K$ is not
below memory windows by more than 0.01 for either model on DR-late-600 and ADT-300. The second part holds by wide margins
(uniform-$K$ minus memory windows $+$0.020 to $+$0.092, every bootstrap interval above zero); memory windows, which join
a forward and a backward run at $s$, also fall behind whole-clip encoding there ($-$0.022 and $-$0.037). The first part
holds on DR-late-600 ($+$0.001) and ADT-300 ($-$0.002) but fails on PO-1000, where whole-clip encoding leads by 0.012
(interval [$-$0.021, $-$0.005]; with first-frame queries uniform-64 was ahead by 0.025). On this set, the least
interpolation-friendly of the three, the order of whole-clip encoding and uniform-64 thus depends on the query frame.

\begin{table}[t]
\centering
\footnotesize
\setlength{\tabcolsep}{3pt}
\begin{tabular}{ll ccc}
\toprule
Model & Strategy & PO-1000 & DR-late-600 & ADT-300 \\
\midrule
UQ & whole clip & 0.772 / 0.743 & 0.885 / 0.850 & 0.802 / 0.753 \\
UQ & uniform-64 & 0.760 / 0.729 & 0.887 / 0.848 & 0.800 / 0.746 \\
UQ & memory windows & 0.768 / 0.737 & 0.863 / 0.821 & 0.765 / 0.749 \\
OD & uniform-32 & 0.595 / 0.594 & 0.778 / 0.781 & 0.600 / 0.534 \\
OD & memory windows & 0.565 / 0.563 & 0.758 / 0.762 & 0.508 / 0.499 \\
\bottomrule
\end{tabular}
\caption{\textbf{Queries from the middle frame}, tracked forward and backward, evaluated in the query frame's camera: APD all / dynamic points.}
\label{tab:supp_midquery}
\end{table}

\paragraph{Query-sampling seeds.} We re-sampled the 1024 query tracks per clip of PO-1000 and DR-late-600 with two
further seeds and re-ran all six strategies of the two query models (\cref{tab:supp_seeds}). Prediction: every paired
difference whose interval excludes zero with seed 0 keeps its sign. All six such differences keep it with both further
seeds; the two small UniQuery4R differences on DR-late-600 (uniform-64 minus whole clip and minus memory windows) are no
longer significant with seed 1. The APD of a strategy changes by at most 0.014 between seeds.

\paragraph{Spline interpolation.} Prediction: interpolating the tracks between the encoded frames with a natural cubic
spline instead of linearly changes uniform-$K$ APD by less than 0.01 on every set. The largest change is 0.0013 (0.003
on dynamic points and at 0.05\,m; \cref{tab:supp_spline}). For ground truth kept at 32 frames, the interpolant does
matter at fine scale ($-$0.017 to $+$0.025 at 0.05\,m on dynamic points), so what limits uniform-$K$ is the models'
error at the encoded frames, not the interpolant.

\begin{table}[t]
\centering
\footnotesize
\setlength{\tabcolsep}{2.5pt}
\resizebox{\linewidth}{!}{%
\begin{tabular}{l ccc ccc}
\toprule
 & \multicolumn{3}{c}{PO-1000} & \multicolumn{3}{c}{DR-late-600} \\
Query seed & 0 & 1 & 2 & 0 & 1 & 2 \\
\midrule
UQ whole clip & 0.674 & 0.672 & 0.675 & 0.828 & 0.819 & 0.830 \\
UQ memory windows & 0.702 & 0.696 & 0.695 & 0.820 & 0.814 & 0.823 \\
UQ uniform-64 & 0.699 & 0.698 & 0.700 & 0.832 & 0.820 & 0.834 \\
OD anchor clip & 0.324 & 0.331 & 0.329 & 0.693 & 0.694 & 0.692 \\
OD memory windows & 0.483 & 0.488 & 0.487 & 0.729 & 0.727 & 0.727 \\
OD uniform-32 & 0.495 & 0.497 & 0.493 & 0.729 & 0.725 & 0.718 \\
\midrule
UQ memory windows $-$ whole clip & +0.028 & +0.024 & +0.019 & -0.007 & -0.004 & -0.006 \\
UQ uniform-64 $-$ whole clip & +0.025 & +0.026 & +0.024 & \textbf{+0.004} & +0.002 & \textbf{+0.005} \\
UQ uniform-64 $-$ memory windows & -0.003 & +0.002 & +0.005 & \textbf{+0.012} & +0.006 & \textbf{+0.011} \\
OD memory windows $-$ anchor clip & \textbf{+0.159} & \textbf{+0.157} & \textbf{+0.159} & \textbf{+0.036} & \textbf{+0.033} & \textbf{+0.035} \\
OD uniform-32 $-$ anchor clip & \textbf{+0.171} & \textbf{+0.166} & \textbf{+0.164} & \textbf{+0.037} & \textbf{+0.032} & \textbf{+0.026} \\
OD uniform-32 $-$ memory windows & +0.012 & +0.009 & +0.006 & +0.000 & -0.001 & -0.008 \\
\bottomrule
\end{tabular}}
\caption{\textbf{Query-sampling seeds}. Top: APD with three different sets of 1024 query tracks per clip (seed 0 is the set used everywhere else). Bottom: paired difference over sequences; bold: 95\% bootstrap interval excludes zero.}
\label{tab:supp_seeds}
\end{table}

\begin{table}[t]
\centering
\footnotesize
\setlength{\tabcolsep}{2.5pt}
\resizebox{\linewidth}{!}{%
\begin{tabular}{l cccc}
\toprule
 & \multicolumn{2}{c}{APD, all points} & \multicolumn{2}{c}{dynamic points, 0.05\,m} \\
Set & UQ uniform-64 & OD uniform-32 & UQ uniform-64 & GT interp.\ $K{=}32$ \\
\midrule
PO-500 & 0.714 / 0.714 & 0.535 / 0.536 & 0.107 / 0.108 & 0.711 / 0.702 \\
PO-1000 & 0.699 / 0.699 & 0.495 / 0.496 & 0.076 / 0.079 & 0.489 / 0.475 \\
PO-2000 & 0.792 / 0.793 & 0.488 / 0.488 & 0.055 / 0.056 & 0.312 / 0.295 \\
DR-300 & 0.838 / 0.838 & 0.759 / 0.760 & 0.237 / 0.237 & 0.957 / 0.982 \\
ADT-300 & 0.746 / 0.746 & 0.580 / 0.580 & 0.156 / 0.156 & 0.997 / 1.000 \\
PStudio-150 & 0.856 / 0.856 & 0.803 / 0.803 & 0.154 / 0.153 & 0.998 / 0.999 \\
DR-late-600$^\star$ & 0.832 / 0.832 & 0.729 / 0.729 & 0.251 / 0.253 & 0.831 / 0.845 \\
\bottomrule
\end{tabular}}
\caption{\textbf{Linear / cubic-spline interpolation} between the encoded frames. Last column: ground truth kept at 32 frames, no model.}
\label{tab:supp_spline}
\end{table}

\section{What Did Not Work}
\label{sec:negative}
Each design below had success criteria fixed in advance (\cref{sec:supp:dev,sec:supp:head,sec:supp:ondemand}).
Re-anchoring tracks at the latest keyframe where they appear visible, our first idea, reached 0.283 PO-val APD at
1000 frames against 0.521 with frame 0 as the only anchor, as errors accumulated along the chain. Memory windows raised PO-val APD from 0.521 to 0.625, mostly through keyframes spread over the history ($+$0.104
against $+$0.036 for the eight most recent), but on the test sets uniform-$K$ came within 0.012 APD of them or beat them.
Windows mixing global keyframes with a dense local block missed the margin of $+$0.02 over uniform-$K$ at 50--60$\times$
its cost. A visibility and uncertainty head missed its targets; its calibration, fitted on PointOdyssey, did not
transfer to ADT or PStudio. Adding memory-window blocks where uniform-$K$'s tracks deviate from their neighbours' interpolation recovered only 18--51\% of the windows' BI gain (all four predictions failed). Choosing $K$ per video failed both predictions (Spearman 0.37
pooled, 0.09 on HOT3D-500).

\section{Development experiments}
\label{sec:supp:dev}
All experiments below used only the PointOdyssey validation split (15 sequences, 1000- and 500-frame clips) or the
Dynamic Replica validation clips; each was planned in writing, with success and abandonment criteria, before it was run.

\paragraph{Re-anchoring by hops (abandoned).} Our initial hypothesis was that re-querying each track from the most recent
keyframe where a depth test says it is visible would beat both whole-clip encoding and naive re-anchoring at 1000
frames. The pre-registered success criterion (+10 APD points over both) failed: on PO-val-1000 the depth-tested variant
reached 0.283 APD, naive re-anchoring 0.191, a fixed anchor without memory 0.521 and whole-clip encoding 0.517
(\cref{tab:supp_dev}). Diagnostics on five clips showed the reprojected anchor error growing from 12 to 41\,px over
the video (138\,px for naive re-anchoring, 26\,px for whole-clip encoding) and static-point error growing with the chain
of re-anchored poses. Keeping the anchor fixed, the variant that matched whole-clip encoding at an eighth of its memory,
became the basis of memory windows.

\paragraph{Memory keyframes.} Adding $M{=}8$ spread memory keyframes raised PO-val-1000 APD from 0.521 to 0.625 and
PO-val-500 APD from 0.564 to 0.637 (whole-clip encoding: 0.517 and 0.653). The same wrapper on OpenD4RT ($L{=}23$,
$M{=}8$, against $L{=}31$ without memory) raised APD from 0.269 to 0.392 at 1000 frames and from 0.331 to 0.461 at 500.
$M$ was chosen from $\{4, 8, 16\}$ (0.612 / 0.625 / 0.629) for its cost; $L{=}32$ was fixed in advance, and the block
length and keyframe-selection ablations of \cref{tab:supp_dev} were run after the method was frozen.

\paragraph{Dynamic Replica validation.} On 20 DR validation clips of 300 frames, whole-clip UniQuery4R reached 0.881 APD
and memory windows 0.872 (15.6 vs.\ 5.1\,s and 35.0 vs.\ 12.7\,GiB per clip). Only 1.5\% of the point-frames there are
out of frame, so this split does not exercise long-horizon failure; we used it as a check that memory windows do not
break short videos.

\begin{table*}[t]
\centering
\footnotesize
\setlength{\tabcolsep}{6pt}
\begin{tabular}{l ccc}
\toprule
UniQuery4R, PO-val-1000 (15 sequences) & APD$\uparrow$ & s & GiB \\
\midrule
Whole clip & 0.517 & 165.7 & 95.0 \\
Windows, no memory ($L{=}32$) & 0.521 & 14.6 & 12.0 \\
Re-anchoring by hops, naive & 0.191 & 115.9 & 12.0 \\
Re-anchoring by hops, depth test & 0.283 & 139.2 & 12.0 \\
Memory: 8 most recent keyframes & 0.557 & 18.6 & 12.7 \\
Memory spread, $M{=}4$ & 0.612 & 16.6 & 12.4 \\
Memory spread, $M{=}8$, $L{=}32$ (frozen) & 0.625 & 18.8 & 12.7 \\
Memory spread, $M{=}16$ & 0.629 & 22.0 & 13.4 \\
Block length $L{=}16$ ($M{=}8$) & 0.634 & 20.4 & 11.4 \\
Block length $L{=}48$ ($M{=}8$) & 0.612 & 19.6 & 14.1 \\
\midrule
\multicolumn{4}{l}{\textit{E07, PO-valA (8 sequences), mean of 500 and 1000 frames}} \\
UniQuery4R uniform-32 / 64 / 128 & 0.649 / \textbf{0.672} / 0.668 & 0.6 / 1.2 / 3.5 & \\
UniQuery4R global windows $G{=}8/16/24$, $L{=}8$ & 0.656 / 0.664 / 0.665 & & \\
UniQuery4R global windows $G{=}8/16/24$, $L{=}16$ & 0.650 / 0.662 / 0.663 & & \\
UniQuery4R global windows $G{=}8/16/24$, $L{=}32$ & 0.635 / 0.656 / 0.659 & & \\
OpenD4RT uniform-32 & \textbf{0.435} & 1.4 & \\
OpenD4RT global windows $(G,L)=(8,23)/(15,16)/(23,8)$ & 0.348 / 0.390 / 0.420 & & \\
\bottomrule
\end{tabular}
\caption{\textbf{Development experiments.} Top: PO-val-1000, UniQuery4R. Bottom: E07 selection grid (time per
1000-frame clip). All values from logged validation runs.}
\label{tab:supp_dev}
\end{table*}

\paragraph{Global plus local windows (E07).} \Cref{tab:supp_dev} (bottom) lists the full selection grid. The selected
variants (UniQuery4R $G{=}24$, $L{=}8$; OpenD4RT $G{=}23$, $L{=}8$) were compared with the selected uniform-$K$ baselines on
the confirmation half of PO-val (500 and 1000 frames) and DR-valid-300: UniQuery4R $+$0.012, $+$0.000, $-$0.002 (mean
$+$0.004); OpenD4RT $-$0.055, $+$0.008, $-$0.001 (mean $-$0.016), below the pre-registered margin of $+$0.02.

\paragraph{The development-to-test gap.} On PO-val-1000 memory windows were 0.108 APD above whole-clip encoding; on
PO-test-1000 the difference is $+$0.028 with a confidence interval that includes zero (\cref{tab:main}). No claim rests
on the development number.

\section{Visibility and uncertainty head}
\label{sec:supp:head}
\paragraph{Inputs and model.} For every (track, frame) the head sees only quantities the frozen UniQuery4R windows
already compute: the model's confidences, scene-flow magnitude, the consistency between its 3D and 2D outputs, image-border
distances, depth, temporal distance to the anchor, and two z-buffer features (the point's depth relative to the surface
the model predicts at its projected pixel, and that surface point's confidence). An MLP (width 64, two hidden layers, dropout 0.2) predicts three state logits (visible,
occluded, out of frame) and the log scale $\sigma$ of a Laplace distribution of the 3D error (normalised by the median
ground-truth depth), trained with class-weighted cross-entropy plus the Laplace negative log-likelihood on 361 clips from
all 109 usable PointOdyssey training sequences (100k rows per clip). The validation split was divided into valA (8
sequences; early stopping, model selection and calibration of the baselines) and valB (7 sequences; reporting).

\paragraph{Pre-registered criteria and outcome.} H1: visible-vs-not AUROC $\geq$ 0.90 and $\geq$ 0.05 above the best
single raw feature; H2: NLL below the calibrated raw confidence (B2) and the ensemble spread (B3), and 90\% coverage in
[0.85, 0.95] (in-domain) or [0.80, 0.97] (ADT, PStudio); H3: area under the sparsification error curve (AUSE) at least
30\% below B2. The first version (outputs only) failed H1 and H2 on valB (AUROC 0.808, coverage 0.843), which met our
abandonment rule; one further pre-registered attempt added the z-buffer features. Its selected head reached on valB an
AUROC of 0.833 (best raw feature 0.739), NLL 0.059 (B2 0.970, B3 4.977), coverage 0.857 and AUSE 0.0713 (B2 0.0843);
over three seeds the coverage was 0.857 / 0.846 / 0.855, i.e.\ on the boundary of the band. \Cref{tab:supp_head} shows
the test results: H1 and H3 fail on every set; NLL is lowest on four of five sets, but coverage is just above the
in-domain band and far outside the unseen-domain band (ADT 0.602, PStudio 0.984), as is the coverage of the calibrated
raw confidence. Calibration fitted on PointOdyssey does not transfer, in line with a recent audit of feed-forward
reconstruction confidences~\cite{deng2026calibration}.

\begin{table*}[t]
\centering
\footnotesize
\setlength{\tabcolsep}{3.5pt}
\begin{tabular}{l cc ccc cc cc}
\toprule
 & \multicolumn{2}{c}{AUROC visible$\uparrow$} & \multicolumn{3}{c}{Laplace NLL$\downarrow$} & \multicolumn{2}{c}{90\% coverage} & \multicolumn{2}{c}{AUSE$\downarrow$} \\
Set & head (seeds) & best raw & head & B2 & B3 & head (seeds) & B2 & head & B2 \\
\midrule
PO-500 & 0.807 (0.807--0.818) & 0.740 & -1.641 & -1.531 & -1.298 & 0.951 (0.943--0.951) & 0.960 & 0.0172 & 0.0190 \\
PO-1000 & 0.805 (0.805--0.818) & 0.725 & -0.980 & -0.428 & 0.355 & 0.951 (0.939--0.951) & 0.972 & 0.0463 & 0.0542 \\
DR-300 & 0.808 (0.804--0.828) & 0.722 & -2.127 & -1.966 & -1.844 & 0.951 (0.940--0.955) & 0.978 & 0.0115 & 0.0110 \\
ADT-300 & 0.922 (0.922--0.927) & 0.916 & 0.790 & 1.557 & 0.570 & 0.602 (0.587--0.613) & 0.572 & 0.0930 & 0.1279 \\
PStudio-150 & 0.758 (0.757--0.805) & 0.729 & -2.005 & -1.862 & -1.691 & 0.984 (0.983--0.985) & 0.993 & 0.0110 & 0.0129 \\
\bottomrule
\end{tabular}
\caption{\textbf{Visibility / uncertainty head on the test sets}. Head: E05 configuration A, selected on PO-valA with seed 0; the range over seeds 0--2 in parentheses. B2: raw warp3d confidence with a log-linear scale fitted on PO-valA; B3: spread of a second pass with block boundaries offset by 16 frames, calibrated on PO-valA. Pre-registered bands for 90\% coverage: [0.85, 0.95] in-domain, [0.80, 0.97] on ADT / PStudio.}
\label{tab:supp_head}
\end{table*}

\section{Disclosures}
\label{sec:supp:disclosure}
\Cref{tab:supp_prereg} lists every pre-registration document with the commit that added it and the first test run
of that experiment; every outcome is reported in the paper or in this supplement.
\begin{table*}[t]
\centering
\footnotesize
\setlength{\tabcolsep}{3pt}
\begin{tabular}{lccccl}
\toprule
Exp. & commit & written (UTC) & first test run (UTC) & doc in run & known when written \\
\midrule
T01 & \texttt{7d840c78d4} & 2026-10-05 17:24 & 2026-10-05 17:25 & yes & development results only (E01--E07) \\
T02 & \texttt{5fd3b56ae5} & 2026-10-06 00:04 & 2026-10-06 00:05 & yes & T01 test results \\
T03 & \texttt{6f703fe3f4} & 2026-10-06 04:11 & 2026-10-06 04:13 & yes & T01, T02 test results \\
T04 & \texttt{08b2c2d222} & 2026-10-06 08:41 & 2026-10-06 08:42 & yes & T01--T03 test results; DR-late-600 unseen \\
T06 & \texttt{ab26f8e41e} & 2026-10-06 14:55 & 2026-10-06 14:56 & yes & T01--T04 test results \\
T07 & \texttt{fa0676cfb8} & 2026-10-06 19:17 & 2026-10-06 19:22 & yes & T01--T06 test results \\
T08 & \texttt{cb999d11b4} & 2026-10-12 00:17 & 2026-10-19 16:32 & yes & synthetic and ADT-300 test results; ADT-long unseen \\
T09 & \texttt{22dd4738d8} & 2026-10-16 13:21 & 2026-10-16 13:22 & yes & T06, T07 (PointOdyssey pattern partly) \\
T10 & \texttt{38f13c5a1e} & 2026-10-21 04:56 & 2026-10-21 04:57 & yes & no 4RC result; selection on validation only \\
T11 & \texttt{5b8d8811d0} & 2026-10-21 11:27 & 2026-10-23 03:20 & yes & no prediction (reference rows) \\
T12 & \texttt{cf547e0597} & 2026-10-19 15:48 & 2026-10-21 02:30 & yes & Tab.~1, incl.\ Point4D official \\
T13 & \texttt{ba8302836b} & 2026-10-23 03:51 & 2026-10-23 03:52 & yes & Tab.~1, T06 (post hoc analyses) \\
T14 & \texttt{7658fe1885} & 2026-10-24 01:57 & 2026-10-24 02:40 & yes & world-frame results, ground-truth camera oracle \\
T15 & \texttt{7658fe1885} & 2026-10-24 01:57 & 2026-10-24 02:25 & yes & Point4D results (diagnostic) \\
T17 & \texttt{7658fe1885} & 2026-10-24 01:57 & 2026-10-24 02:40 & yes & uniform-$K$ test results; selection on validation only \\
T18 & \texttt{7658fe1885} & 2026-10-24 01:57 & 2026-10-24 02:28 & yes & full-span $K$ sweep (diagnostic) \\
T20 & \texttt{8760c64290} & 2026-10-25 02:46 & 2026-10-25 02:49 & yes & all test results (post hoc analysis) \\
T21 & \texttt{8760c64290} & 2026-10-25 02:46 & 2026-10-25 02:49 & yes & T14 results (post hoc analysis) \\
T22 & \texttt{b6ac0b36ae} & 2026-10-25 03:28 & 2026-10-25 03:28 & yes & T11 results; no prediction (reference rows) \\
T23 & \texttt{798a513d53} & 2026-10-25 23:25 & 2026-10-25 23:28 & yes & all test results; selection on validation only \\
T24 & \texttt{798a513d53} & 2026-10-25 23:25 & 2026-10-26 00:10 & yes & all test results; selection on validation only \\
T25 & \texttt{5717ad2e51} & 2026-11-01 05:00 & 2026-11-01 05:40 & yes & earlier tests; HOT3D-Long unseen (A1: before any model) \\
T26 & \texttt{2c2596abbd} & 2026-11-01 05:06 & 2026-11-01 20:43 & yes & selection on validation; A2 after T25 scores \\
T27 & \texttt{2c2596abbd} & 2026-11-01 05:06 & 2026-11-01 20:55 & yes & earlier $K$ sweeps; HOT3D unseen by $K$ ladder \\
T28 & \texttt{2dab0f5d7a} & 2026-11-03 19:22 & 2026-11-03 19:22 & yes & T25 results; no per-frame breakdown \\
T29 & \texttt{9d4a1c0adb} & 2026-11-04 17:31 & 2026-11-04 17:34 & yes & T28 results; no context-rule run \\
T30 & \texttt{9d4a1c0adb} & 2026-11-04 17:31 & 2026-11-04 17:41 & yes & all test results (post hoc analysis) \\
\bottomrule
\end{tabular}
\caption{\textbf{Pre-registration record} (generated from the repository and the logged run metadata). Commit that added each pre-registration document, its commit time, the submission time of the first test run of that experiment, whether the document's commit is contained in the code snapshot the run executed, and which test results were known when the document was written (from its disclosure section). Short gaps: each document was committed once its runs were ready to submit. SHA-256 of the documents as first committed: \texttt{013bed02a39567170a0ea13c22f4d479\ldots}; the repository with its history is available to the area chair.}
\label{tab:supp_prereg}
\end{table*}

(i) Before any of our designs existed, we ran the baselines on PO-test (200, 500 and 1000 frames), ADT and PStudio to
reproduce published numbers and to study their failure modes. (ii) Memory windows were frozen before any test run of
ours; after the first test results we added the 2000-frame clips, the OpenD4RT windows without memory, the memory-matched
baselines (strided and uniform-$K$ whole-clip encoding), the oracle analyses and the window ablations on the validation
split. The emphasis on the offline comparison was chosen after these results; this is why every finding was re-tested once on
unseen frames with predictions fixed in advance (\cref{sec:confirm}). (iii) Dynamic Replica and Aria Digital Twin are
used under their licences, which allow research use; we use only public datasets and collected no data from people. Our code will be made publicly available; HOT3D-Long's construction and scoring code, query indices and checksums are in the supplementary code package; no images or tracks derived from ADT or HOT3D are released. (iv) ARROW and TrackEverything had not released code when we ran our experiments. (v) The
robustness checks of \cref{sec:supp:robust}, the fine-threshold analysis, the $K$ sweep and the hard-track protocol
(\cref{tab:hard}) were added after the first draft, each with its prediction written before it was run; for
the hard-track protocol, the per-difficulty results of \cref{tab:supp_difficulty} had already shown the pattern on
PointOdyssey. (vi) SpatialTrackerV2's reference rows and the diagnostics of \cref{tab:supp_t18,tab:supp_t14,tab:supp_t17,tab:supp_t15}
were added in response to internal reviews of the full draft, as were the post hoc analyses of
\cref{tab:supp_t20,tab:supp_t21,tab:supp_t23,tab:supp_t24}, each written down before it was run. (vii) HOT3D-Long (T25, with its amendment, \cref{sec:supp:hot3d}), density on
demand (T26), predicting $K$ (T27) and the burst follow-up (T28) were added after the full draft. Twenty predictions
failed, eleven before (vii) and nine in it (P-T25a, P-T26a--d, P-T27a--b,
P-T28a--b); P-T25c could not be tested. In two of them (\cref{tab:supp_t18,tab:supp_t14}) the
95.6\,GiB cap was not enforced for UniQuery4R's whole-clip runs; every such run that finished peaked below the cap and
the one that failed exceeded it, so no outcome changes.

\end{document}